\pdfoutput=1

\documentclass[10pt,twocolumn,letterpaper]{article}

\usepackage[pagenumbers]{cvpr} 

\usepackage{placeins} 
\usepackage{cuted} 

\usepackage{currfile} 

\usepackage{caption} 

\usepackage{microtype}

\renewcommand{\paragraph}[1]{\vspace{1.25mm}\noindent\textbf{#1}}

\usepackage[T1]{fontenc}
\usepackage{amsmath,amssymb}
\usepackage{booktabs,tabularx,array,multirow}
\usepackage{colortbl,makecell}
\definecolor{sitours}{RGB}{232,241,249}
\definecolor{sitbackbone}{RGB}{242,242,242}
\usepackage{listings}
\newcolumntype{Y}{>{\raggedright\arraybackslash}X}
\newcolumntype{R}{>{\raggedleft\arraybackslash}X}
\newcommand{\Isrc}{I_{\mathrm{src}}}
\newcommand{\Itgt}{I_{\mathrm{tgt}}}

\newcommand{\ind}{\mathbb{1}}
\definecolor{cvprblue}{rgb}{0.21,0.49,0.74}
\usepackage[breaklinks,colorlinks,allcolors=cvprblue,hypertexnames=false]{hyperref}

\title{SITEdit: Towards Interactive Fine-grained Multi-target Editing \linebreak via Space Tokens}

\author{%
Yue Tan$^{1}$\quad
Qingyu Shi$^{1}$\quad
Haobo Yuan$^{2}$\quad
Tian Ye$^{3}$\quad
Yuyang Zhang$^{1}$\\[2pt]
Jiacong Wang$^{4}$\quad
Kangqiao Xu$^{5}$\quad
Kai Wang$^{6}$\quad
Jason Li$^{7}$\quad
Liangcai Gao$^{1}$
\\[5pt]
{\normalsize
$^{1}$Peking University\quad
$^{2}$University of California, Merced\quad
$^{3}$HKUST (GZ)}\\[1pt]
{\normalsize
$^{4}$University of the Chinese Academy of Sciences\quad
$^{5}$JHU\quad
$^{6}$NUS\quad
$^{7}$NTU}\\[4pt]
{\normalsize Project Page: \url{https://tangent0308.github.io/sitedit/}}\\[-14pt]
}

\begin{document}
\maketitle
\begin{strip}
\centering
\includegraphics[width=0.94\textwidth]{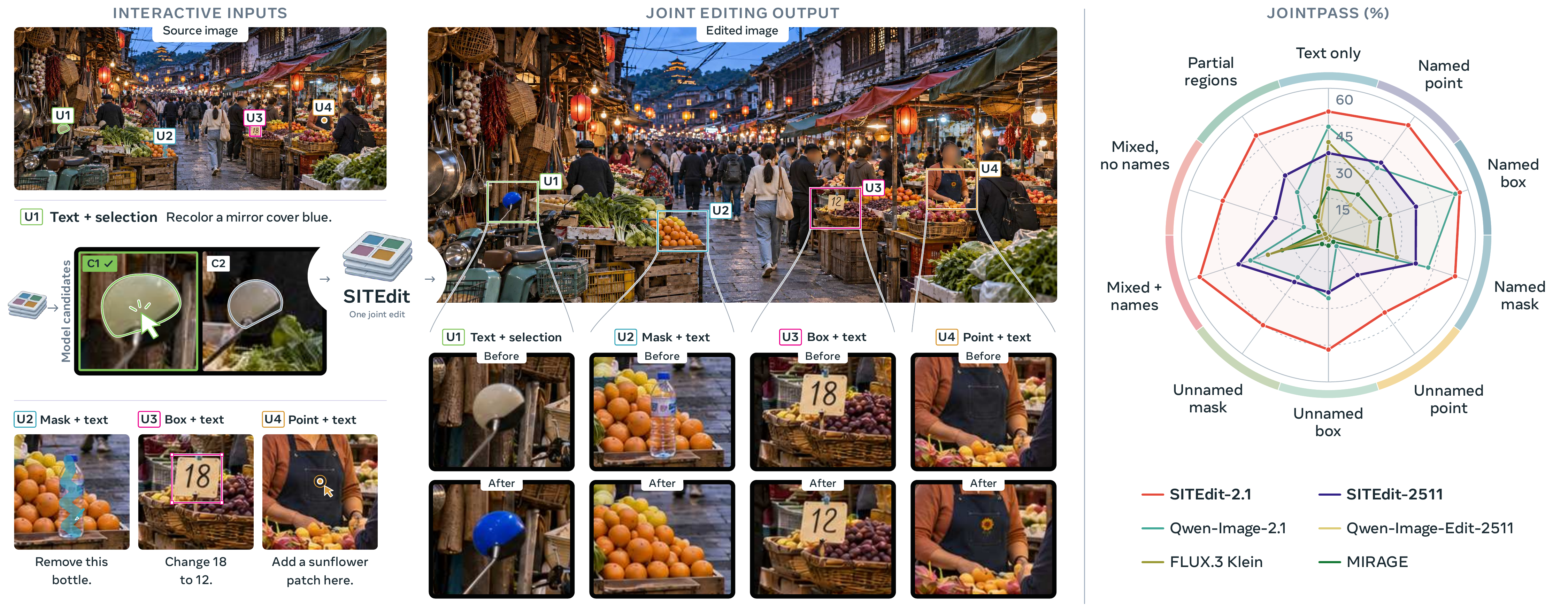}
\captionsetup{hypcap=false}
\captionof{figure}{\textbf{SITEdit for interactive fine-grained multi-target editing.} Left: illustration of a joint request using text-based selection, a mask, a box, and a point. Colors and unit IDs link each target to its instruction and before/after crops. Right: JointPass across IF-Bench sub-settings for general-purpose and region editing models. SITEdit consistently improves joint editing success over its base editors across all IF-Bench sub-settings.}
\label{fig:teaser}
\captionsetup{hypcap=true}
\end{strip}

\begin{abstract}
Interactive fine-grained multi-target image editing combines referring expressions, points, boxes, and masks to specify distinct edits on small objects or parts. However, simply supplying spatial cues alongside text does not ensure that a diffusion transformer (DiT) edits the intended regions: the generator can still rely on semantic shortcuts or spill changes onto nearby content. We introduce SITEdit (Space-in-Token Editing), which represents heterogeneous selections as discrete Space Tokens bound to per-target instructions and encodes them jointly via a shared Grounding and Encoding Model (GEM).
To make the generator follow these spatial tokens, we train the DiT in two stages: a Read stage that aligns Space Tokens with their target regions, followed by an Edit stage that refines fine-grained execution and preservation.
We construct SITEdit-462K via two automatic pipelines and introduce IF-Bench with five controlled evaluation settings, using JointPass to measure full-request completion.
SITEdit-2.1 outperforms its strongest baseline by 20.5 percentage points in mean JointPass and generalizes across three external editing benchmarks.
Code, models, and benchmark are publicly available.
\end{abstract}

\section{Introduction}
\label{sec:intro}

Practical image editing often requires distinct changes to several objects or parts, such as recoloring a person's cuff while removing a cup near a table edge. 
We study \emph{interactive fine-grained multi-target image editing}: users can mix points, boxes, masks, and referring expressions to select small objects, parts, or irregular regions and specify a separate operation for each. The editor must apply all requested operations in one output image while preserving unrelated content (Fig.~\ref{fig:teaser}).

\begin{figure*}[t]
\centering
\includegraphics[width=\textwidth]{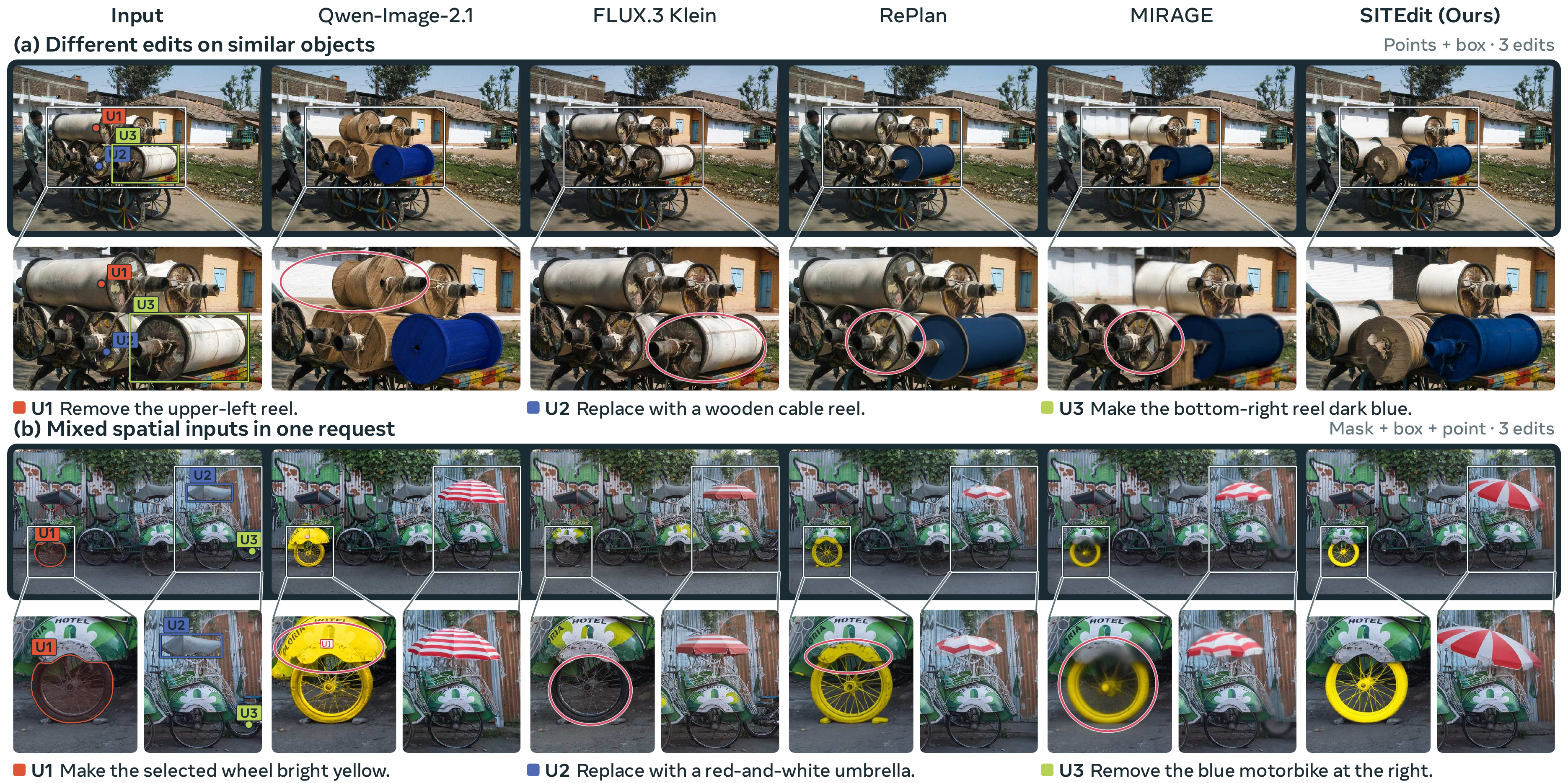}
\caption{\textbf{Joint editing on IF-Bench.} (a) Removal, replacement, and recoloring of similar cable reels. (b) Mask, box, and point inputs specify edits to a wheel, a canopy, and a motorbike. SITEdit-2.1 is compared with four baselines on target selection and preservation of nearby content. Light frames mark corresponding crop locations; red ellipses mark errors.}
\label{fig:target-control}
\end{figure*}

Prior work supplies spatial cues through region planning~\cite{sitedit_replan,wan2026intercog} or canvas marks~\cite{sitedit_vibeedit}, and constrains generation through region-conditioned features~\cite{sitedit_fineedit,sajnani2026appearance,zhou2025fireedit} or attention modulation~\cite{sitedit_mice}.
Yet two coupled failures persist in multi-target editing (Fig.~\ref{fig:target-control}).
First, fixed-format spatial interfaces do not readily accommodate mixed interactions~\cite{sitedit_fineedit}, while union masks leave per-target instructions unbound to individual regions~\cite{sitedit_adaptedit}.
Second, even when spatial conditions are provided, training on editing pairs alone allows a diffusion transformer (DiT) to infer targets from image context and text, falling back on semantic shortcuts instead of following the specified regions.

To resolve this tension, we propose \textbf{SITEdit} (Space-in-Token Editing), which pairs a unified spatial interface with explicit alignment for target following.
At its core, \emph{Space Tokens} represent any selected region as a compact discrete code sequence~\cite{zhou2026samtok}.
A shared multimodal large language model (MLLM), our Grounding and Encoding Model (GEM), translates heterogeneous user inputs into Space Tokens and jointly encodes them with their bound sub-instructions as DiT conditions, keeping all targets within a single denoising pass.

Because conditioning alone does not prevent the DiT from ignoring Space Tokens, we adopt two-stage Read--Edit training.
The \emph{Read stage} explicitly trains the generator to locate regions solely from their Space Tokens, establishing spatial correspondence before editing.
The \emph{Edit stage} then builds on this alignment to execute accurate, localized modifications on small targets while preserving surrounding content.

Training spatially grounded multi-target editors also requires data pairing per-target instructions with dense region annotations, which existing editing and segmentation datasets rarely provide together.
We construct \textbf{SITEdit-462K} through two complementary automatic pipelines combining spatial re-annotation and region-guided synthesis, yielding approximately 385K image pairs and 462K editing units.

\begin{table}[!tb]
\centering\small
\setlength{\tabcolsep}{2.5pt}
\renewcommand{\arraystretch}{1.12}
\caption{\textbf{Interaction coverage in editing benchmarks.} Spatial cues are inputs supplied to the editor. 
Mixed denotes different input forms within one request; Ref pairs retain or remove target descriptions while keeping spatial cues fixed. 
A dash means coverage is not documented under our criteria (Appendix~\ref{app:bench_comparison}).}
\label{tab:benchmark-comparison}
\begin{tabularx}{\columnwidth}{Ycccc}
\toprule
Benchmark & \shortstack{Spatial\\cues} & \shortstack{Multi-\\target} & Mixed & \shortstack{Ref\\pairs}\\
\midrule
RefEdit-Bench~\cite{pathiraja2025refedit} & --- & --- & --- & ---\\
DLEBench~\cite{sitedit_dlebench} & --- & $\checkmark$ & --- & ---\\
MultiEditBench~\cite{sitedit_multiedit} & --- & $\checkmark$ & --- & ---\\
MIRA-Bench~\cite{sitedit_mirage} & --- & $\checkmark$ & --- & ---\\
LoMOE-Bench~\cite{sitedit_lomoe} & mask & $\checkmark$ & --- & ---\\
Inter-Edit~\cite{sitedit_interedit} & mask & --- & --- & ---\\
FineEdit-Bench~\cite{sitedit_fineedit} & box & --- & --- & ---\\
MICE-Bench~\cite{sitedit_mice} & box, mask & $\checkmark$ & --- & ---\\
VIBE~\cite{sitedit_vibe} & box & $\checkmark$ & $\checkmark$ & ---\\
GIDE-Bench~\cite{sitedit_gide} & point, box & $\checkmark$ & $\checkmark$ & ---\\
\midrule
\rowcolor{sitours}
\textbf{IF-Bench} & \textbf{point, box, mask} & $\boldsymbol{\checkmark}$ & $\boldsymbol{\checkmark}$ & $\boldsymbol{\checkmark}$\\
\bottomrule
\end{tabularx}
\end{table}

To evaluate whether editors reliably follow these correspondences across interaction conditions, we introduce \textbf{IF-Bench} (Table~\ref{tab:benchmark-comparison}). It holds source images and edit intents fixed across five settings that vary spatial cues, the presence of target descriptions, and combinations of input forms. These controlled comparisons probe how editors use spatial cues to apply each instruction to its intended target. To assess joint completion, JointPass measures the fraction of requests in which all edits succeed and content preservation and visual quality also meet the evaluation criteria.

We implement SITEdit with Qwen-Image-2.1 and Qwen-Image-Edit-2511, yielding SITEdit-2.1 and SITEdit-2511, respectively. Both models improve JointPass over their base editors across all IF-Bench settings, including those without target descriptions and those combining different interaction types. SITEdit-2.1 achieves a mean JointPass of \textbf{49.9\%}, outperforming its base editor by \textbf{20.5 percentage points} (Table~\ref{tab:ifbench-main}). Evaluation on three external image editing benchmarks further shows gains over its base editor, supporting the benefits of our approach beyond the proposed benchmark.

Our contributions are:
\begin{itemize}
    \item \textbf{Task and benchmark.} We formulate interactive fine-grained multi-target image editing and introduce IF-Bench to evaluate spatial target following and joint completion under controlled variations in user inputs.
    \item \textbf{Editing framework.} We propose SITEdit, which connects grounding and condition encoding through instruction-bound Space Tokens in a shared model. Read--Edit training combines target-identification and spatial attention supervision to teach the generator to follow the specified regions.
    \item \textbf{Data and pipelines.} We construct SITEdit-462K through two complementary automatic pipelines, providing 462K editing units with per-target instructions and dense region annotations to support spatially controlled editing.
\end{itemize}

\section{IF-Bench}
\label{sec:benchmark}

\begin{figure*}[t]
\centering
\includegraphics[width=\textwidth]{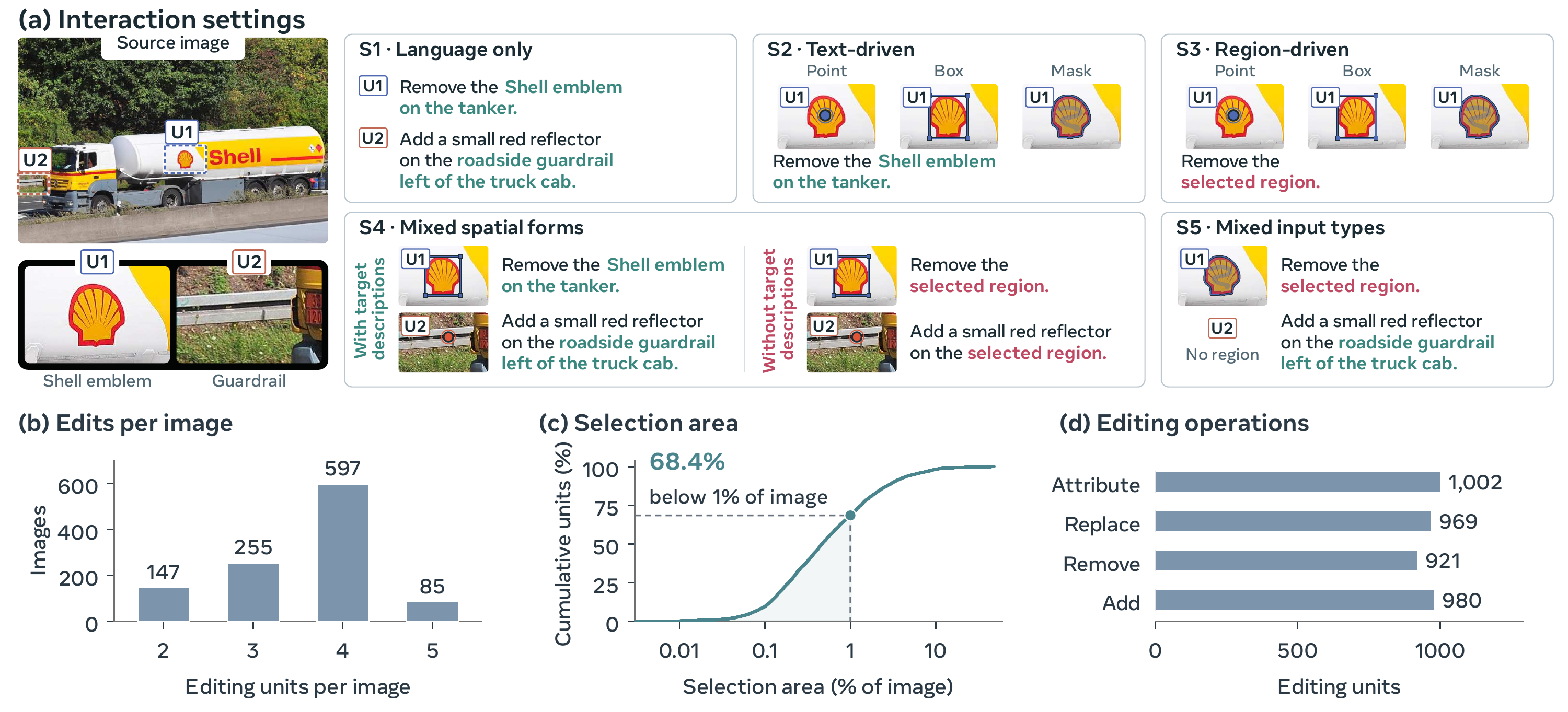}
\caption{\textbf{IF-Bench input settings and statistics.} (a) Five evaluation settings comprising ten sub-settings. (b) Image counts by editing-unit count; 62.9\% of requests contain four or five edits. (c) Cumulative distribution of selection area relative to the source image; 68.4\% of selections cover less than 1\% of the image. (d) Editing-unit counts by operation, with similar counts for addition, removal, replacement, and attribute modification.}
\label{fig:ifbench_overview}
\end{figure*}

\subsection{Task definition and evaluation settings}
\label{sec:task}
A user editing several objects in one image may identify each target through language, a spatial cue, or both. IF-Bench evaluates this single-round joint editing task with two to five targets on different objects. Given a source image $\Isrc$, the request $\mathcal Q=\{(T_k,\pi_k)\}_{k=1}^{K}$ pairs each sub-instruction $T_k$ with an optional point, box, or mask $\pi_k$. A unit without a spatial cue must describe its target. Each request produces one edited image.

\paragraph{Evaluation settings.}
We evaluate the same edits on the same source images while varying how targets are specified. For a given spatial cue, we compare instructions with and without target descriptions to test how much models rely on those descriptions. We also vary the spatial cue to examine how the supplied region information affects editing success. Finally, we combine input forms within a request to test whether models apply each instruction to the correct target. Together, these comparisons define five evaluation settings comprising ten sub-settings (Fig.~\ref{fig:ifbench_overview}(a)).

\subsection{Benchmark construction}
\label{sec:bench_construction}
We use DenseWorld-1M images and region annotations to construct requests for compatible edits on distinct objects~\cite{sitedit_denseworld}. For each edit, we create paired instructions with and without target descriptions. Two reviewers independently check the instructions and masks and jointly resolve disagreements. Points, boxes, and masks are derived from the same reviewed selections. We deduplicate source images and check overlap with SITEdit-462K; construction and review details appear in Appendix~\ref{app:bench_construction}.

\paragraph{Statistics.}
IF-Bench contains 1,084 images and 3,872 editing units. Most requests contain four or five edits (62.9\%; Fig.~\ref{fig:ifbench_overview}(b)), emphasizing completion across several targets. In addition, 68.4\% of selections occupy less than 1\% of the source image (c). Addition, removal, replacement, and attribute modification each account for 23.8--25.9\% of units (d), giving these operations similar weight in the unit-level metric below.

\subsection{Evaluation protocol}
\label{sec:bench_protocol}
A model may complete only part of a multi-target request. UnitPass (UP) measures the fraction of units passing edit correctness, local preservation, and visual quality checks~\cite{sitedit_gie,sitedit_imgedit}. To assess joint completion, JointPass (JP) measures the fraction of requests where every unit passes and whole-image preservation and quality checks also pass. For each metric, Mean is the unweighted average of the ten sub-setting scores. We use Qwen3.8-Flash-Next-FP8~\cite{sitedit_qwen38flashnext_fp8} as the common judge. Input adaptation and scoring details, including the full judge prompt, are provided in Appendices~\ref{app:bench_inputs}--\ref{app:judge}.

\section{SITEdit: Space-in-Token Editing}
\label{sec:method}

\subsection{Unified spatial grounding and conditioning}
\label{sec:grounding}

\begin{figure*}[!t]
\centering
\includegraphics[width=\textwidth]{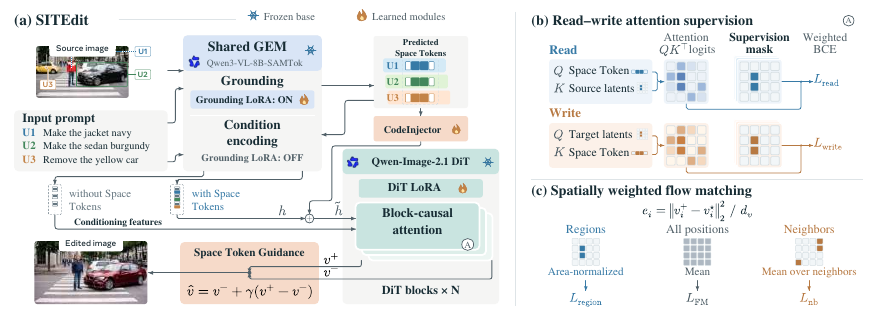}
\caption{\textbf{Overview of SITEdit-2.1.} (a) The shared Grounding and Encoding Model (GEM) grounds targets and encodes their Space Tokens and instructions. (b) Read attention links Space Token queries to source-latent keys; write attention links target-latent queries to Space Token keys. (c) Global, region-balanced, and neighbor-preservation flow-matching losses.}
\label{fig:framework}
\end{figure*}

Interactive fine-grained editing requires handling heterogeneous spatial inputs while preserving the correspondence between target regions and editing instructions.
As shown in Fig.~\ref{fig:framework}, we unify referring expressions, points, boxes, and masks into discrete Space Tokens, bind them to target-specific instructions, and jointly encode them as spatial conditions for the DiT.

\paragraph{Unified spatial representation.}
Given a source image $\Isrc$, an editing request is defined as $\mathcal{Q}=\{(T_k,\pi_k)\}_{k=1}^{K}$, where $T_k$ is a target-specific instruction and $\pi_k$ denotes an optional spatial cue.
Following the mask tokenizer~\cite{zhou2026samtok}, we encode each target region $S_k$ into two discrete codes:
\begin{equation}
(q_k^0,q_k^1)=\mathcal{E}_{\mathrm{mask}}(\Isrc,S_k),
\quad q_k^0,q_k^1\in\{0,\ldots,255\},
\end{equation}
which form a compact Space Token sequence
$\mathcal{M}_k=[\mathrm{mt}_{\mathrm{start}},
\mathrm{mt}_{q_k^0},\mathrm{mt}_{256+q_k^1},
\mathrm{mt}_{\mathrm{end}}]$.
For explicit masks, Space Tokens are obtained directly from the frozen mask tokenizer.
For referring expressions, points, and boxes, our Grounding and Encoding Model (GEM), initialized from a pretrained pixel-wise MLLM, autoregressively predicts the corresponding Space Tokens:
\begin{equation}
\{(U_k,\mathcal{M}_k)\}_{k=1}^{K}
=\mathcal{G}_{\psi}(\Isrc,\mathcal{Q}),
\end{equation}
where $U_k$ identifies each editing unit.
GEM is adapted for spatial grounding using Low-Rank Adaptation (LoRA) while keeping its pretrained backbone frozen.

\paragraph{Instruction-bound conditioning.}
We associate each Space Token sequence $\mathcal{M}_k$ with its instruction $T_k$ through the shared identifier $U_k$, forming a unified conditioning sequence $\mathcal{P}$.
The same GEM, with its grounding LoRA disabled, jointly encodes the source image and $\mathcal{P}$ into hidden states $\mathbf{h}$.
To enhance spatial conditioning, a lightweight CodeInjector projects the frozen mask-codebook embeddings into GEM's hidden dimension:
\begin{equation}
\widetilde{\mathbf{h}}=\mathbf{h}+\Delta_{\mathrm{code}},
\label{eq:injector}
\end{equation}
where $\Delta_{\mathrm{code}}$ adds learned codebook projections at the corresponding Space Token positions and their end marker.
The projections are zero-initialized to preserve the original conditioning features at initialization.

\paragraph{Joint editing with DiT.}
The resulting features $\widetilde{\mathbf{h}}$ condition the pretrained DiT through its native conditioning pathway, along with the source image and noisy target latents.
All editing units share a single denoising process without additional mask channels or region-specific generation branches.
At sampling, SITEdit-2.1 applies Space Token Guidance between velocity predictions $v^+$ and $v^-$ with/without Space Tokens (image and text fixed) via
\begin{equation}
\label{eq:guidance}
\widehat{v}=v^-+\gamma(v^+-v^-),
\end{equation}
where $\gamma$ is the guidance strength (Appendix~\ref{app:inference}); conditioning alone does not guarantee region adherence, motivating the supervision below.

\subsection{Learning to follow Space Tokens}
\label{sec:editing}

Although Space Tokens provide explicit spatial conditions, the pretrained DiT may still rely primarily on semantic instructions rather than the supplied region representations.
We train the DiT using the target-identification task, read--write attention supervision, and spatially weighted flow matching.
We optimize these objectives through a two-stage progressive training strategy.

\paragraph{Target identification and spatial alignment.}
We first train the DiT to identify regions specified by Space Tokens.
Specifically, we construct paired identification examples that share the same source image, instruction, and highlight color, but differ in their Space Tokens and corresponding highlighted regions.
By keeping other conditions fixed, these pairs encourage the model to distinguish targets based on spatial tokens rather than semantic cues alone.

To further establish spatial correspondence, we introduce bidirectional read--write attention supervision.
The read direction encourages Space Token positions to attend to their corresponding source-image regions, while the write direction encourages target latents to attend to the associated Space Token sequences.
We supervise both directions using spatially weighted binary cross-entropy on attention logits:
\begin{equation}
\mathcal{L}_{\mathrm{attn}}
=
\lambda_{\mathrm{read}}\mathcal{L}_{\mathrm{read}}
+
\lambda_{\mathrm{write}}\mathcal{L}_{\mathrm{write}},
\label{eq:readwrite}
\end{equation}
where negative samples from neighboring regions and other editing targets receive larger weights to reduce spatial ambiguity and cross-target interference.

\paragraph{Spatially weighted editing.}
While target identification establishes spatial correspondence, precise editing further requires emphasizing small target regions and preserving nearby content.
Since standard full-image flow matching is dominated by large unedited areas, we introduce a region-balanced objective that normalizes the prediction error within each editing region:
\begin{equation}
\mathcal{L}_{\mathrm{region}}
=
\frac{1}{|\mathcal{K}^{+}|}
\sum_{k\in\mathcal{K}^{+}}
\frac{\sum_i \widetilde{c}_{k,i}e_i}
{\sum_i \widetilde{c}_{k,i}},
\label{eq:region}
\end{equation}
where $e_i$ is the per-position velocity prediction error, $\widetilde{c}_{k,i}$ denotes the effective coverage of region $k$ at latent position $i$, and $\mathcal{K}^{+}$ contains nonempty regions.
Additionally, a neighbor-preservation loss $\mathcal{L}_{\mathrm{nb}}$ increases flow-matching supervision on nearby non-edited regions to discourage unintended modifications.
The overall objective is
\begin{equation}
\begin{aligned}
\mathcal{L}
={}&w(t)\big(
\mathcal{L}_{\mathrm{FM}}
+\lambda_r\mathcal{L}_{\mathrm{region}}
+\lambda_n\mathcal{L}_{\mathrm{nb}}
\big)
+\mathcal{L}_{\mathrm{attn}},
\label{eq:total}
\end{aligned}
\end{equation}
where $w(t)$ is the timestep weighting inherited from the base editor.

\paragraph{Two-stage progressive training.}
In the \emph{Read stage}, we prioritize target identification while retaining a small proportion of editing examples, encouraging the DiT to associate Space Tokens with their intended regions.
In the subsequent \emph{Edit stage}, we emphasize single-target, paired, and multi-target editing examples while retaining identification supervision to preserve spatial alignment.
Both stages optimize the DiT LoRA and CodeInjector, keeping GEM, the mask tokenizer, and variational autoencoder (VAE) frozen.

\subsection{SITEdit-462K dataset construction}
\label{sec:data}

Training spatially grounded editing requires image pairs with target-specific instructions and precise region annotations.
However, existing editing datasets often lack spatial annotations, while segmentation datasets provide regions without corresponding editing outcomes.
To bridge this gap, we construct SITEdit-462K through two complementary pipelines: spatial re-annotation of existing editing pairs and region-guided synthesis from segmentation data.
Each editing unit contains an instruction and three spatial annotations: source selection $S_k$, compositing support $R_k$, and actual-change region $C_k$.

\paragraph{Spatial re-annotation.}
We collect local editing pairs from CrispEdit-2M~\cite{sitedit_editmgt}, ScaleEdit~\cite{sitedit_scaleedit}, and RefEdit~\cite{pathiraja2025refedit}.
Qwen3.8-27B identifies editing operations and target objects, while SAM3~\cite{sitedit_sam3} extracts their source-region masks.
We composite the edited content within operation-specific support regions and derive actual-change masks from source--target differences, producing spatially annotated editing pairs.

\paragraph{Region-guided synthesis.}
We use DenseWorld-1M~\cite{sitedit_denseworld} and SAMTok's multimodal training data~\cite{zhou2026samtok} to select fine-grained regions, including small objects, object parts, and similar instances.
Qwen3.8-27B generates region-specific instructions, which are executed by Qwen-Image-2.1~\cite{sitedit_qwenimage21} on enlarged local crops.
The edited regions are then composited into the source image.
We generate single-target edits, multi-target edits, and twin pairs. Each twin pair keeps the source image and editing intent fixed but changes the selected target.

\paragraph{Quality and scale.}
Both pipelines undergo automated quality checks for edit correctness, content preservation, and visual quality, followed by sampled human auditing.
The resulting SITEdit-462K contains approximately 385K image pairs and 462K editing units with per-target instructions and dense spatial annotations.
Appendix~\ref{app:data} provides additional construction and quality-control details.
\FloatBarrier
\section{Experiments}
\label{sec:exp}

\begin{table*}[!t]
\centering\small
\renewcommand{\arraystretch}{1.0}
\setlength{\tabcolsep}{2pt}
\caption{\textbf{UnitPass (UP) and JointPass (JP) on IF-Bench.} Mean averages each metric equally over the ten sub-settings; the remaining columns give JP for each sub-setting. Scores are percentages (higher is better). Bold marks the highest score in each column.}
\label{tab:ifbench-main}
\begin{tabularx}{\textwidth}{@{}lRRRRRRRRRRRR@{}}
\toprule
\multirow{3}{*}{Method} & \multicolumn{2}{c}{Mean (\%) $\uparrow$} & \multicolumn{10}{c}{JointPass (\%) $\uparrow$} \\
\cmidrule(lr){4-13}
 & \multicolumn{2}{c}{} & S1 & \multicolumn{3}{c}{S2: ref} & \multicolumn{3}{c}{S3: no-ref} & \multicolumn{2}{c}{S4: mixed} & S5 \\
\cmidrule(lr){2-3}\cmidrule(lr){4-4}\cmidrule(lr){5-7}\cmidrule(lr){8-10}\cmidrule(lr){11-12}\cmidrule(lr){13-13}
 & UP & JP & Text & Point & Box & Mask & Point & Box & Mask & Ref & No-ref & Mixed \\
\midrule
FLUX.2 Klein-9B~\cite{sitedit_flux2klein9b} & 41.7 & 10.5 & 22.7 & 17.4 & 19.6 & 19.3 & 0.9 & 0.6 & 1.4 & 16.7 & 1.1 & 5.5 \\
FLUX.3 Klein~\cite{sitedit_flux3klein} & 42.6 & 15.9 & 38.0 & 26.9 & 26.4 & 29.3 & 0.8 & 1.9 & 1.4 & 26.0 & 1.5 & 7.1 \\
RePlan~\cite{sitedit_replan} & 33.1 & 6.2 & 9.4 & 8.5 & 12.4 & 11.3 & 1.3 & 2.6 & 1.4 & 9.5 & 1.5 & 4.2 \\
MIRAGE~\cite{sitedit_mirage} & 42.5 & 12.8 & 19.0 & 20.5 & 22.1 & 20.9 & 3.4 & 4.3 & 4.5 & 19.9 & 4.2 & 9.2 \\
MICE~\cite{sitedit_mice} & 46.5 & 11.0 & 15.0 & 12.4 & 20.4 & 12.4 & 2.0 & 9.2 & 9.2 & 14.7 & 4.9 & 9.7 \\
\midrule
\rowcolor{sitbackbone}
Qwen-Image-Edit-2511~\cite{sitedit_qwenimageedit2511} & 38.3 & 10.1 & 24.2 & 15.2 & 17.8 & 16.6 & 1.1 & 2.1 & 1.4 & 16.1 & 1.0 & 5.4 \\
\rowcolor{sitours}
SITEdit-2511 (ours) & 69.1 & 30.4 & 33.5 & 36.6 & 37.6 & 37.5 & 20.2 & 23.4 & 23.7 & 38.6 & 22.8 & 30.1 \\
\rowcolor{sitbackbone}
Qwen-Image-2.1~\cite{sitedit_qwenimage21} & 64.0 & 29.4 & 44.3 & 33.9 & 54.5 & 42.9 & 5.6 & 25.8 & 21.3 & 33.5 & 10.6 & 21.7 \\
\rowcolor{sitours}
SITEdit-2.1 (ours) & \textbf{80.4} & \textbf{49.9} & \textbf{50.5} & \textbf{55.5} & \textbf{56.4} & \textbf{54.4} & \textbf{39.1} & \textbf{46.8} & \textbf{45.5} & \textbf{55.3} & \textbf{45.4} & \textbf{50.3} \\
\bottomrule
\end{tabularx}
\end{table*}

\begin{figure*}[!t]
\centering
\includegraphics[width=0.82\textwidth]{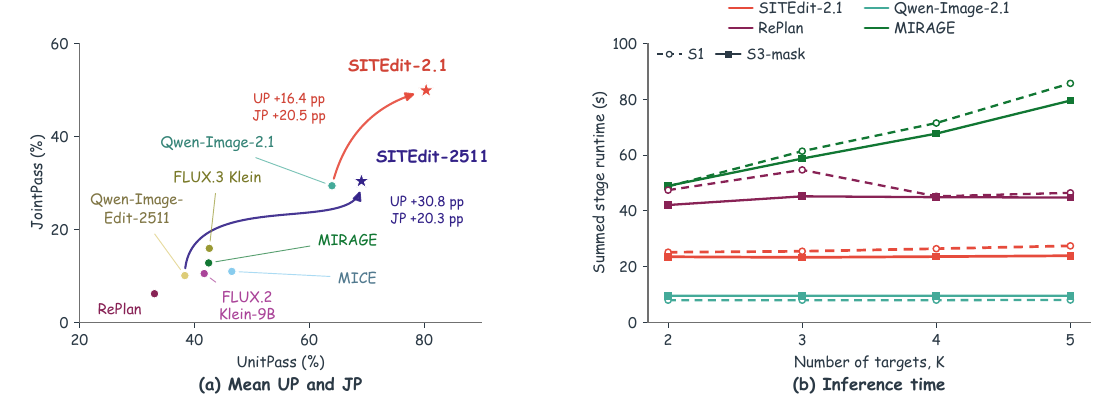}
\caption{\textbf{Performance and efficiency on IF-Bench.} (a) Mean UP and JP across settings; arrows connect each base editor to its SITEdit counterpart. (b) Summed stage runtimes after warm-up on 20 matched images per setting in S1 and S3-mask.}
\label{fig:ifbench-performance}
\end{figure*}

\begin{figure}[!t]
\centering
\includegraphics[width=\columnwidth]{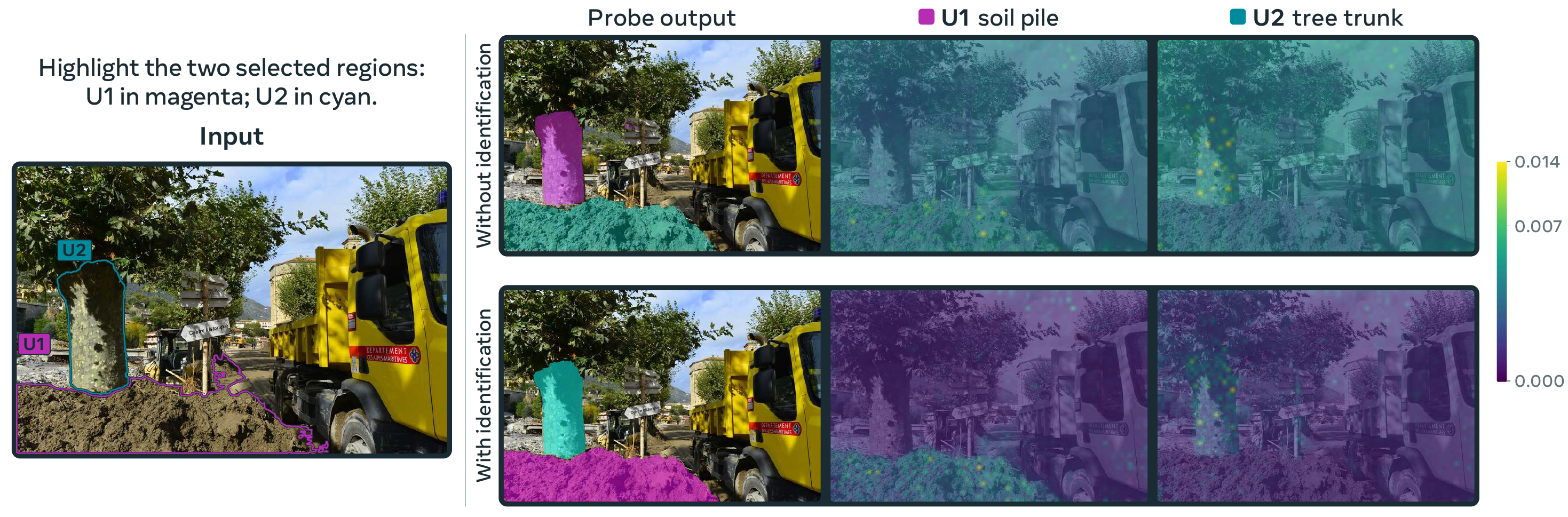}
\caption{\textbf{Effect of target-identification training.} The top and bottom rows show models trained without and with this task, respectively, using the same probe input and matched training budgets. Each row shows the highlighting output and target-latent attention to the U1/U2 Space Token sequences. Maps share a square-root color scale; input contours and labels are display annotations.}
\label{fig:target-identification}
\end{figure}

\subsection{Experimental setup}
\label{sec:exp_setup}

\paragraph{Training and baselines.}
We train both SITEdit models on SITEdit-462K following the two-stage training scheme in Sec.~\ref{sec:editing}. 
We compare against general-purpose editors~\cite{sitedit_qwenimageedit2511,sitedit_qwenimage21,sitedit_flux2klein9b,sitedit_flux3klein} and regional-control methods~\cite{sitedit_replan,sitedit_mirage,sitedit_mice}.
Component ablations use fewer training steps, and all ablations use the same 200-image IF-Bench subset.

\paragraph{Benchmarks and metrics.}
We evaluate both SITEdit models on IF-Bench and report per-unit success (UP) and joint success (JP), with JP as the primary metric (Sec.~\ref{sec:benchmark}). 
External evaluation of SITEdit-2.1 on MIRA-Bench, MagicBrush, and CompBench~\cite{sitedit_mirage,sitedit_magicbrush,sitedit_compbench} further assesses instruction execution and content preservation. 
Appendix~\ref{app:external} provides evaluation configurations and metric definitions.

\subsection{Main results}
\label{sec:ifbench_results}

\paragraph{Quantitative results on IF-Bench.}
As shown in Table~\ref{tab:ifbench-main}, all seven baselines have mean UP below 65\%, indicating that precise edits on the correct targets remain challenging when nearby content and local visual quality must also be preserved. 
The average JP is below 30\%, showing that success on some targets does not reliably translate into completing the entire request: every target edit must succeed, while content preservation and visual quality must also hold across the image.
SITEdit-2.1 and SITEdit-2511 improve mean JP over their base editors by 20.5 and 20.3 percentage points, respectively, with gains in both UP and JP across all settings.
SITEdit-2.1 achieves the highest JP in every setting, while SITEdit-2511 also exceeds all seven baselines in mean UP and JP (Figs.~\ref{fig:teaser} and~\ref{fig:ifbench-performance}(a)).

With SITEdit, both backbones are more likely to complete all edits in a multi-target request.
SITEdit-2.1 also leads when target descriptions are omitted and when input types are mixed, indicating that it uses the supplied cues more reliably to apply each edit to the intended target. 
In addition, we conduct a user study of the sampled outputs, which also supports SITEdit-2.1's advantage in editing the intended targets and completing multi-target requests (Appendix~\ref{app:human_eval}).

\paragraph{Qualitative results.}
Figure~\ref{fig:target-control} illustrates failures in selecting similar instances and confining edits to the intended region. 
SITEdit-2.1 applies removal, replacement, and recoloring to the intended reels in (a). Under mixed interactions in (b), it recolors the selected wheel while preserving the mudguard and spokes.

\phantomsection
\paragraph{Inference efficiency.}\label{sec:efficiency}
On matched source images in S1 and S3-mask, SITEdit-2.1 reduces the sum of stage runtimes after warm-up by 46--47\% relative to RePlan and about 60\% relative to MIRAGE (Fig.~\ref{fig:ifbench-performance}(b)). In our stage-wise comparison, which retains each method's native editor, its S1 peak allocated GPU memory is also 28.8\% lower than RePlan's (Appendix~\ref{app:efficiency}). In terms of inference structure, SITEdit uses GEM for both grounding and condition encoding, avoiding the separate vision-language model (VLM) planner used by RePlan. All targets share one denoising trajectory and two guidance branches, keeping the number of DiT evaluations independent of target count; MIRAGE evaluates additional regional branches during early denoising.

\begin{table*}[!t]
\centering\small
\begin{minipage}[t]{\dimexpr(\textwidth-\columnsep)/2-12pt\relax}
\centering
\caption{\textbf{Results on MIRA-Bench.}}
\label{tab:mira}
\renewcommand{\arraystretch}{1.0}
\setlength{\tabcolsep}{2pt}
\begin{tabularx}{\linewidth}{@{}lRRR@{}}
\toprule
Method & \mbox{PF\,$\uparrow$} & \mbox{Cons\,$\uparrow$} & \mbox{PQ\,$\uparrow$} \\
\midrule
RePlan~\cite{sitedit_replan} & 4.593 & 6.442 & 6.923 \\
MIRAGE~\cite{sitedit_mirage} & 7.730 & 7.182 & 4.336 \\
MICE~\cite{sitedit_mice} & 6.519 & 6.310 & 6.988 \\
\midrule\rowcolor{sitbackbone}
Qwen-Image-2.1~\cite{sitedit_qwenimage21} & 7.443 & 7.760 & \textbf{7.276} \\
\rowcolor{sitours}
SITEdit-2.1 (ours) & \textbf{7.881} & \textbf{7.830} & 7.190 \\
\bottomrule
\end{tabularx}
\end{minipage}\hfill
\begin{minipage}[t]{\dimexpr(\textwidth-\columnsep)/2+12pt\relax}
\centering
\caption{\textbf{Results on MagicBrush.}}
\label{tab:magicbrush}
\renewcommand{\arraystretch}{1.0}
\setlength{\tabcolsep}{1.5pt}
\begin{tabularx}{\linewidth}{@{}l
  >{\hsize=.87\hsize\linewidth=\hsize}R
  >{\hsize=.87\hsize\linewidth=\hsize}R
  >{\hsize=1.09\hsize\linewidth=\hsize}R
  R
  >{\hsize=1.17\hsize\linewidth=\hsize}R@{}}
\toprule
Method & \mbox{L1\,$\downarrow$} & \mbox{L2\,$\downarrow$} & \mbox{CLIP-I\,$\uparrow$} & \mbox{DINO\,$\uparrow$} & \mbox{CLIP-T\,$\uparrow$} \\
\midrule
IP2P-MB~\cite{brooks2023instructpix2pix} & 0.0622 & \textbf{0.0199} & \textbf{0.9336} & \textbf{0.9010} & 0.2776 \\
RePlan~\cite{sitedit_replan} & 0.0669 & 0.0248 & 0.9257 & 0.8851 & 0.2841 \\
MICE~\cite{sitedit_mice} & 0.0800 & 0.0257 & 0.9216 & 0.8625 & \textbf{0.2903} \\
\midrule\rowcolor{sitbackbone}
Qwen-Image-2.1~\cite{sitedit_qwenimage21} & 0.0647 & 0.0222 & 0.9297 & 0.8834 & 0.2885 \\
\rowcolor{sitours}
SITEdit-2.1 (ours) & \textbf{0.0576} & 0.0216 & 0.9314 & 0.8709 & 0.2883 \\
\bottomrule
\end{tabularx}
\end{minipage}
\end{table*}

\paragraph{External benchmark results.}
On MIRA-Bench, SITEdit-2.1 achieves the highest instruction following (PF) and content consistency (Cons), with a perceptual quality (PQ) score close to that of Qwen-Image-2.1 (Table~\ref{tab:mira}). These results indicate better instruction execution and preservation of content that should remain unchanged within target regions, with similar overall image quality.
On MagicBrush, SITEdit-2.1 achieves lower L1 and L2 and higher CLIP-I than Qwen-Image-2.1, with similar CLIP-T and slightly lower DINO (Table~\ref{tab:magicbrush}). It also achieves lower L1 and higher CLIP-T than InstructPix2Pix-MagicBrush, which was fine-tuned on in-domain MagicBrush data. These results show that SITEdit retains instruction-following ability in standard text-guided editing while producing outputs that more closely match the reference edits.
Appendix~\ref{app:external} provides evaluation details, additional examples, and CompBench results.

\begin{table}[!t]
\centering\small
\setlength{\tabcolsep}{4pt}
\renewcommand{\arraystretch}{0.96}
\caption{\textbf{IF-Bench ablations on 200 images.} Scores are UP/JP (\%). (a) Token removal averages S1 and S2-mask; guidance averages S1, S2-mask, S3-mask, and S4-noref. (b) Training-component variants use the same four sub-settings and a shortened training schedule. (c) Data-scale variants average all ten sub-settings at a fixed number of epochs, so update counts vary. Parentheses give JP changes from the reference within each block, computed before rounding (percentage points).}
\label{tab:ablation}
\begin{tabularx}{\columnwidth}{@{}Yrr@{}}
\toprule
\textbf{(a) Space Token design} & \mbox{UP\,$\uparrow$} & \mbox{JP\,$\uparrow$} \\
\midrule
\rowcolor{sitours}
\textbf{Final (ours)} & \textbf{86.4} & \textbf{60.5} \\
w/o Space Tokens & 73.0 & 38.0 (-22.5) \\
\midrule
\rowcolor{sitours}
\textbf{Final (ours)} & \textbf{82.7} & \textbf{54.3} \\
w/o Space Token Guidance & 79.1 & 48.0 (-6.3) \\
\end{tabularx}
\par\smallskip
\begin{tabularx}{\columnwidth}{@{}Yrr@{}}
\toprule
\textbf{(b) Training design} & \mbox{UP\,$\uparrow$} & \mbox{JP\,$\uparrow$} \\
\midrule
\rowcolor{sitours}
\textbf{Full recipe} & \textbf{69.6} & \textbf{34.5} \\
w/o target identification & 66.9 & 28.4 (-6.1) \\
w/o CodeInjector & 64.4 & 26.4 (-8.1) \\
Global flow matching only & 60.1 & 22.8 (-11.8) \\
Single-target records only & 63.6 & 26.0 (-8.5) \\
\end{tabularx}
\par\smallskip
\begin{tabularx}{\columnwidth}{@{}Yrrr@{}}
\toprule
\textbf{(c) Training data scale} & Edit updates & \mbox{UP\,$\uparrow$} & \mbox{JP\,$\uparrow$} \\
\midrule
25\% & 4,000 & 79.4 & 46.3 \\
50\% & 8,000 & 80.9 & 49.9 \\
\rowcolor{sitours}
100\% (ours) & 16,000 & \textbf{83.3} & \textbf{55.2} \\
\bottomrule
\end{tabularx}
\end{table}

\subsection{Ablations and analysis}
\label{sec:ablation}

\paragraph{Space Token design.}
As shown in Table~\ref{tab:ablation}, removing Space Tokens at inference reduces JP by 22.5 points, even when target descriptions are retained. Disabling Space Token Guidance reduces JP by 6.3 points. These results show that Space Tokens provide the editor with location information that text alone does not fully convey, while guidance helps the editor use it during sampling.

\paragraph{Training design.}
Removing CodeInjector or target-identification training reduces JP by 8.1 and 6.1 points, respectively. Spatial supervision and training on paired and multi-target edits also improve joint completion. Target-identification training helps the editor attend to the selected regions, as shown in Fig.~\ref{fig:target-identification}.

\paragraph{Training data scale.}
We increase the training data from 25\% to 100\% while keeping the number of epochs fixed. JP rises from 46.3\% to 55.2\%. Scaling up training yields consistent gains across all evaluation settings. Detailed ablation settings are provided in Appendix~\ref{app:ablation}.

\section{Related Work}
\label{sec:related_work}

\paragraph{Instruction-driven image editing.}
Instruction-driven editors learn to follow text requests from paired data~\cite{brooks2023instructpix2pix,sitedit_magicbrush,yu2025anyedit}. Subsequent works improve instruction following by jointly encoding source images and text~\cite{fu2024guiding,huang2024smartedit}, modeling context within diffusion transformers~\cite{sitedit_gedit,blackforestlabs2025flux,wu2025qwenimage,wu2026omnigen2}, or reasoning about intended changes before generation~\cite{fang2025got}. Unlike editors that rely on global text prompts and struggle with ambiguous instances, SITEdit binds per-target instructions to discrete Space Tokens so the generator follows the specified regions in a single pass.

\paragraph{Fine-grained and multi-target image editing.}
Localized editing restricts changes via masks or attention regularization~\cite{avrahami2023blended,couairon2023diffedit,ju2024brushnet,simsar2025lime}, while recent methods introduce spatial control through referring expressions, points, boxes, and region features~\cite{pathiraja2025refedit,zhou2025fireedit,sitedit_fineedit,sitedit_adaptedit,sajnani2026appearance} or canvas marks~\cite{xia2025dreamomni3,sitedit_vibeedit}. To bind each local instruction to its region in multi-target editing, existing methods use region planning and regional attention~\cite{sitedit_replan,wan2026intercog,sitedit_mice,sitedit_gide}, or coordinate regional and global denoising branches~\cite{sitedit_lomoe,sitedit_mirage}. However, interfaces tied to fixed input formats~\cite{sitedit_fineedit} or union masks~\cite{sitedit_adaptedit} cannot flexibly separate per-target instructions across mixed interactions. In contrast, SITEdit unifies mixed spatial cues into instruction-bound Space Tokens in a single pass, training the generator to apply each instruction to its target region without spillover.

\paragraph{Region representations and pixel-level perception.}
Multimodal models represent regions via location tokens or mask-aware features~\cite{peng2024grounding,yuan2024osprey}, and use special-token states to condition pixel decoders~\cite{lai2024lisa,liang2026wevisone}. SAMTok instead encodes masks as discrete codewords that a language model can both consume and predict~\cite{zhou2026samtok}. Going beyond perception, SITEdit repurposes these discrete tokens to bridge grounding and generation in a shared MLLM, injecting codebook features via CodeInjector and aligning them with the DiT through Read--Edit training.
\section{Conclusion and Discussion}
\label{sec:conclusion}
We study interactive fine-grained multi-target image editing and present SITEdit, which represents heterogeneous spatial selections as discrete Space Tokens bound to per-target instructions.
Across two base editors on IF-Bench and three external benchmarks, coupling a shared Grounding and Encoding Model (GEM) with Read--Edit training and SITEdit-462K improves multi-target completion and spatial adherence without separate regional denoising branches.
More broadly, our findings suggest that supplying spatial conditions to a diffusion transformer is not enough on its own: explicit token-reading alignment is needed to keep the generator from falling back on semantic shortcuts, and discrete region tokens offer a compact interface bridging multimodal perception and controllable generation.

\paragraph{Limitations and future work.}
Our study focuses on single-round joint editing; extending Space Tokens to multi-turn workflows with iterative user feedback remains open.
In addition, performance on ultra-small targets (below 0.1\% of image area) is bounded by the spatial resolution of two discrete tokens and the underlying diffusion latent grid, while single-point prompts can remain ambiguous when a part shares an interior with its host object.
Higher-resolution region codes and interactive disambiguation are next steps.

\FloatBarrier
\section*{LLM Usage Statement}
We use OpenAI Codex to improve the language and clarity of the manuscript. The research ideas, experimental design, and analysis of the results are the authors' own. The authors take full responsibility for the final manuscript.

{
    \small
    \bibliographystyle{ieeenat_fullname}
    \bibliography{main}
}

\clearpage
\maketitlesupplementary
\appendix
\numberwithin{equation}{section}
\renewcommand{\theequation}{\thesection\arabic{equation}}
\counterwithin{table}{section}
\renewcommand{\thetable}{\thesection\arabic{table}}
\counterwithin{figure}{section}
\renewcommand{\thefigure}{\thesection\arabic{figure}}
\newcommand{\maineqref}[1]{\textup{(\ref{#1})}}

\noindent\textbf{Overview.}
\begin{itemize}
    \item \textbf{Appendix~\ref{app:implementation} (Implementation and Training Details)} covers the architectures of SITEdit-2.1 and SITEdit-2511, the Space Token representation and CodeInjector formulation, Grounding and Encoding Model (GEM) training and held-out localization results, two-stage editor training, and inference procedures.
    \item \textbf{Appendix~\ref{app:data} (SITEdit-462K: Construction and Analysis)} describes the record format, spatial re-annotation and region-guided synthesis pipelines, automated and human quality-control checks, dataset statistics, and qualitative examples.
    \item \textbf{Appendix~\ref{app:benchmark} (IF-Bench: Construction and Evaluation)} covers the benchmark construction pipeline, human annotation review, comparison with 20 existing image-editing benchmarks, input adaptation rules, VLM judge prompts, blind human evaluation, and ethical considerations.
    \item \textbf{Appendix~\ref{app:experiments} (Additional Experiments and Analysis)} reports per-sub-setting IF-Bench results, breakdowns by target size and count, component and data-scale ablations, region-reading and target-following diagnostic probes, external evaluations on MIRA-Bench, MagicBrush, and CompBench, and stage-wise inference timing.
\end{itemize}

\section{Implementation and Training Details}
\label{app:implementation}
\subsection{Model architecture and spatial conditioning}
\label{app:editor}
Table~\ref{tab:model-instantiations} summarizes the architectural and training configurations of our two implementations, SITEdit-2.1 and SITEdit-2511. We first outline the SITEdit-2511 architecture, followed by the network dimensions, single-stream conditioning sequence, and block-causal attention design of SITEdit-2.1. Appendices~\ref{app:grounding}--\ref{app:inference} then describe GEM spatial grounding, two-stage editor training, and inference procedures.

\begin{table*}[t]
\centering\small
\renewcommand{\arraystretch}{1.10}
\caption{\textbf{Configurations of the two SITEdit implementations.} Example counts include repeated sampling across epochs. Parameter counts cover DiT LoRA and CodeInjector, excluding the separately trained grounding LoRA and the 24 training-only calibration parameters.}
\label{tab:model-instantiations}
\begin{tabularx}{\textwidth}{@{}lYY@{}}
\toprule
Configuration & SITEdit-2.1 & SITEdit-2511 \\
\midrule
Base editor & Qwen-Image-2.1 & Qwen-Image-Edit-2511 \\
GEM & Qwen3-VL-8B-SAMTok & Qwen2.5-VL-7B-SAMTok \\
GEM width & 4,096 & 3,584 \\
DiT blocks / width & 32 / 4,096 & 60 / 3,072 \\
DiT LoRA rank / alpha & 32 / 32 & 32 / 32 \\
DiT LoRA parameters & 83,886,080 & 294,912,000 \\
CodeInjector parameters & 3,158,016 & 2,763,264 \\
Global batch size & 32 & 64 \\
Read stage: updates / examples & 6,000 / 192,000 & 3,000 / 192,000 \\
Edit stage: updates / examples & 16,000 / 512,000 & 8,000 / 512,000 \\
Sampling steps / seed & 40 / 42 & 40 / 42 \\
Space Token Guidance & 2.0 & 1.0 \\
Native text CFG & Not used as a separate branch & 4.0 \\
DiT forward evaluations & 80 & 80 \\
\bottomrule
\end{tabularx}
\end{table*}

\paragraph{SITEdit-2511 implementation.}
SITEdit-2511 pairs Qwen2.5-VL-7B-SAMTok (3,584-dimensional hidden states) with the Qwen-Image-Edit-2511 DiT, which comprises 60 joint-attention blocks of hidden width 3,072 (24 attention heads of dimension 128). CodeInjector maps the 256-dimensional mask codebook vectors into the 3,584-dimensional conditioning space via three biased linear projections. We apply read--write attention supervision at zero-indexed blocks $[11,19,26,34,41,49]$ and adapt the attention, feed-forward, text-projection, and modality-modulation layers with rank-32 LoRA (parameter counts in Table~\ref{tab:model-instantiations}).

\paragraph{SITEdit-2.1 implementation.}
\begin{table*}[t]
\centering\small
\renewcommand{\arraystretch}{1.12}
\caption{\textbf{SITEdit-2.1 module roles and update status.} Dimensions and parameter counts are given in Table~\ref{tab:model-instantiations}; the mask-tokenizer and CodeInjector structures are specified below. The grounding LoRA is trained separately and enabled only during spatial grounding.}
\label{tab:network}
\begin{tabularx}{\textwidth}{@{}l Y Y@{}}
\toprule
Component & Configuration & Updates in SITEdit\\
\midrule
GEM & Shared grounding and condition encoder & Frozen base; grounding LoRA enabled only for grounding\\
Mask tokenizer & Two-level residual vector quantization & Frozen\\
DiT & Single-stream multimodal denoiser & Frozen base; DiT LoRA trained\\
DiT LoRA & Attention and feed-forward adapters & Trained jointly with CodeInjector\\
CodeInjector & Three biased codebook-feature projections & Trained jointly with DiT LoRA\\
Read--write calibration & Scale and bias for two directions at six layers & 24 parameters, training only\\
VAE & Base editor's image codec & Frozen\\
\bottomrule
\end{tabularx}
\end{table*}
In SITEdit-2.1, rank-32 DiT LoRA adapters are attached to the attention and feed-forward projections (\texttt{to\_q}, \texttt{to\_k}, \texttt{to\_v}, \texttt{to\_out.0}, \texttt{proj}, \texttt{out}, and \texttt{gate\_layer}) and optimized jointly with CodeInjector, while the 24 scalar calibration parameters are used only for auxiliary attention supervision during training (Table~\ref{tab:network}). Following the base editor's image preprocessing pipeline, we preserve aspect ratios and resize inputs to match the latent grid up to a maximum target area of $1024^2$ pixels, where each 64-channel latent token corresponds to a $16\times16$ pixel patch. When source and target resolutions differ, region coverage maps and spatial indices are computed on each grid independently.

\paragraph{Space Token representation.}
We adopt the pretrained SAMTok mask tokenizer~\cite{zhou2026samtok}, which combines a SAM2-based region encoder--decoder with two-level residual vector quantization and remains frozen throughout all training stages. Given a source image $\Isrc$ and a binary region mask $S_k$, the mask encoder $\mathcal{E}_{\mathrm{mask}}$ produces two discrete codebook indices:
\begin{equation}
(q_k^0,q_k^1)=\mathcal{E}_{\mathrm{mask}}(\Isrc,S_k),\qquad q_k^0,q_k^1\in\{0,\ldots,255\}.
\end{equation}
The two quantization levels use separate $256\times256$ codebooks, mapped to vocabulary offsets $0$--$255$ and $256$--$511$, respectively. Together with start and end delimiters, they form a four-token Space Token sequence:
\begin{equation}
\mathcal{M}_k=[\mathrm{mt}_{\mathrm{start}},\mathrm{mt}_{q_k^0},\mathrm{mt}_{256+q_k^1},\mathrm{mt}_{\mathrm{end}}],
\end{equation}
serialized in text as \texttt{<|mt\_start|>}, two code tokens \texttt{<|mt\_XXXX|>}, and \texttt{<|mt\_end|>}. These 512 code tokens and two boundary markers correspond to 514 dedicated entries already present in GEM's pretrained vocabulary.

Conditioned on $\Isrc$, the frozen mask decoder $\mathcal{D}_{\mathrm{mask}}$ reconstructs a binary mask from $\mathcal{M}_k$:
\begin{equation}
\widetilde S_k=\mathcal{D}_{\mathrm{mask}}(\Isrc,\mathcal{M}_k).
\end{equation}
Because both encoding and decoding are conditioned on $\Isrc$, the discrete codes capture image-specific spatial regions rather than fixed semantic categories or absolute coordinates. For each annotated region, we store both the ground-truth mask $S_k$ and its decoded reconstruction $\widetilde S_k$, applying round-trip IoU filtering when constructing editing records, target-identification samples, and grounding supervision (Appendices~\ref{app:grounding_data} and~\ref{app:derived}).

Before mask encoding, $\Isrc$ and all binary masks $S_k$ are resized to $1024\times1024$ pixels; decoded masks are bilinearly interpolated back to the source resolution and thresholded at 0.5, with the mask tokenizer running in FP32. At inference time, explicit mask encoding $\mathcal{E}_{\mathrm{mask}}$ is invoked only when the user supplies a pixel mask. Language references, points, and boxes are processed directly by GEM with its grounding LoRA enabled, and the predicted Space Tokens are passed straight to the editor without pixel-mask decoding; $\mathcal{D}_{\mathrm{mask}}$ is used only for offline supervision construction, data filtering, and localization evaluation.

\paragraph{Request format and identifier binding.}
Each request contains one source image and numbered units, each with a full sub-instruction, a reference-presence flag, and a locator. There are seven valid combinations: language only, or a point, box, or mask with or without a target description. A unit without a target description must include a spatial cue. The example below shows the coordinate convention and per-unit fields; its coordinates and codes are illustrative.
\begin{lstlisting}
{
  "coordinate_system": "normalized_0_1000",
  "targets": [
    {
      "label": "U1",
      "instruction": "Remove the red car on the left.",
      "has_ref": true,
      "locator": "none"
    },
    {
      "label": "U2",
      "instruction": "Change the selected region to blue.",
      "has_ref": false,
      "locator": "point",
      "region": {"point": [420, 610]}
    },
    {
      "label": "U3",
      "instruction": "Replace the chair with a wooden stool.",
      "has_ref": true,
      "locator": "box",
      "region": {"box": [100, 200, 350, 700]}
    },
    {
      "label": "U4",
      "instruction": "Remove the selected region.",
      "has_ref": false,
      "locator": "mask",
      "region": {
        "mask_2d": "<|mt_start|><|mt_0034|><|mt_0488|><|mt_end|>"
      }
    }
  ]
}
\end{lstlisting}

Point coordinates are normalized by the image width and height and rounded to integers in $[0,1000]$, while bounding boxes use half-open intervals $[x_1,y_1,x_2,y_2)$ with top-left coordinates rounded down and bottom-right coordinates rounded up. User-supplied masks are represented directly by their encoded Space Token sequences.

The grounding output is a JSON array with one entry per input unit:
\begin{lstlisting}
[
  {
    "label": "U1",
    "mask_2d": "<|mt_start|><|mt_0001|><|mt_0257|><|mt_end|>"
  },
  {
    "label": "U2",
    "mask_2d": "<|mt_start|><|mt_0002|><|mt_0258|><|mt_end|>"
  },
  {
    "label": "U3",
    "mask_2d": "<|mt_start|><|mt_0003|><|mt_0259|><|mt_end|>"
  },
  {
    "label": "U4",
    "mask_2d": "<|mt_start|><|mt_0034|><|mt_0488|><|mt_end|>"
  }
]
\end{lstlisting}

Each predicted Space Token sequence is bound to its corresponding sub-instruction via the unit identifier \texttt{U}$k$ after verifying JSON structure, identifier completeness, and codebook index ranges ($0$--$255$ and $256$--$511$). Named instructions retain their referring expressions alongside the Space Tokens, whereas blind (no-ref, without target descriptions) instructions pair ``the selected region'' with the Space Tokens; for object addition, the region specifies the placement or attachment site on the source image.

\paragraph{Condition encoding and CodeInjector.}
With its grounding LoRA disabled, GEM encodes the multimodal conditioning sequence into pre-RMSNorm hidden states $\mathbf{h}\in\mathbb R^{L\times4096}$. Expanding Eq.~\maineqref{eq:injector} at the two Space Token positions and the end marker of unit $k$ yields
\begin{equation}
\begin{aligned}
\widetilde{\mathbf{h}}_{p_{k,0}}&=\mathbf{h}_{p_{k,0}}+W_0\boldsymbol e^0_{q_k^0}+b_0,\\
\widetilde{\mathbf{h}}_{p_{k,1}}&=\mathbf{h}_{p_{k,1}}+W_1\boldsymbol e^1_{q_k^1}+b_1,\\
\widetilde{\mathbf{h}}_{p_{k,\mathrm e}}&=\mathbf{h}_{p_{k,\mathrm e}}+W_2\!\left(\boldsymbol e^0_{q_k^0}+\boldsymbol e^1_{q_k^1}\right)+b_2,
\end{aligned}
\label{eq:injector_expanded}
\end{equation}
where $\boldsymbol e^0_{q_k^0},\boldsymbol e^1_{q_k^1}\in\mathbb{R}^{256}$ are the frozen first- and second-level codebook embeddings, and $p_{k,0},p_{k,1},p_{k,\mathrm e}$ index the two Space Tokens and the end marker \texttt{<|mt\_end|>}. Each linear projection $W_m\in\mathbb{R}^{4096\times256}$ and bias $b_m\in\mathbb{R}^{4096}$ ($m\in\{0,1,2\}$) updates the two code positions and their closing delimiter while leaving the start marker and text tokens unchanged (parameter counts in Table~\ref{tab:model-instantiations}).

All projections and biases in CodeInjector are zero-initialized so that $\widetilde{\mathbf{h}}=\mathbf{h}$ at the start of training. The single-stream DiT processes the concatenated sequence
\begin{equation}
\begin{gathered}
\bigl[\text{text prefix}\mid\text{source latents}\mid\\
\text{instruction with Space Tokens}\mid\text{target latents}\bigr],
\end{gathered}
\end{equation}
where block-causal attention allows instruction tokens to attend to preceding source latents and target latents to attend to the full conditioning and target sequence. CodeInjector adds continuous spatial residuals directly through the DiT's conditioning pathway without extra mask channels, hard regional attention masks, or post-hoc latent blending, while the supervision in Section~\ref{sec:editing} aligns these tokens with image regions.

\subsection{GEM grounding: training and evaluation}
\label{app:grounding}
\label{app:grounding_data}
\label{app:grounding_results}
This subsection details the grounding supervision, dataset composition, training hyperparameters, and held-out localization evaluation for the Qwen3-VL-8B-SAMTok GEM in SITEdit-2.1; SITEdit-2511 follows the same protocol on Qwen2.5-VL-7B-SAMTok (Table~\ref{tab:model-instantiations}).

\paragraph{Supervision objective.}
During grounding training, we freeze GEM's vision encoder, multimodal projector, and language backbone, updating only the grounding LoRA parameters $\Delta_{\mathrm{ground}}$. Ground-truth source regions $S_k$ (or attachment anchors for object addition) are tokenized into target Space Token sequences $\mathcal{M}_k$ by $\mathcal{E}_{\mathrm{mask}}$.

Given a source image $\Isrc$ and a multi-unit request $\mathcal Q=\{(\mathrm U_k,T_k,L_k)\}_{k=1}^{K}$ with sub-instructions $T_k$ and optional spatial locators $L_k$, GEM autoregressively generates
\begin{equation}
\begin{aligned}
\widehat z&=\operatorname{Generate}_{\theta,\Delta_{\mathrm{ground}}}(\Isrc,\mathcal Q)\\
&=\left[(\mathrm U_k,\widehat{\mathcal{M}}_k)\right]_{k=1}^{K},
\end{aligned}
\label{eq:grounding}
\end{equation}
binding each predicted sequence $\widehat{\mathcal{M}}_k$ to its sub-instruction via $\mathrm U_k$ (Section~\ref{sec:grounding}). User-supplied mask tokens are preserved directly, and requests where all units supply explicit masks bypass autoregressive generation.

We compute the cross-entropy loss over assistant-response tokens partitioned into three groups (Table~\ref{tab:ground_groups}): Space Tokens predicted from language, points, or boxes (\texttt{pred}), Space Tokens copied from user-supplied masks (\texttt{copy}), and structural JSON/identifier tokens (\texttt{fmt}). \begin{table}[t]
\centering\small
\renewcommand{\arraystretch}{1.12}
\caption{\textbf{Token groups and weights for grounding supervision.} Loss terms are normalized within each non-empty group before weighted averaging (Eq.~\eqref{eq:ground_loss}).}
\label{tab:ground_groups}
\begin{tabularx}{\columnwidth}{@{}l Y r@{}}
\toprule
Group & Answer positions & Weight $\omega_g$\\
\midrule
pred & Two Space Tokens predicted from language, a point, or a box & 1.0\\
copy & Two copied Space Tokens for a supplied mask & 0.25\\
fmt & JSON syntax, identifiers, delimiters, and EOS & 0.25\\
\bottomrule
\end{tabularx}
\end{table}

For a ground-truth token sequence $y=(y_1,\ldots,y_{|y|})$, let $J_g$ index the token positions belonging to group $g$ and $\mathcal G$ denote the set of nonempty groups in the sample. The group-balanced grounding loss is
\begin{equation}
\begin{aligned}
\overline\ell_g&=-\frac{1}{|J_g|}\sum_{j\in J_g}
\log p_{\theta,\Delta_{\mathrm{ground}}}(y_j\mid y_{<j},\Isrc,\mathcal Q),\\
\mathcal L_{\mathrm{ground}}&=
\frac{\sum_{g\in\mathcal G}\omega_g\overline\ell_g}{\sum_{g\in\mathcal G}\omega_g},
\end{aligned}
\label{eq:ground_loss}
\end{equation}
with $\omega_{\mathrm{pred}}=1$ and $\omega_{\mathrm{copy}}=\omega_{\mathrm{fmt}}=0.25$. Normalizing within each group prevents long JSON wrappers or multi-unit formatting tokens from dominating the gradient and focuses optimization on predicting Space Tokens over the frozen mask tokenizer vocabulary without auxiliary IoU/Dice losses or reinforcement learning.

\paragraph{Grounding data and interaction sampling.}
The grounding corpus combines SITEdit-462K editing annotations with a dense segmentation pool, totaling 160k training requests (457k targets across 75k source images), alongside 1,000 development and 999 held-out test requests. Training proceeds from a 32k-request warm-up split to a 128k-request main split spanning $K\in\{1,\ldots,5\}$ targets per request (Table~\ref{tab:ground_training}).

Targets in the main split cover $[0.00003,0.30]$ of the image area and satisfy a mask-tokenizer round-trip IoU threshold of at least 0.7. Point prompts are sampled from deep object interiors (50\%), uniform interiors (40\%), and near-boundary interiors (10\%). Quantized training coordinates must lie inside both $S_k$ and $\widetilde S_k$, whereas evaluation points are sampled directly from $S_k$. Box prompts use tight bounding boxes without geometric augmentation.

Multi-target requests mix at least two interaction forms and include at least one target requiring token prediction; in 25\% of requests, unit identifiers are permuted relative to their spatial order so that GEM learns strict identifier-based binding. Dense-region targets (36.4\% of the main split) use neutral segmentation prompts, whereas editing targets retain their editing instructions. The training set also includes 12k paired grounding groups that hold the source image, unit identifiers, and blind wording fixed while switching a single point or box cue to an alternate instance; both members are co-sampled within the same optimizer step under Eq.~\eqref{eq:ground_loss}.

\begin{table}[t]
\centering\small
\renewcommand{\arraystretch}{1.12}
\caption{\textbf{Grounding data and LoRA training configuration.} Training-data and requests-seen counts are rounded to the nearest 1k, and completed optimizer updates to the nearest 0.1k; k denotes 1,000. Checkpoint steps, evaluation counts, and configuration parameters are reported exactly.}
\label{tab:ground_training}
\begin{tabularx}{\columnwidth}{@{}>{\raggedright\arraybackslash}p{0.35\columnwidth} Y@{}}
\toprule
Setting & Value\\
\midrule
Training requests / targets / source images & 160k / 457k / 75k\\
Development / test requests & 1,000 / 999\\
Warm-up / main requests & 32k / 128k\\
Main requests with $K=1,2,3,4,5$ & 19k / 19k / 26k / 51k / 13k\\
Paired request groups & 12k\\
Requests seen by the selected model (all / main set) & 128k / 96k\\
\midrule
LoRA targets & 252 language attention/MLP modules\\
Rank / alpha / dropout & 64 / 128 / 0.05\\
Optimizer & AdamW; weight decay 0.01\\
Peak learning rate & $2\times10^{-5}$\\
Schedule & 3\% linear warm-up, cosine decay to 10\% of peak\\
Gradient clipping & 1.0\\
Base / LoRA precision & BF16 / FP32\\
Hardware & 8 H100 GPUs\\
Effective batch & 64 (one request/GPU, eight accumulation steps)\\
Image pixel limit & 2,097,152\\
Context limit & 8,192 tokens\\
Traversal & Warm-up set once, then main set once\\
Complete updates & 2.5k\\
Checkpoint selection & Development strict mIoU of targets requiring prediction; earlier checkpoint breaks ties\\
Selected checkpoint & Step 2k\\
Decoding & Greedy, at most 512 new tokens\\
\bottomrule
\end{tabularx}
\end{table}

Table~\ref{tab:ground_training} summarizes the grounding setup. We select the step-2k checkpoint by development-set strict mIoU.

\paragraph{Held-out grounding results.}
We evaluate the step-2k GEM checkpoint on the 999 held-out test requests (3,547 total units: 2,535 requiring prediction from language, point, or box inputs, and 1,012 supplying explicit mask codes). Each predicted Space Token sequence $\widehat{\mathcal{M}}_k$ is decoded via $\mathcal{D}_{\mathrm{mask}}$ and compared with the ground-truth mask $S_k$; any request that violates JSON formatting, identifier matching, or codebook range constraints receives zero IoU on all predicted units in that request. Table~\ref{tab:gem_grounding} reports the resulting strict mIoU across interaction modalities.

\begin{table}[t]
\centering\small
\renewcommand{\arraystretch}{1.12}
\caption{\textbf{GEM grounding on the held-out test set.} Only the 2,535 targets requiring prediction from language, point, or box inputs are included.}
\label{tab:gem_grounding}
\begin{tabularx}{\columnwidth}{@{}lRR@{}}
\toprule
Input & Targets & Strict mIoU (\%) $\uparrow$\\
\midrule
Language & 508 & 77.66\\
Point & 1,013 & 73.85\\
Box & 1,014 & 79.53\\
\midrule
All predicted targets & 2,535 & 76.89\\
\bottomrule
\end{tabularx}
\end{table}

GEM produces valid, well-formed outputs on 997 of the 999 test requests (99.80\%), achieving $\operatorname{IoU}\ge0.5$ simultaneously on all units in 763 requests (76.38\%) and an overall strict mIoU of 76.89\%. On the 1,012 supplied-mask units, raw autoregressive generation reproduces the input Space Tokens with 100\% exact match even before deterministic mask-token preservation.

\subsection{Editor training}
\label{app:training}
Both implementations use the objectives for the Read stage and the Edit stage in Section~\ref{sec:editing}. We describe the SITEdit-2511 schedule first; the subsequent detailed schedule and Table~\ref{tab:recipe} refer to SITEdit-2.1. Table~\ref{tab:model-instantiations} compares their batch sizes, update counts, and total numbers of sampled examples.

\paragraph{SITEdit-2511 training schedule.}
SITEdit-2511 doubles the global batch size and halves the training and warm-up updates relative to SITEdit-2.1, keeping the sampled-example count identical in each stage (Table~\ref{tab:model-instantiations}). Each stage uses a single cosine learning-rate schedule with linear warm-up and fixed auxiliary-loss coefficients, with the learning-rate values in Table~\ref{tab:recipe}. Checkpoint selection and inference settings are specified in Appendix~\ref{app:inference}.

\paragraph{Training-sample construction.}
\label{app:derived}
We encode source selections $S_k$ from SITEdit-462K into Space Token sequences $\mathcal{M}_k$ and store their decoded masks $\widetilde S_k$ and round-trip IoUs. These masks build both the editing conditions and target-identification supervision. We also sample a subset of editing pairs with text-only instructions (without Space Tokens) to preserve general instruction-following ability.

In Pipeline A (spatial re-annotation), region encoding and decoding are performed immediately after SAM3 segmentation, whereas in Pipeline B (region-guided synthesis) they are performed during record assembly once generated edits pass quality verification. Every retained editing unit in SITEdit-462K carries valid Space Tokens and satisfies
\begin{equation}
\operatorname{IoU}(\mathcal{D}_{\mathrm{mask}}(\Isrc,\mathcal{M}_k),S_k)\ge0.5,
\label{eq:roundtrip}
\end{equation}
so that the discrete token conditions match the pixel-level region supervision (the main grounding split enforces a stricter threshold of 0.7; Appendix~\ref{app:grounding_data}). This round-trip filtering is incorporated into the stage-wise counts in Tables~\ref{tab:edit_funnel}--\ref{tab:seg_funnel} and the final SITEdit-462K totals. For object addition, $S_k$ preferentially marks the local attachment site or, when that site is too thin for reliable tokenization, the supporting host object.

Target-identification samples are drawn from a curated dense region pool of 1,244,227 regions across 21,132 source images (Table~\ref{tab:target_pool}), which stores ground-truth masks, Space Tokens, decoded masks, round-trip IoUs, and inter-region relations (same-class instances, part--whole hierarchies, partial overlaps, and adjacent objects). Each target-identification sample highlights one to five regions, with area-stratified sampling in the Read stage so that ultra-small regions ($<0.1\%$ of image area) account for 14.4\% of single-region identification examples, alongside approximately 24K twin identification pairs (Appendices~\ref{app:target_identification} and~\ref{app:recipe}).

In both stages, pixel masks serve solely as ground-truth supervision targets rather than additional DiT input channels. Target-identification samples from the dense pool and grounding samples for GEM are counted separately from the 384,533 editing records and 462,273 editing units of SITEdit-462K.
\begin{table}[t]
\centering\small
\renewcommand{\arraystretch}{1.12}
\caption{\textbf{Region pool for target-identification samples.} These annotations are excluded from the editing-record and editing-unit totals of SITEdit-462K.}
\label{tab:target_pool}
\begin{tabularx}{\columnwidth}{@{}Y r@{}}
\toprule
Item & Count\\
\midrule
Source images & 21,132\\
Usable regions & 1,244,227\\
\bottomrule
\end{tabularx}
\end{table}

\paragraph{Target-identification images.}
\label{app:target_identification}
For a single selection, the highlighted target is
\begin{equation}
I_{\mathrm{hl}}=(\mathbf 1-\alpha Y_k)\odot\Isrc+\alpha Y_k\odot c,
\label{eq:highlight}
\end{equation}
where $c$ is a preset RGB color, $\alpha\in[0,1]$ is the blending strength, and $\odot$ denotes element-wise multiplication.
The supervision mask in Eq.~\eqref{eq:highlight} is obtained from the frozen region decoder:
\begin{equation}
Y_k=\widetilde S_k=\mathcal{D}_{\mathrm{mask}}(\Isrc,\mathcal{M}_k).
\end{equation}
Constructing $I_{\mathrm{hl}}$ and the read/write attention positives from the decoded mask $\widetilde S_k$ ensures that the supervision target matches the exact spatial extent represented by $\mathcal{M}_k$. After image preprocessing, $Y_k$ is bilinearly interpolated onto the target canvas and alpha-blended with $\Isrc$ according to Eq.~\eqref{eq:highlight}.

\paragraph{Colors and blending.}
Training uses a semi-transparent color overlay with $\alpha=0.5$. The RGB palette is red $(255,0,0)$, green $(0,255,0)$, blue $(0,0,255)$, yellow $(255,255,0)$, magenta $(255,0,255)$, cyan $(0,255,255)$, orange $(255,128,0)$, and purple $(128,0,255)$, in the same value range as the source image.

\paragraph{Multi-target assembly.}
For multi-region identification samples, color overlays are applied sequentially in unit order and clipped to the valid RGB range; twin identification pairs hold the source image, instruction wording, and overlay color fixed while swapping the Space Token sequence (Appendix~\ref{app:recipe}).

\paragraph{Flow matching and timestep weighting.}
\label{app:flow_details}
Let $x_0$ and $x_{\mathrm{src}}$ be the VAE latents of the target and source images, $\epsilon\sim\mathcal N(0,\mathbf I)$ be noise, and $\sigma\in[0,1]$ be the noise level. The base editor's 1,000 training timesteps use $t=1000\sigma$. For a sample and timestep,
\begin{equation}
\begin{aligned}
x_\sigma&=(1-\sigma)x_0+\sigma\epsilon,\\
v^\star&=\epsilon-x_0,\\
e_i&=\frac{1}{d_v}\left\|g_\phi(x_\sigma,t,\widetilde{\mathbf{h}},x_{\mathrm{src}})_i-v_i^\star\right\|_2^2,\\
\mathcal L_{\mathrm{FM}}&=\frac{1}{|\mathcal I|}\sum_{i\in\mathcal I}e_i.
\end{aligned}
\label{eq:flow}
\end{equation}
Here $g_\phi$ is the DiT velocity predictor, $v^\star$ is the target velocity, $d_v$ is the feature dimension at each target-latent position, and $\mathcal I$ contains all such positions. Training averages the per-sample losses.
The region-balanced and neighbor-preservation losses add spatially weighted supervision to this full-image objective. Following the base scheduler, for timestep set $\mathcal T$ we define
\begin{equation}
\begin{aligned}
a(t)&=\exp\!\left(-\frac{(t-500)^2}{2\cdot500^2}\right),\\
a_{\min}&=\min_{\tau\in\mathcal T}a(\tau),\\
w(t)&=\frac{a(t)-a_{\min}}{|\mathcal T|^{-1}\sum_{\tau\in\mathcal T}[a(\tau)-a_{\min}]}.
\end{aligned}
\end{equation}
Normalized to unit mean across $\mathcal T$, $w(t)$ weights the flow-matching, region-balanced, and neighbor-preservation terms in Eq.~\maineqref{eq:total}, whereas $\mathcal{L}_{\mathrm{attn}}$ is unweighted by $w(t)$. Setting all four auxiliary coefficients ($\lambda_r, \lambda_n, \lambda_{\mathrm{read}}, \lambda_{\mathrm{write}}$) in the overall objective $\mathcal{L} = w(t)(\mathcal{L}_{\mathrm{FM}} + \lambda_r\mathcal{L}_{\mathrm{region}} + \lambda_n\mathcal{L}_{\mathrm{nb}}) + \mathcal{L}_{\mathrm{attn}}$ (Eq.~\maineqref{eq:total}) to zero reduces the objective to the timestep-weighted flow-matching loss $w(t)\mathcal{L}_{\mathrm{FM}}$.

\paragraph{Region-balanced and neighbor-preservation losses.}
\label{app:region_loss}
For each supervision region $\Omega_k$, we apply the target-canvas geometric transformation and compute its mean pixel coverage $c_{k,i}\in[0,1]$ within each $16\times16$ latent cell $i$, from which the region-balanced loss forms the locally pooled weight
\begin{equation}
\widetilde c_{k,i}=\max_{j\in\mathcal N_{3\times3}(i)}c_{k,j}.
\end{equation}
Target-identification samples set the positive region to $Y_k=\widetilde S_k$ (Appendix~\ref{app:target_identification}), whereas editing samples prioritize the actual-change mask $C_k$ and fall back to a nonempty support region $R_k$ or the source selection $S_k$ when $C_k$ is unavailable or empty. In multi-unit editing records where several units share a change map, we form $A_k=S_k\cup R_k$ and dilate it by $r=\max(4,\operatorname{round}(0.01\sqrt{H^2+W^2}))$ source pixels. We then intersect this dilated region with the recorded change mask to obtain each unit's local change support, falling back to $A_k$ if the intersection is empty.

Negative neighbor regions are constructed from nearby object instances, the target's host object, and the alternate selection in a twin edit pair. When dense annotations are available, we select candidate instances whose bounding-box distance to the target is within 5\% of the image diagonal. We keep at most six nearest regions and up to two host objects, then subtract the union of all active masks $\bigcup_k (S_k \cup R_k \cup C_k)$ to form a nonconflicting neighbor mask $N$. Denoting the resulting latent-cell coverage of $N$ by $d_i$, the neighbor-preservation loss is defined as
\begin{equation}
\mathcal L_{\mathrm{nb}}=
\frac{\sum_i\ind[d_i>0.25]e_i}{\sum_i\ind[d_i>0.25]}.
\end{equation}
Because $\mathcal{L}_{\mathrm{nb}}$ penalizes the velocity prediction error $e_i$ against the ground-truth target latent across $N$, it penalizes changes in background and neighboring regions directly in the velocity prediction. Equation~\maineqref{eq:region} averages over nonempty positive regions $\mathcal{K}^+$, and either regional term evaluates to zero whenever its support set is empty.

\paragraph{Read--write attention supervision.}
\label{app:readwrite}

\paragraph{Supervision signals.}
At each supervised layer $\ell$, let $P_k$ denote the four token positions of the $k$th Space Token sequence, $H_a$ the number of attention heads, and $d_h$ the head dimension. Using the modulated, normalized, and rotary-position-encoded queries and keys from the forward attention computation, we define the pre-softmax write logits from target-latent queries to Space Token keys as
\begin{equation}
a^{\mathrm w}_{\ell,k,i}=\frac{1}{H_a|P_k|}
\sum_{h=1}^{H_a}\sum_{p\in P_k}
\frac{\langle Q^{\mathrm{tgt}}_{\ell,h,i},K_{\ell,h,p}\rangle}{\sqrt{d_h}},
\end{equation}
and the pre-softmax read logits from Space Token queries to source-image latent keys as
\begin{equation}
a^{\mathrm r}_{\ell,k,j}=\frac{1}{H_a|P_k|}
\sum_{h=1}^{H_a}\sum_{p\in P_k}
\frac{\langle Q_{\ell,h,p},K^{\mathrm{src}}_{\ell,h,j}\rangle}{\sqrt{d_h}}.
\end{equation}
These pre-softmax scores enter the auxiliary loss on the target (write) and source (read) latent grids.

\paragraph{Positives and upweighted negatives.}
Editing samples define write positives from $S_k\cup C_k$ and read positives from $\widetilde S_k$, whereas target-identification samples use the decoded region $\widetilde S_k$ in both directions. Latent cells with pixel coverage above $0.5$ are labeled positive ($y_i=1$); if a nonempty region has no cell above $0.5$, its maximum-coverage cell is assigned as positive so that ultra-small targets retain supervision.

For either direction, let $y_i\in\{0,1\}$ denote the binary label and $b_i\in\{0,1\}$ indicate a hard-negative cell drawn from valid neighbor regions, the alternate selection in a twin edit pair, or other units' positive regions in the same direction. Upweighting negative cells with $b_i=1$ by a factor $\rho=8$ yields the class-balanced per-cell weights
\begin{equation}
\begin{aligned}
r_i&=(1-y_i)[1+(\rho-1)b_i],\\
\omega_i&=\frac{y_i}{2\sum_jy_j}+\frac{r_i}{2\sum_jr_j},
\end{aligned}
\end{equation}
where any term with a zero denominator is omitted. When both positive and negative cells are present, each class receives half of the total weight so that large background areas do not dominate small positive regions.

\paragraph{Auxiliary logit loss.}
Each supervised layer $\ell$ and direction $d\in\{\mathrm w,\mathrm r\}$ maintains a learnable scalar scale and bias $(s_\ell^d,b_\ell^d)$ initialized to $(1,0)$:
\begin{equation}
\begin{aligned}
z^d_{\ell,k,i}&=4s_\ell^d\left(a^d_{\ell,k,i}
-\operatorname{mean}_j a^d_{\ell,k,j}\right)+b_\ell^d,\\
(s_\ell^d,b_\ell^d)_{\mathrm{init}}&=(1,0).
\end{aligned}
\end{equation}
Averaging over valid layer--unit pairs $\mathcal V_d$, the directional attention loss is computed via numerically stable binary cross-entropy (\texttt{BCEWithLogits}, where $\operatorname{BCEWithLogits}(z,y)=\log(1+e^z)-yz$):
\begin{equation}
\mathcal L_d=\frac{1}{|\mathcal V_d|}
\sum_{(\ell,k)\in\mathcal V_d}\sum_i\omega^d_{k,i}
\operatorname{BCEWithLogits}(z^d_{\ell,k,i},y^d_{k,i}),
\end{equation}
yielding $\mathcal L_{\mathrm{write}}$ and $\mathcal L_{\mathrm{read}}$ (and evaluating to zero if $\mathcal V_d$ is empty). In SITEdit-2.1, we supervise six zero-indexed DiT layers ($6, 10, 14, 18, 22, 26$), totaling $6\times2\times2=24$ scalar calibration parameters that are used solely to evaluate the auxiliary loss during training and discarded at inference without altering forward attention weights.

\paragraph{Two-stage training and paired sampling.}
\label{app:recipe}
The Read stage starts from the pretrained DiT and GEM backbone, new DiT LoRA, zero-initialized CodeInjector, and new calibration parameters. The Edit stage initializes from the final Read-stage checkpoint and optimizes Eq.~\maineqref{eq:total}. Table~\ref{tab:recipe} gives the complete SITEdit-2.1 stage configuration; Table~\ref{tab:model-instantiations} compares both implementations.

\paragraph{Edit-stage samples.}
The Edit stage jointly samples three types of examples from SITEdit-462K (Appendix~\ref{app:derived}). These include Space Token-conditioned editing (single-target requests, twin edit pairs, and multi-target requests) and text-only editing without Space Tokens (with read--write attention losses set to zero). Target-identification examples are also retained to preserve region-reading alignment during editing adaptation.

\begin{table*}[t]
\centering\small
\renewcommand{\arraystretch}{1.00}
\caption{\textbf{Two-stage training configuration for SITEdit-2.1.}}
\label{tab:recipe}
\begin{tabularx}{\textwidth}{@{}l Y Y@{}}
\toprule
Setting & Read stage & Edit stage\\
\midrule
Initialization & Pretrained DiT and new adaptation parameters & Checkpoint at update 6,000 of the Read stage\\
Optimizer & AdamW & AdamW\\
AdamW $(\beta_1,\beta_2)$ / $\epsilon$ & $(0.9,0.999)$ / $10^{-8}$ & $(0.9,0.999)$ / $10^{-8}$\\
\shortstack[l]{Weight decay: DiT LoRA /\\CodeInjector and calibration} & 0.01 / 0 & 0.01 / 0\\
Frozen DiT / GEM / VAE precision & BF16 & BF16\\
Trainable / optimizer-state precision & FP32 / FP32 & FP32 / FP32\\
GPUs / samples per GPU / accumulation & 32 / 1 / 1 & 32 / 1 / 1\\
Target identification / editing & 80\% / 20\% & 10\% / 90\%\\
Training examples & Single-selection target identification 60\% (including paired examples); multi-selection target identification 20\%; segmentation-derived editing 20\% & Space Token-conditioned single-target, twin, and multi-target edits; edits without Space Tokens; target-identification samples\\
Examples per update & 32 & 32\\
Updates & 6,000 & 16,000\\
Peak learning rate & $10^{-4}$ & $5\times10^{-5}$\\
Warm-up updates & 50 & 100\\
Cosine endpoint learning rate & $10^{-5}$ & $5\times10^{-6}$\\
Learning-rate decay & Cosine over 6,000 updates & Cosine over 16,000 updates\\
Region-balanced / neighbor-preservation weight & 1 / 1 & 1 / 1\\
Write / read attention-supervision weight & 0.05 / 0.05 & 0.05 / 0.05\\
Negative upweighting $\rho$ & 8 & 8\\
\bottomrule
\end{tabularx}
\end{table*}

Training batches are drawn according to the fixed stage-wise task proportions in Table~\ref{tab:recipe}. Complete twin pairs are co-sampled within the same optimizer update, covering both target-identification twin pairs (Appendix~\ref{app:target_identification}) and editing twin pairs (including the verbatim-identical blind-instruction subset; Appendix~\ref{app:data_stats}), to supervise target disambiguation under matched non-spatial conditions. Each sample is optimized via its per-sample loss without cross-sample contrastive terms, and multi-target units follow a consistent ordering across instructions and Space Token sequences.

\subsection{Inference procedure}
\label{app:inference}
Both implementations share the grounding, token validation, and condition-construction steps below. Denoising uses the sampling configuration of the corresponding editor:
\begin{enumerate}
\item Tokenize any user-supplied masks via $\mathcal{E}_{\mathrm{mask}}$ and serialize all unit instructions and spatial locators into the structured request format.
\item If one or more units require spatial grounding (language, point, or box), enable the grounding LoRA in GEM and autoregressively predict the unit-indexed Space Token sequences $\widehat{\mathcal{M}}_k$; otherwise, bypass generation.
\item Validate output formatting, unit identifiers, and codebook index ranges, retaining the encoded input tokens $\mathcal{M}_k$ for user-supplied masks.
\item Bind each Space Token sequence to its sub-instruction, disable the grounding LoRA, encode the multimodal sequence with GEM, and inject codebook residuals via CodeInjector ($\widetilde{\mathbf{h}} = \mathbf{h} + \Delta_{\mathrm{code}}$).
\item Starting from Gaussian noise in the target latent space, denoise the target using the sampling settings specified below and decode the final latent with the frozen VAE.
\end{enumerate}
For SITEdit-2.1, Eq.~\maineqref{eq:guidance} combines the velocity predictions $v^+$ and $v^-$ under the positive condition $P^+$ (which retains all Space Token sequences) and the negative condition $P^-$ (which strips all Space Token sequences while preserving the source image, editing text, and noisy target latent). Because removing Space Tokens alters the token context, $P^-$ is re-encoded through GEM rather than obtained by zeroing hidden states in $P^+$. All targets in a request share a single pair of positive and negative branches, requiring just two DiT evaluations per sampling step without per-target guidance branches.

The DiT consumes $\widetilde{\mathbf{h}}$ directly, without decoding Space Tokens into pixel masks or applying hard attention masks. The shared GEM and LoRA-switching procedure above requires no external detector, standalone segmenter, or separate VLM planner.

Joint grounding uses greedy decoding (up to 512 new tokens) with the step-2k GEM checkpoint. The default editor configuration uses the final Edit-stage checkpoint of each implementation (Table~\ref{tab:model-instantiations}), with 40 sampling steps and seed 42 (80 DiT forward evaluations per request). SITEdit-2.1 applies Space Token Guidance with $\gamma=2.0$. SITEdit-2511 uses its native text classifier-free guidance with scale 4.0 and Space Token Guidance $\gamma=1.0$, retaining Space Tokens without an additional token-free guidance branch.

\paragraph{Interactive candidate selection (demo only; not used in benchmark evaluations).}
\emph{All IF-Bench, ablation, and external benchmark evaluations use the single-pass automatic grounding procedure above (seed 42) without candidate selection.} In an interactive user-interface demo, GEM can optionally be prompted to generate Space Tokens for multiple candidate regions matching a referring expression. These tokens are decoded into masks for user selection, and the chosen tokens are bound to the sub-instruction and passed to the editor. Decoding serves only candidate visualization; the DiT still receives Space Tokens directly.

\clearpage
\makeatletter\global\@colroom=\@colht\global\vsize=\@colht\makeatother
\setcounter{dbltopnumber}{4}
\setcounter{topnumber}{2}
\setcounter{totalnumber}{6}
\renewcommand{\dbltopfraction}{0.95}
\renewcommand{\topfraction}{0.92}
\renewcommand{\textfraction}{0.04}
\renewcommand{\dblfloatpagefraction}{0.80}
\renewcommand{\floatpagefraction}{0.80}
\section{SITEdit-462K: Construction and Analysis}
\label{app:data}
\subsection{Record format and construction pipelines}
\label{app:record_format}
\begin{figure*}[t]
\centering
\includegraphics[width=\textwidth]{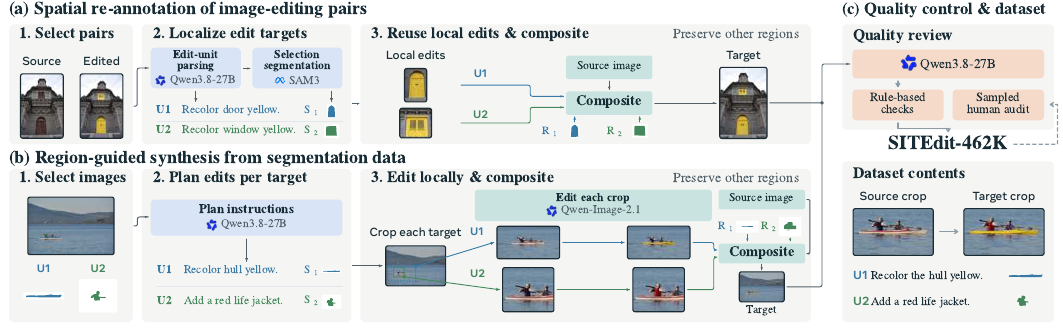}
\caption{\textbf{Construction of SITEdit-462K.} (a) Spatial re-annotation of existing editing pairs. (b) Region-guided synthesis from segmentation annotations. (c) Quality control and dataset composition. $S_k$ and $R_k$ denote the source selection and compositing support region for unit $k$, respectively.}
\label{fig:data_pipeline}
\end{figure*}

SITEdit-462K pairs source and target images with per-unit instructions and pixel-level spatial annotations across different regional conditioning formats. Figure~\ref{fig:data_pipeline} illustrates the two construction pipelines and the quality-control workflow.

Each record consists of a source image $\Isrc$, a final target image $\Itgt$, and $K$ editing units:
\begin{equation}
\mathcal X=\left(\Isrc,\{(s_k,S_k,R_k,C_k)\}_{k=1}^{K},\Itgt\right),
\quad 1\le K\le5.
\end{equation}
Here $s_k$ denotes the structured instruction specification (target reference, operation type, and requested modification) for unit $k$, and $(S_k, R_k, C_k)$ separate the selected source entity, the compositing support region, and the resulting pixel-level modification (Table~\ref{tab:regions}).
\begin{table*}[t]
\centering\small
\renewcommand{\arraystretch}{1.12}
\caption{\textbf{Spatial annotations for each editing unit.}}
\label{tab:regions}
\begin{tabularx}{\textwidth}{@{}l Y@{}}
\toprule
Region & Meaning\\
\midrule
Source selection $S_k$ & Source object or part to edit; for addition, the attachment site or the region supporting the new object\\
Support region $R_k$ & Region into which edited content is composited back into the source; in region-guided synthesis, it also determines the local canvas with surrounding context\\
Actual-change region $C_k$ & Source-to-final-target changes associated with this unit\\
\bottomrule
\end{tabularx}
\end{table*}

These three regions need not coincide: removing an object alters both its interior and cast shadow, whereas adding an object selects an attachment site on the source while the actual modification spans the newly inserted content. Each unit stores a named instruction and, whenever the target can be unambiguously identified from spatial cues alone, a corresponding blind instruction.

\paragraph{Spatial re-annotation of image-editing pairs.}
Candidate editing pairs are drawn from CrispEdit-2M (introduced in EditMGT~\cite{sitedit_editmgt}), ScaleEdit-12M~\cite{sitedit_scaleedit}, and RefEdit~\cite{pathiraja2025refedit}. After deduplication and filtering for local addition, removal, replacement, and attribute modifications, we spatially align each source--target pair and discard pairs with unreliable alignment, imperceptible changes, or global style shifts.

We then prompt Qwen3.8-27B to jointly inspect the source and target images, verify edit completion and background preservation, and decompose valid pairs into one to five atomic editing units. For each unit, it specifies the operation type, source target description, requested content, and source bounding box. SAM3 subsequently segments the precise source mask $S_k$ within each proposed box.

Unintended background drift in raw editing pairs is removed by constructing an operation-specific support region $R_k$ for each unit and compositing the target content within $R_k$ back onto the clean source image $\Isrc$. Appendix~\ref{app:quality} details the subsequent verification of composited pairs, and Table~\ref{tab:edit_funnel} reports the stage-by-stage retention statistics.

\paragraph{Region-guided synthesis from segmentation data.}
Source images and fine-grained masks are drawn from DenseWorld-1M~\cite{sitedit_denseworld} and SAMTok's multimodal training corpus~\cite{zhou2026samtok}, covering small objects, object parts, and multi-instance scenes (filtering statistics in Table~\ref{tab:seg_funnel}).

Given a source image and candidate region selections, Qwen3.8-27B proposes semantically plausible operations and region-specific editing instructions, assigning one region for single-target requests and two to four regions for multi-target requests. We construct twin edit pairs from single-target edits to different selections in the same source image. The subset with verbatim-identical blind instructions provides fixed-image, fixed-text supervision for selecting targets through Space Tokens. Appendix~\ref{app:data_stats} reports the pair counts. All planned instructions undergo automated verification for referential uniqueness, feasibility, and mask alignment prior to synthesis (Appendix~\ref{app:quality}).

During synthesis, we crop a context-padded local canvas around the support region $R_k$, generate the regional edit using Qwen-Image-2.1 conditioned on the instruction and region location, and composite the edited region back into the source image within $R_k$. In multi-target requests, independent units are synthesized in parallel and combined on the source image, whereas spatially dependent units are applied sequentially. Table~\ref{tab:data_configuration} summarizes the support construction, canvas cropping, and generation hyperparameters, and Table~\ref{tab:seg_funnel} reports the stage-wise retention counts.

\paragraph{Target refinement for single-target records.}
For single-target recoloring and local edits that exhibit boundary seams or flat textures, we run a full-image refinement pass using pretrained Qwen-Image-2.1 (with its native condition encoder) conditioned on the source image and named instruction.

For target refinement, we dilate the union $S_k \cup R_k \cup C_k$ and apply Gaussian boundary feathering to obtain blending weights. We combine the new generation with the source image using these weights, retaining source content away from the refinement support. Table~\ref{tab:data_configuration} specifies the blending parameters. Refined outputs that pass all automated verification criteria in Appendix~\ref{app:quality} (approximately 53.7K records) replace the unrefined target and update $C_k$ accordingly, without altering total record or unit counts. Twin edit pairs retain their original region-composited targets.

\paragraph{Actual-change regions.}
Actual-change masks $C_k$ are computed from source--target differences using the procedures in Table~\ref{tab:data_configuration}. Per-unit training supports are described in Appendix~\ref{app:region_loss}.
\begin{table*}[t]
\centering\small
\renewcommand{\arraystretch}{1.12}
\caption{\textbf{Image-generation and spatial-annotation configuration.} Support-region rules are specified by construction pipeline; refinement parameters apply only to single-target refinement.}
\label{tab:data_configuration}
\begin{tabularx}{\textwidth}{@{}>{\raggedright\arraybackslash}p{0.27\textwidth} Y@{}}
\toprule
Step & Configuration or operation\\
\midrule
Compositing supports for existing pairs & Attribute edits use the source selection. Removal and replacement retain the selection and nearby changes attributable to the operation. Addition uses the new object's footprint and adjacent related changes. Support boundaries are smoothed for compositing.\\
DenseWorld-1M supports & Attribute edits use no dilation. By default, removal/replacement dilate by 14\%/24\% of the selection bounding box's short side at generation time, with radii clipped to 8--40/12--56 pixels. Addition uses the planned placement region when available; otherwise, dilation is 28\%, clipped to 12--64 pixels. Removal may include associated shadows or reflections; multi-target generation excludes other selections that must be preserved.\\
DenseWorld-1M local canvases & Take the support bounding box, also covering the source selection at generation time when needed. Add context equal to 45\% of its long side on each edge, with at least 16 pixels per edge, and clip to the image. Resize the generated result to the original crop dimensions and composite it within the support.\\
Local generation from segmentation data & Qwen-Image-2.1; 40 sampling steps; seed 0; the prompt specifies the region location\\
Twin-pair compositing-support separation & At least 16 pixels and at least 10\% of the smaller short side of the two target bounding boxes\\
Actual-change extraction & Gaussian-smooth the source and final target with a standard deviation of 1.0 pixel, then compute CIELab color distances. Low/high thresholds have lower bounds of 6/12. Form connected components from pixels above the low threshold and retain components containing pixels above the high threshold. Apply closing, fill small holes, and remove distant or very small changes.\\
Difference thresholds and spatial limits & For existing pairs, estimate noise as three times the median color difference in unedited regions; low/high thresholds are at least 1.5/2.5 times this estimate. DenseWorld-1M local synthesis uses fixed thresholds of 6/12 and restricts changes to the corresponding support.\\
Single-target refinement & Qwen-Image-2.1 with its original condition encoder and no SITEdit adaptation parameters; 40 sampling steps; seed 0; CFG 1\\
Refinement blending support & Dilate $S_k\cup R_k\cup C_k$ by 2\% of the canvas diagonal\\
Refinement boundary smoothing & Gaussian smoothing with standard deviation 0.5\% of the canvas diagonal; use the resulting weights to blend the generation with the source\\
Refined change mask & Compute mean absolute RGB difference from the final blend to the source; Gaussian-smooth with standard deviation 1.0, threshold at 15, intersect with the expanded blending support, and apply binary closing twice\\
\bottomrule
\end{tabularx}
\end{table*}

\paragraph{Construction-prompt excerpts.}
Both pipelines use Qwen3.8-27B with input images, assigned operations, content-slot rules, and spatial metadata. The parsing and planning excerpts are reproduced in Appendix~\ref{app:prompts}.

\subsection{Quality control and human assessment}
\label{app:quality}
\label{app:human_audit}

\paragraph{Instruction and region checks.}
Prior to image synthesis, we verify that each planned instruction is executable on the selected mask $S_k$, that $S_k$ accurately isolates the intended target, and that multi-target units do not erroneously share selections. Blind instructions must be resolvable from their spatial cues alone, additions must specify valid placement or attachment sites, and replacements must alter object structure or category. We also enforce per-operation sampling quotas and the twin-pair support-separation constraint in Table~\ref{tab:data_configuration} (counting quota-capped candidates separately from quality rejections).

\paragraph{Compositing checks.}
After compositing target regions within $R_k$ back onto the source image, we verify that the requested edit is preserved intact, that regions outside $R_k$ remain undisturbed, and that support boundaries introduce neither truncation nor visible seams.

\paragraph{Result review.}
Both pipelines enforce intermediate filtering and a unified final VLM audit using Qwen3.8-27B (with two independent passes for re-annotated editing pairs) to verify operation completion, background preservation, and visual naturalness. Removal requires complete erasure with coherent background inpainting, replacement requires full structural substitution, addition requires plausible attachment without host distortion, and text editing requires exact character-level match against the requested string. For addition samples synthesized by object erasure, the source image is additionally screened for erasure remnants, unsupported geometry, or repetitive inpainting textures.

For non-text replacement and attribute edits, we further enforce a minimum selection-change coverage:
\begin{equation}
s^k_{\mathrm{cov}}=\frac{|C_k\cap S_k|}{|S_k|},
\end{equation}
rejecting candidates with $s^k_{\mathrm{cov}} < 0.5$. Text edits are instead verified via OCR readback (since character changes may alter only thin strokes), while additions are verified via placement and geometry checks.

\paragraph{Content preservation.}
Region-composited targets retain source content outside their compositing supports. Refined targets blend the new generation with the source using the expanded refinement support described above. Automated and human reviews inspect the full image for preservation of neighboring objects, while allowing physically consistent boundary, shadow, and contact changes.

\paragraph{Duplicate images.}
We deduplicate source images across all training, development, and benchmark splits using dataset identifiers and perceptual dHash comparisons, excluding any candidate within a Hamming distance of at most 6.

\paragraph{Sample retention.}
Re-annotated editing pairs passing all checks are retained directly. In multi-target synthesis, any failed unit (along with its dependent edits) is reverted to the clean source image while valid units are retained; records reduced to a single valid unit are stored as single-target samples. Twin edit pairs are used for paired supervision only when both members pass all quality checks.

\paragraph{Refined-target filtering.}
Refined single-target outputs must first pass all rule-based geometric, photometric, and Laplacian texture checks in Table~\ref{tab:refinement_checks}, and subsequently pass all five independent Qwen3.8-27B assessments (operation correctness, target accuracy, completion, preservation, and naturalness).
\begin{table*}[t]
\centering\small
\renewcommand{\arraystretch}{1.12}
\caption{\textbf{Rule-based checks for refined targets.} RGB values are in $0$--$255$; a substantially changed pixel has mean absolute RGB difference above $30$.}
\label{tab:refinement_checks}
\begin{tabularx}{\textwidth}{@{}>{\raggedright\arraybackslash}p{0.28\textwidth} Y@{}}
\toprule
Check & Acceptance condition\\
\midrule
Global displacement of raw generation & Zero translation estimated by phase correlation, with a peak of at least 0.3\\
Substantially changed fraction outside support & At most 5\%\\
Substantially changed fraction of whole image & At most 40\%\\
Changed fraction within the region & At least 0.15 for addition and 0.30 for other operations\\
Color shift outside support & Among outside pixels without substantial changes, compute the signed RGB difference averaged across channels for each pixel, then take the median across pixels; its absolute value is at most 3\\
Color shift in boundary ring & Apply the same calculation to pixels without substantial changes in the ring 2\%--4\% of the canvas diagonal from the original region union; the absolute value is at most 3\\
Texture retention for applicable recoloring & Compute the standard deviation of the grayscale Laplacian within the selection for both target and source; their target-to-source ratio is at least 0.7\\
\bottomrule
\end{tabularx}
\end{table*}

Table~\ref{tab:data_configuration} summarizes the refinement blending parameters, and Table~\ref{tab:refinement_checks} lists the quantitative acceptance thresholds.

\paragraph{Human sample audit.}
We assess dataset quality through a stratified human audit of 500 records sampled proportionally without replacement across pipelines and single-/multi-target categories. After calibration on held-out examples, one volunteer computer-vision researcher audits all 500 records; a second independently reviews a random 100-record subset without access to the first reviewer's ratings. Disagreements on the overlapping subset are jointly adjudicated.

Each record is judged usable only if every constituent unit satisfies all applicable criteria in Table~\ref{tab:human_criteria}.
\begin{table*}[t]
\centering\small
\renewcommand{\arraystretch}{1.12}
\caption{\textbf{Human data-audit criteria for SITEdit-462K.} A record is usable only when all applicable requirements hold.}
\label{tab:human_criteria}
\begin{tabularx}{\textwidth}{@{}l Y@{}}
\toprule
Criterion & Decision rule\\
\midrule
Reference and selection & The region matches the requested source object or anchor, has an appropriate extent, and does not substantially include unrelated objects.\\
Operation completion & The requested removal, addition, replacement, attribute change, or text edit is completed.\\
Unrelated-content preservation & Unrequested objects and scene content remain intact; valid accompanying boundary or shadow changes are considered separately.\\
Naturalness & Geometry, texture, illumination, and boundaries are plausible, without conspicuous compositing, ghosting, or flat-paint artifacts.\\
Text correctness & For text-related units, the requested content is complete, correct, and readable; otherwise this criterion is inapplicable.\\
\bottomrule
\end{tabularx}
\end{table*}

Weighting the four strata by their dataset proportions yields an overall record-level usability rate of 83.8\%, with residual failure cases primarily attributable to subtle target-extent mismatches, partial completion, minor background leakage, or character-level text errors. Appendix~\ref{app:judge} details the separate VLM judge used for benchmark evaluation.

\paragraph{Review and OCR-readback excerpts.}
The automated review and text-readback prompt excerpts are reproduced in Appendix~\ref{app:prompts}; Appendix~\ref{app:judge} describes the separate benchmark judge.

\subsection{Dataset statistics and examples}
\label{app:data_stats}

\paragraph{Final scale and counting.}
SITEdit-462K comprises 462,273 validated editing units organized into 384,533 image-editing records (Tables~\ref{tab:data_scale}--\ref{tab:data_selection_area}). All editing examples used across the Read and Edit training stages are drawn from these records (with grounding and target-identification supervision detailed separately in Appendices~\ref{app:grounding}--\ref{app:training}).
\begin{table*}[t]
\centering\small
\renewcommand{\arraystretch}{1.12}
\caption{\textbf{Retained records and units by pipeline.}}
\label{tab:data_scale}
\begin{tabularx}{\textwidth}{@{}l R R @{\hspace{28pt}} l@{}}
\toprule
Data & Records & Editing units & Use\\
\midrule
A: spatial re-annotation & 209,097 & 228,708 & Editing adaptation\\
B: region-guided synthesis & 175,436 & 233,565 & Editing training, including small objects, parts, and similar instances\\
\midrule
SITEdit-462K total & 384,533 & 462,273 & Editing training\\
\bottomrule
\end{tabularx}
\end{table*}
\begin{table}[t]
\centering\small
\renewcommand{\arraystretch}{1.12}
\caption{\textbf{Retained records by construction source.} A multi-target construction may retain only one unit after filtering; twin-pair member counts are not counts of complete pairs.}
\label{tab:construction_sources}
\begin{tabularx}{\columnwidth}{@{}llRR@{}}
\toprule
Pipeline & Construction & Records & Units\\
\midrule
A & Single-target & 194,060 & 194,060\\
A & Multi-target & 15,037 & 34,648\\
B & Single-target & 111,171 & 111,171\\
B & Twin edit-pair members & 24,545 & 24,545\\
B & Multi-target & 39,720 & 97,849\\
\midrule
Total & & 384,533 & 462,273\\
\bottomrule
\end{tabularx}
\end{table}
\begin{table}[t]
\centering\small
\renewcommand{\arraystretch}{1.12}
\caption{\textbf{Records and units by valid target count $K$.}}
\label{tab:effective_targets}
\begin{tabularx}{\columnwidth}{@{}lRR@{}}
\toprule
$K$ & Records & Units\\
\midrule
1 & 330,731 & 330,731\\
2 & 34,779 & 69,558\\
3 & 14,206 & 42,618\\
4 & 4,719 & 18,876\\
5 & 98 & 490\\
\midrule
Total & 384,533 & 462,273\\
\bottomrule
\end{tabularx}
\end{table}
\begin{table}[t]
\centering\small
\renewcommand{\arraystretch}{1.12}
\caption{\textbf{Operation distribution in SITEdit-462K.} Text rewriting is separated from other attribute modifications.}
\label{tab:operations}
\begin{tabularx}{\columnwidth}{@{}lRR@{}}
\toprule
Operation & Units & Share\\
\midrule
Removal & 117,961 & 25.5\%\\
Replacement & 114,910 & 24.9\%\\
Attribute (excluding text) & 108,222 & 23.4\%\\
Addition & 106,670 & 23.1\%\\
Text rewriting & 14,510 & 3.1\%\\
\midrule
Total & 462,273 & 100.0\%\\
\bottomrule
\end{tabularx}
\end{table}
\begin{table*}[t]
\centering\small
\renewcommand{\arraystretch}{1.12}
\caption{\textbf{Source-selection area distributions in SITEdit-462K and IF-Bench.} Area is measured relative to the full source image. Bins report editing-unit counts with within-column percentages; each unit is counted once. Bins match Appendix~\ref{app:ifbench_results}.}
\label{tab:data_selection_area}
\begin{tabularx}{\textwidth}{@{}l >{\hsize=1.10\hsize\linewidth=\hsize}R >{\hsize=1.22\hsize\linewidth=\hsize}R >{\hsize=0.90\hsize\linewidth=\hsize}R >{\hsize=0.78\hsize\linewidth=\hsize}R@{}}
\toprule
Selection area & A: spatial re-annotation & B: region-guided synthesis & SITEdit-462K & IF-Bench\\
\midrule
$<0.1\%$ & 1,466 (0.6\%) & 15,167 (6.5\%) & 16,633 (3.6\%) & 372 (9.6\%)\\
$[0.1\%,1\%)$ & 29,326 (12.8\%) & 115,688 (49.5\%) & 145,014 (31.4\%) & 2,278 (58.8\%)\\
$[1\%,5\%)$ & 78,984 (34.5\%) & 65,584 (28.1\%) & 144,568 (31.3\%) & 1,001 (25.9\%)\\
$\ge5\%$ & 118,932 (52.0\%) & 37,126 (15.9\%) & 156,058 (33.8\%) & 221 (5.7\%)\\
\midrule
Total & 228,708 (100.0\%) & 233,565 (100.0\%) & 462,273 (100.0\%) & 3,872 (100.0\%)\\
Median selection area & 5.40\% & 0.78\% & 2.15\% & 0.47\%\\
\bottomrule
\end{tabularx}
\end{table*}
\begin{table*}[t]
\centering\small
\renewcommand{\arraystretch}{1.12}
\caption{\textbf{Filtering funnel for Pipeline A (spatial re-annotation).} Image pairs, records, and editing units are counted separately.}
\label{tab:edit_funnel}
\begin{tabularx}{\textwidth}{@{}>{\raggedright\arraybackslash}p{0.21\textwidth} >{\raggedright\arraybackslash}p{0.14\textwidth} >{\raggedright\arraybackslash}p{0.18\textwidth} Y@{}}
\toprule
Stage & Input & Retained & Processing\\
\midrule
Select local edits & 1,492,781 pairs & 1,420,276 pairs & Retain addition, removal, replacement, and attribute edits; remove duplicates\\
Check image pairs & 1,420,276 pairs & 1,234,961 pairs & Align images and check for local changes\\
Identify and screen editing units & 1,234,961 pairs & 462,041 pairs & Separate operations; check completion, target identifiability, and whether the source region can be annotated\\
Annotate regions and adapt training conditions & 462,041 pairs & 366,341 pairs & SAM3 segmentation, mask review, and training adaptation in Appendix~\ref{app:derived}\\
Check regions, composite, and review & 366,341 pairs & 216,209 records / 236,742 units & Check operations and placement; composite local changes into the source and review instruction fulfillment and naturalness\\
Shared review and final filtering & 216,209 records / 236,742 units & 209,097 records / 228,708 units & Recheck text and regions; enforce sampling quotas and remove duplicate source images\\
\bottomrule
\end{tabularx}
\end{table*}
\begin{table*}[t]
\centering\small
\renewcommand{\arraystretch}{1.12}
\caption{\textbf{Filtering funnel for Pipeline B (region-guided synthesis).}}
\label{tab:seg_funnel}
\begin{tabularx}{\textwidth}{@{}>{\raggedright\arraybackslash}p{0.21\textwidth} >{\raggedright\arraybackslash}p{0.14\textwidth} >{\raggedright\arraybackslash}p{0.18\textwidth} Y@{}}
\toprule
Stage & Input & Retained & Processing\\
\midrule
Filter source images & 284,917 images & 278,070 images & Exclude images without usable targets, grayscale images, and held-out sources\\
Select images and targets & Pool of 278,070 images & 132,574 images / 498,596 candidate units & Organize single-target, twin-pair, and multi-target requests\\
Plan and check consistency & 498,596 units & 342,768 units & Check executability, target--selection agreement, and operation requirements\\
Select generation tasks & 342,768 units & 329,681 units & Apply operation quotas; check images, annotations, and separation of twin-pair compositing supports\\
Generate and review & 329,681 units & 256,687 units & Rule-based, semantic, and operation checks\\
Assemble valid samples & 256,687 units & 256,665 units & Retain valid units and organize single-target samples and pair membership\\
Sample by operation & 256,665 units & 194,354 records / 254,725 units & Retain samples within the quota for each operation\\
Shared review and final filtering & 194,354 records / 254,725 units & 175,436 records / 233,565 units & Apply training adaptation in Appendix~\ref{app:derived}; review edits and text, enforce sampling quotas, and remove duplicate source images\\
\bottomrule
\end{tabularx}
\end{table*}

Table~\ref{tab:construction_sources} breaks down the dataset by construction category, Table~\ref{tab:effective_targets} stratifies records by their final number of valid editing units $K$, and Table~\ref{tab:operations} reports the distribution across operation types. After quality filtering, 53,802 records (14.0\% of all records) contain multiple valid editing units ($K \ge 2$), accounting for 131,542 units (28.5\% of all units). Another 955 records originally planned as multi-target requests retain only one valid unit after filtering and are grouped under $K=1$.

The 24,545 single-target records synthesized as twin-pair candidates yield 12,054 complete twin pairs (and 437 unpaired members). Among these, 11,912 pairs share the same source image and operation type, including 3,816 pairs that share verbatim-identical blind instructions and provide direct supervision for disambiguating identical text instructions solely via Space Tokens (Appendix~\ref{app:recipe}).

\paragraph{Source-selection size.}
Table~\ref{tab:data_selection_area} compares the relative area distribution of source selections $S_k$ across the two SITEdit-462K construction pipelines and IF-Bench.

\paragraph{Actual-change extent.}
Across all 462,273 editing units, the median actual-change area $|C_k|/(WH)$ is 2.4\% of the image canvas, with 34.3\% of units modifying less than 1\% of the image. In Pipeline A (spatial re-annotation), multi-target records account for 7.2\% of retained pairs, with median change areas ranging from 5\% to 11\% across source datasets. In Pipeline B (region-guided synthesis), the 24,545 twin-pair units and 97,849 multi-target units exhibit substantially finer localization, with median actual-change areas of 0.52\% and 0.80\%, respectively.

\paragraph{Construction counts.}
Tables~\ref{tab:edit_funnel} and~\ref{tab:seg_funnel} detail the stage-by-stage filtering funnels for both pipelines, incorporating the training-adaptation criteria in Appendix~\ref{app:derived}.

Within Pipeline A, among the 1.23M aligned image pairs with localized changes, approximately 619.7K are filtered out because the edited entity lacks a unique, unambiguous referring expression in the source scene. In addition, the two non-overlapping target-refinement pools contribute approximately 26.6K and 27.0K refined single-target records, totaling 53.7K refined targets.

\begin{figure*}[p]
\centering
\includegraphics[width=\textwidth,height=0.86\textheight,keepaspectratio]{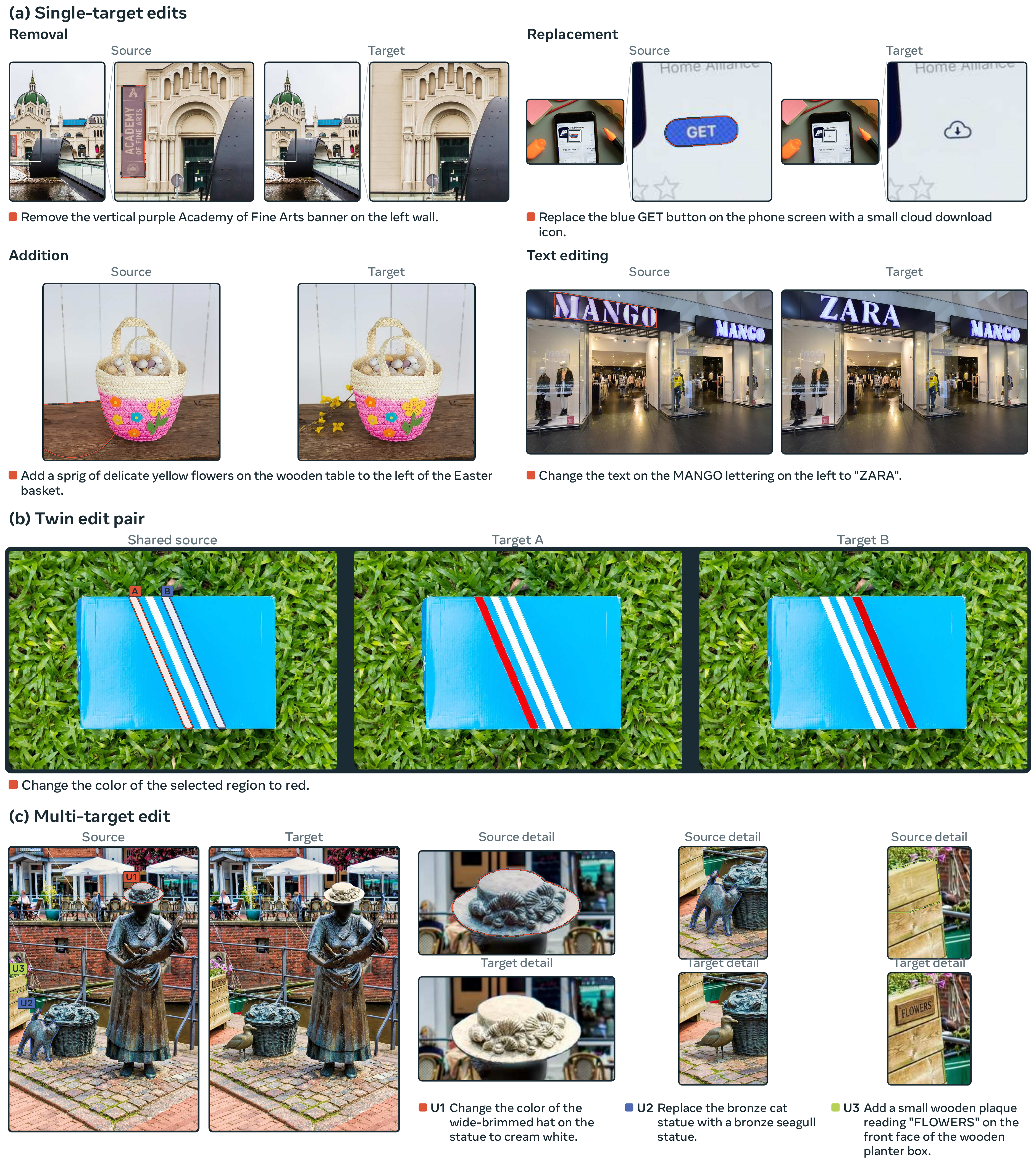}
\caption{\textbf{SITEdit-462K examples.} (a) Single-target edits across operations and scales. (b) A twin edit pair with the same source image and blind instruction but different selections. (c) Multi-target edits. Colored contours mark selections $S_k$; light frames mark corresponding crop locations.}
\label{fig:dataset_examples}
\end{figure*}

Figure~\ref{fig:dataset_examples} shows examples from SITEdit-462K across single-target, twin-pair, and multi-target categories alongside their instructions and selection masks $S_k$. The single-target examples cover removal, replacement, addition, and text editing, including fine-grained edits to a hanging facade banner and a mobile UI button. The twin edit pair applies the same instruction to two distinct white stripes on the same source image. Finally, the multi-target example jointly executes hat recoloring, statue replacement, and plaque addition in one image.

\subsection{Construction prompt excerpts}
\label{app:prompts}

\paragraph{Parsing and planning prompts.}
Below we provide the core prompt excerpts used by Qwen3.8-27B in the two construction pipelines (supplemented in each call by the input images, assigned operation type, content-slot rules, and spatial metadata).

\paragraph{Parsing existing editing pairs.}
For CrispEdit-2M and ScaleEdit-12M candidates, the model receives four visual inputs alongside the original instruction: the unmarked source image, an annotated source view with numbered change contours, the aligned target image, and zoomed before/after crops. It returns an overall usability decision along with each unit's operation type, referring description, requested modification, and bounding box. The excerpt below covers pairs with up to four units, while multi-object pairs with two to five units use an analogous variant:
\begin{lstlisting}
You turn one example of an image-editing dataset into structured training records. Image 1 is BEFORE (the original photo); boxes refer to this image. Image 2 is BEFORE with the areas whose pixels changed outlined and numbered. Image 3 is AFTER (the edited photo, aligned to BEFORE). Image 4 is a close-up around the changed areas, BEFORE on the left and AFTER on the right. After the images come the original instruction (written before the edit; it may be vague, wrong or only partly carried out), the original type label, and the list of changed areas in image 2, found by comparing pixels (they can include shadows, reflections, revealed background or faint noise). Describe the edit as AFTER shows it; never choose a different or better edit. Read colors from image 1, never from the outline colors.
1. observed: say in one sentence what actually changed from BEFORE to AFTER.
2. quality, judged on the images:
- "clean": every change is a complete, realistic local edit: a new or changed object looks natural (no distortion, smearing, ghosting, duplicated or missing parts, garbled text), a replaced or recolored object is changed as a whole (no half old, half new object), a removed object leaves a plausible background, and nothing else in the image changed except what the edit itself causes (its shadow, reflection, contact, revealed background).
- "reject" otherwise, with one problem: "no_change" (nothing visible changed), "global" (style, lighting, color grading or most of the image changed), "partial" (the edit is only half done), "defect" (artifacts, distortion, an unnatural or broken result), "unrelated_change" (other objects or areas changed as well), "not_local" (moving, re-posing, flipping, zooming or another viewpoint), "unclear" (cannot tell what changed), "too_many" (more than 4 edits).
3. units: the edits, one per source object; usually exactly one. A unit acts on ONE source object, or one part of it, with ONE operation; several new items of the same kind at one anchor are one unit (give their number). Separate objects are separate units: a group of people, several animals, a row of buildings, cars, bottles or chairs, "the two flagpoles". Counted as ONE object: a pile, heap, bunch, stack or cluster of same-kind items lying together (a pile of sweet potatoes, a bunch of bananas, a stack of plates, a bouquet), and a matching pair worn or used by one person (shoes, gloves, sleeves). Every changed area that is part of the edit belongs to a unit; areas of faint noise belong to none.
\end{lstlisting}

\paragraph{Planning edits from selected regions.}
In Pipeline B, the model receives the clean source image, a local crop highlighting the selected mask $S_k$, the assigned operation type, and slot formatting rules. It outputs either a verified referring expression and edit specification or a structured rejection reason. Valid specifications are then rendered into natural-language instructions via fixed templates:
\begin{lstlisting}
Image 1 is the clean full source. Image 2 is ONE crop at unchanged orientation: ONLY the bright, original-color pixels inside the green contour are selected. Darkened pixels outside it are context, NOT the target. Locate the bright selected part in Image 1.
Design ONE ordinary photo-editing request suited to this object's role and scene. First imagine the assigned operation applied to the WHOLE selected extent: the remaining person/object must stay anatomically intact, usable and supported. If that is not possible, reject this operation rather than disguise a different operation as it. Prefer a useful or aesthetically coherent change, not decoration merely to fill the request. The change must be visibly meaningful at the FULL photo's resolution, not only in the magnified crop.
Identify the selected pixels first, then locate that SAME region in Image 1 using the unmarked full photo and source coordinates. Do not let a recognizable object beside or inside a mask hole become the target. Ref and edit must match the full selected extent: name a selected surface/part as that surface/part, not its whole host. Before naming a whole object, check whether its visible attached structure extends into the excluded pixels. If it does, name the selected part precisely; reject if you cannot identify that part. Do not infer whole-object selection from a familiar silhouette. If multiple inseparable entities are selected, edit all naturally or reject. Crop magnification does not imply real size.
Ref: one complete English noun phrase starting with "the". A reader seeing ONLY the unmarked full photo must locate this exact target. Check all similar instances, including unmarked ones, and exclude the closest rival with the shortest verified distinction. Use the full photo's left/right; ordinals need an explicit visible row/group and a verified count. Omit uncertain colors, functions, landmarks and unnecessary modifiers. No coordinates, crop positions or annotation words in Ref.
Use the assigned operation. Reject only if identification/unique reference remains unresolved or no natural edit of that type is possible; smallness, clipping or occlusion alone is not a reason. Return only ref/edit or reject JSON. Give content slots, not sentences or explanations; code renders the instruction.
\end{lstlisting}

\paragraph{Result-review and text-checking prompts.}
Below we provide the prompt excerpts used for automated data verification and OCR readback during dataset construction (see Appendix~\ref{app:judge_full} for the full IF-Bench evaluation prompt).

\paragraph{Reviewing generated edits.}
Given the full source image, selection masks, aligned before/after crops, and requested unit specifications, the verification model first records objective visual observations before classifying the executed operation, verifying mask alignment, and judging overall edit quality:
\begin{lstlisting}
Image 1: clean full SOURCE. Image 2, each U row: outlined source context LEFT, selected source pixels with hatched EXCLUDED areas RIGHT. Image 3, matching row: clean BEFORE LEFT and AFTER RIGHT, same scale. Hatched areas and holes are excluded. Twin rows may be separate outputs; compare each row only with its own source.
Identify the selected pixels in the full source BEFORE reading the desired outcome as evidence. Record source_state and result_state as visible facts, each within 20 words. Inspect the whole selected extent and surrounding contact. A plausible-looking result is not enough: check whether the old content actually remains and whether the requested content really appeared.
Report observed_operation independently: remove means the selected content is gone with coherent revealed surface; replace requires new physical form/design, not only color/material; attribute changes the requested property of the same entity; add inserts new content while retaining its host. Use none for no meaningful edit, mixed for unintended edits, unclear when not verifiable. Code compares this to the requested operation.
image_ok requires the ORIGINAL request to be completed naturally, without substantial remnants, broken anatomy/support, wrong contact, or damage to unselected content. Tolerate minor edge/texture differences and source blur. Earlier edits must survive in a serial component's final result. For clothing/body edits, check the underlying body and silhouette: exposed background through a limb or torso fails. New content over a still-present original is add, not replace. Judge new-item scale against its physical host, not the crop size.
\end{lstlisting}

\paragraph{Reading and checking text.}
For text-editing units, the verification model inspects aligned source and target crops around the text region using the fixed OCR readback prompt below, and the recognized strings are compared directly against the requested text content:
\begin{lstlisting}
Image 1 is a close-up of a photo before an edit, image 2 the same close-up after the edit. In both images a green outline marks the same area.
In each image, read the written text in the outlined area: the complete words that lie inside the outline or are crossed by it, character by character, exactly as written. Keep the letter case, do not correct spelling, do not fill in hidden or cut-off letters, and join several lines with a single space. Ignore words that lie entirely outside the outline. Write "" when the area holds no readable text.
Then judge the text in the outlined area of image 2:
- after_legible: true when every character can be read with certainty; false when any character is blurred, broken, cut off by the image border or ambiguous.
- after_garbled: true when it is gibberish, a misspelling of real words, or has malformed letters; a real name, brand, number, or a cleanly written made-up word is not garbled.
Return only JSON: {"before": "...", "after": "...", "after_legible": true, "after_garbled": false}
\end{lstlisting}

\clearpage
\clearpage\makeatletter\global\@colroom=\@colht\global\vsize=\@colht\makeatother

\clearpage
\makeatletter\global\@colroom=\@colht\global\vsize=\@colht\makeatother
\section{IF-Bench: Construction and Evaluation}
\label{app:benchmark}
\subsection{Construction, annotations, and statistics}
\label{app:bench_construction}
\label{app:bench_comparison}
Each IF-Bench image contains two to five editing units on distinct parent objects, with pairwise selection overlap strictly bounded by
\begin{equation}
|S_i\cap S_j|\le0.04\min(|S_i|,|S_j|).
\end{equation}
Named and blind (no-ref) instructions are generated from the same canonical edit specification: the blind form omits the target's textual description in favor of \texttt{``the selected region''} while preserving the requested operation and outcome, so that target disambiguation relies on the accompanying spatial cue.

For each verified target mask $S_k$, the point interaction is placed at the maximum of its interior Euclidean distance transform,
\begin{equation}
p_k=\arg\max_{u\in S_k}D_{S_k}(u),
\end{equation}
the box interaction is the tight bounding box of $S_k$, and the mask interaction is $S_k$ itself. Table~\ref{tab:interaction_semantics} summarizes the visual rendering and localization semantics of each interaction modality. Disconnected targets include all visible fragments, and local preservation requires keeping the remainder of the host object, neighboring instances, occluders, and background intact outside authorized edits.

\begin{table*}[t]
\centering\small
\renewcommand{\arraystretch}{1.12}
\caption{\textbf{Selection semantics and rendering of public interactions.} Spatial cues identify source content or attachment anchors; they do not prescribe the output difference boundary.}
\label{tab:interaction_semantics}
\begin{tabularx}{\textwidth}{@{}l Y Y@{}}
\toprule
Input & Annotated-image rendering & Selection semantics\\
\midrule
No spatial cue + target description & No spatial mark & Target identity or location is conveyed by language.\\
Point & Colored point labeled $\mathrm U_k$ & The object, part, or anchor containing the point; full extent is inferred.\\
Box & Colored box labeled $\mathrm U_k$ & The intended target inside the box, excluding unrelated enclosed content.\\
Mask & Colored contours labeled $\mathrm U_k$, retaining holes and disconnected fragments & Explicit pixel-level source selection.\\
``The selected region'' & Blind-reference wording & The point, box, or mask for the same unit identifies the target.\\
\bottomrule
\end{tabularx}
\end{table*}

We deduplicate candidate source images against SITEdit-462K using image identifiers and perceptual hashes, select multi-target scenes, and author paired named and blind instructions for every unit, followed by two-reviewer verification and automated geometry validation.

\paragraph{Human review.}
Two volunteer computer-vision researchers independently inspect the full source image, zoomed local crops, paired instructions, and target masks for every candidate sample against the criteria in Table~\ref{tab:human_review_criteria}.

\begin{table*}[t]
\centering\small
\renewcommand{\arraystretch}{1.14}
\caption{\textbf{Human review criteria for IF-Bench annotations.}}
\label{tab:human_review_criteria}
\begin{tabularx}{\textwidth}{@{}>{\raggedright\arraybackslash}p{0.17\textwidth} Y@{}}
\toprule
Item & Review criterion\\
\midrule
Target reference & The named instruction clearly distinguishes the intended target from other objects. Any category, color, or location description matches the source image.\\
Distinct objects & Editing units refer to different parent objects. Two parts of the same person or vehicle do not count as separate parent objects.\\
Edit instruction & The instruction states what should change and how. Its operation label and scope (whole object, part, or attachment site) match the requested edit.\\
Paired instructions & The named and blind instructions request the same edit. The blind version replaces the description of the source target with ``the selected region'' while keeping the operation and desired result.\\
Target mask & The mask includes all visible target regions and excludes background, occluders, and neighboring objects. Part edits select the part; additions select the existing attachment region.\\
Multiple edits & The requested edits can be performed together without contradicting one another.\\
\bottomrule
\end{tabularx}
\end{table*}

\paragraph{Review and revisions.}
Whenever the two reviewers flag an ambiguity or mask boundary error, the instruction or segmentation mask is revised and re-verified independently by both reviewers. Out of 1,216 initial candidates, 1,084 images comprising 3,872 editing units pass both reviewers' approval and automated geometry checks (incorporating human revisions to 1,552 named instructions and 708 target masks).

\paragraph{Statistical definitions.}
In Figure~\ref{fig:ifbench_overview}, panel (b) summarizes the 1,084 unique source images and panels (c,d) summarize the 3,872 unique editing units (an average of 3.57 units per image). For a source selection $S_k$ on a $W\times H$ image, the relative area fraction is $|S_k|/(WH)$. Across the benchmark, 567 units (14.6\%) span multiple non-trivial connected components, each containing at least $\max(16, 0.005|S_k|)$ pixels.

\paragraph{Comparison with related benchmarks.}
Table~\ref{tab:benchmark-comparison-full} compares IF-Bench against 20 representative image-editing benchmarks (expanding the 10-benchmark summary in Table~\ref{tab:benchmark-comparison}) across source-image provenance, spatial interaction modalities, referential pairing, multi-target composition, area stratification, and conjunctive evaluation.
\begin{table*}[t]
\centering\small
\setlength{\tabcolsep}{4pt}
\renewcommand{\arraystretch}{1.15}
\caption{\textbf{Extended comparison with 20 editing benchmarks.} Checkmarks ($\checkmark$) indicate documented coverage; dashes (---) indicate coverage not documented under our criteria (Appendix~\ref{app:bench_comparison}). Spatial inputs count only point, box, and mask cues supplied to the editor; area statistics refer to the evaluation set.}
\label{tab:benchmark-comparison-full}
\begin{tabularx}{\textwidth}{@{}l >{\hsize=0.92\hsize\linewidth=\hsize\centering\arraybackslash}X >{\hsize=1.48\hsize\linewidth=\hsize\centering\arraybackslash}X *{5}{>{\hsize=0.92\hsize\linewidth=\hsize\centering\arraybackslash}X}@{}}
\toprule
Benchmark & \shortstack{All-real\\sources} & point / box / mask & \shortstack{Mixed\\inputs} & \shortstack{Ref\\pairs} & \shortstack{Multi-\\target} & \shortstack{Area\\statistics} & \shortstack{Conjunctive\\success}\\
\midrule
MagicBrush~\cite{sitedit_magicbrush} & $\checkmark$ & --- / --- / $\checkmark$ & --- & --- & --- & --- & ---\\
PIE-Bench~\cite{sitedit_piebench} & --- & --- / --- / --- & --- & --- & --- & --- & ---\\
GEdit-Bench~\cite{sitedit_gedit} & $\checkmark$ & --- / --- / --- & --- & --- & --- & --- & ---\\
GEditBench v2~\cite{sitedit_geditv2} & --- & --- / --- / --- & --- & --- & $\checkmark$ & --- & ---\\
GIE-Bench~\cite{sitedit_gie} & --- & --- / --- / --- & --- & --- & --- & $\checkmark$ & ---\\
Omni IIE Bench~\cite{sitedit_omni_iie} & --- & --- / --- / --- & --- & --- & --- & $\checkmark$ & ---\\
RefEdit-Bench~\cite{pathiraja2025refedit} & $\checkmark$ & --- / --- / --- & --- & --- & --- & --- & ---\\
DLEBench~\cite{sitedit_dlebench} & --- & --- / --- / --- & --- & --- & $\checkmark$ & $\checkmark$ & ---\\
Complex-Edit~\cite{sitedit_complex_edit} & --- & --- / --- / --- & --- & --- & $\checkmark$ & --- & ---\\
ComplexBench-Edit~\cite{sitedit_complexbench_edit} & $\checkmark$ & --- / --- / --- & --- & --- & $\checkmark$ & --- & ---\\
CompBench~\cite{sitedit_compbench} & $\checkmark$ & --- / --- / --- & --- & --- & $\checkmark$ & --- & ---\\
MultiEditBench~\cite{sitedit_multiedit} & --- & --- / --- / --- & --- & --- & $\checkmark$ & --- & ---\\
IV-Edit~\cite{sitedit_replan} & --- & --- / --- / --- & --- & --- & $\checkmark$ & --- & ---\\
MIRA-Bench~\cite{sitedit_mirage} & --- & --- / --- / --- & --- & --- & $\checkmark$ & --- & ---\\
LoMOE-Bench~\cite{sitedit_lomoe} & --- & --- / --- / $\checkmark$ & --- & --- & $\checkmark$ & --- & ---\\
Inter-Edit~\cite{sitedit_interedit} & --- & --- / --- / $\checkmark$ & --- & --- & --- & --- & ---\\
FineEdit-Bench~\cite{sitedit_fineedit} & --- & --- / $\checkmark$ / --- & --- & --- & --- & --- & ---\\
MICE-Bench~\cite{sitedit_mice} & $\checkmark$ & --- / $\checkmark$ / $\checkmark$ & --- & --- & $\checkmark$ & --- & ---\\
VIBE~\cite{sitedit_vibe} & --- & --- / $\checkmark$ / --- & $\checkmark$ & --- & $\checkmark$ & --- & ---\\
GIDE-Bench~\cite{sitedit_gide} & --- & $\checkmark$ / $\checkmark$ / --- & $\checkmark$ & --- & $\checkmark$ & --- & ---\\
\midrule
\rowcolor{sitours}
\textbf{IF-Bench} & $\boldsymbol{\checkmark}$ & $\boldsymbol{\checkmark}$ / $\boldsymbol{\checkmark}$ / $\boldsymbol{\checkmark}$ & $\boldsymbol{\checkmark}$ & $\boldsymbol{\checkmark}$ & $\boldsymbol{\checkmark}$ & $\boldsymbol{\checkmark}$ & $\boldsymbol{\checkmark}$\\
\bottomrule
\end{tabularx}
\end{table*}

Below we summarize the protocol criteria used to classify each benchmark in Table~\ref{tab:benchmark-comparison-full}:

\paragraph{Source-image provenance.}
\emph{All-real sources} indicates that all evaluation images originate from real camera capture, such as RefCOCO in RefEdit-Bench, COCO in ComplexBench-Edit, and MOSE video frames in CompBench~\cite{pathiraja2025refedit,sitedit_complexbench_edit,sitedit_compbench}, rather than synthetic or mixed-provenance image pools.

\paragraph{Public spatial inputs.}
\emph{Point / box / mask} records spatial modalities explicitly supplied as conditioning inputs to the evaluated editor (excluding regions used only during dataset curation or evaluation scoring). For example, LoMOE-Bench supplies masks to the editor~\cite{sitedit_lomoe}; RefEdit-Bench, GIE-Bench, DLEBench, and Omni IIE Bench use masks solely for evaluation~\cite{pathiraja2025refedit,sitedit_gie,sitedit_dlebench,sitedit_omni_iie}; and MICE-Bench evaluates box and mask conditioning~\cite{sitedit_mice}.

\paragraph{Mixed inputs within one request.}
\emph{Mixed inputs} indicates that a single multi-target request combines different spatial input forms (e.g., combining different visual cues or pairing spatially grounded units with language-only units, as in VIBE~\cite{sitedit_vibe} and GIDE-Bench~\cite{sitedit_gide}).

\paragraph{Paired references.}
\emph{Ref pairs} denotes controlled evaluation pairs that hold the source image, editing operation, and spatial cue fixed while toggling only the explicit textual target description (S2 vs.\ S3 in IF-Bench). By contrast, Inter-Edit simultaneously varies mask availability and wording length~\cite{sitedit_interedit}, Omni IIE Bench pairs tasks across semantic granularities~\cite{sitedit_omni_iie}, and MaskEdit-Benchmark substitutes positional phrases with demonstratives~\cite{sitedit_maskflow}.

\paragraph{Multi-target requests.}
\emph{Multi-target} requires executing multiple distinct regional edits within a single request rather than across separate conversational turns, as supported in DLEBench and MultiEditBench~\cite{sitedit_dlebench,sitedit_multiedit}.

\paragraph{Region-area statistics.}
\emph{Area statistics} indicates that the benchmark characterizes the target-area distribution of its evaluation split (as in GIE-Bench, DLEBench, and Omni IIE Bench~\cite{sitedit_gie,sitedit_dlebench,sitedit_omni_iie}) to enable scale-stratified evaluation.

\paragraph{Conjunctive success.}
\emph{Conjunctive success} requires every editing unit to pass, together with whole-image preservation and visual quality checks. IF-Bench's JointPass evaluates this complete request-level success, assessing whether all requested edits are completed jointly while preserving the overall image.

\subsection{Interaction inputs and evaluation protocol}
\label{app:bench_inputs}

\paragraph{Input canvas and interaction adaptation.}
All evaluated systems share a uniform spatial input protocol. Each source image is resized with its aspect ratio preserved and center-padded to a canvas $W_c\times H_c$ whose dimensions are multiples of 32 and whose area is at most $1024^2$ pixels. Images use Lanczos interpolation with RGB $(128,128,128)$ padding, points and boxes apply matching affine transforms, and masks use nearest-neighbor interpolation with zero padding. Let $I$ denote the clean source canvas and $A$ denote the visually annotated canvas rendering the current setting's spatial marks, color codes, and unit identifiers $\mathrm{U}_k$. All editors and their native localizers receive inputs derived from this standardized canvas while retaining their native feature encoders and regional conditioning mechanisms.

\paragraph{Evaluation settings.}
We use the five settings and ten sub-settings defined in Figure~\ref{fig:ifbench_overview}(a), holding source images and editing intents fixed. S1 supplies named instructions without spatial input. S2-point, S2-box, and S2-mask pair each spatial cue with named instructions, whereas S3-point, S3-box, and S3-mask pair the same cues with blind instructions (\texttt{``the selected region''}). S4 mixes at least two input forms under named (S4-ref) or blind (S4-noref) instructions, and S5 mixes both input forms and instruction styles across units. The deterministic assignments and per-method input adaptations are specified below.

\paragraph{Setting assignments.}
In S4, each unit is deterministically assigned a point, box, or mask by hashing the protocol identifier, fixed seed \texttt{20261027}, image ID, and unit ID (cycling the final unit if necessary to guarantee at least two distinct spatial modalities per request); S4-ref and S4-noref share identical spatial assignments. S5 uses a fixed per-unit interaction assignment across all evaluated methods, with language-only units always retaining named target descriptions.

Table~\ref{tab:ifbench_input_adaptation} summarizes how each evaluated method ingests the standardized image and spatial inputs (when a request contains no spatial cues, $A$ reduces to $I$).

\begin{table*}[t]
\centering\small
\renewcommand{\arraystretch}{1.12}
\caption{\textbf{Input adaptation and raw output sizes on IF-Bench.} $I$ and $A$ denote the unmarked and annotated $W_c\times H_c$ input canvases; raw outputs are measured before restoration to source dimensions.}
\label{tab:ifbench_input_adaptation}
\begin{tabularx}{\textwidth}{@{}l Y >{\raggedright\arraybackslash}p{0.28\textwidth}@{}}
\toprule
Method & Image inputs and spatial conditions & Raw output size\\
\midrule
Qwen-Image-Edit-2511 & $I$ and $A$; text associates each mark with its sub-instruction & $W_c\times H_c$\\
Qwen-Image-2.1 & $I$ and $A$; text associates each mark with its sub-instruction & $W_c\times H_c$\\
FLUX.3 Klein & $I$ and $A$; text associates each mark with its sub-instruction & $W_c\times H_c$\\
FLUX.2 Klein-9B & $I$ and $A$; text associates each mark with its sub-instruction & $W_c\times H_c$\\
RePlan & The planner receives $A$; the editor receives $I$ and the plan & Approximately 1MP at the input aspect ratio, with dimensions rounded to multiples of 32\\
MIRAGE & The localizer receives $A$; the editor receives $I$ and predicted regions & Approximately 1MP at the input aspect ratio, with dimensions rounded to multiples of 32\\
MICE & $A$ if the request includes points, otherwise $I$; boxes and masks enter through the native region interface & $W_c\times H_c$\\
SITEdit & $I$ and the setting's localization cues; GEM predicts Space Tokens when needed, while supplied masks are encoded directly & $W_c\times H_c$\\
\bottomrule
\end{tabularx}
\end{table*}

For MICE, box coordinates are normalized to $[0,1]$ and masks are nearest-neighbor downsampled to its native $(W_c/16)\times(H_c/16)$ region grid, whereas point-guided and language-only units are passed via $A$ and the global text prompt. For SITEdit, supplied masks are encoded directly via $\mathcal{E}_{\mathrm{mask}}$, bypassing autoregressive GEM grounding whenever all units provide masks.

\paragraph{Output restoration.}
Prior to evaluation scoring, every model output is mapped back from the valid unpadded region of the canvas to the original source image resolution via a single Lanczos resampling step.

\paragraph{Generation protocol.}
Every method generates a single output per request using fixed seed 42 and its native inference pipeline (retaining native planners, localizers, regional branches, and guidance schedules). Any external localization wrapper (e.g., an added SAM or grounding module) is evaluated separately. For SITEdit, predicted or supplied Space Tokens $\mathcal{M}_k$ are bound to their public sub-instructions following Appendix~\ref{app:inference}.

\paragraph{Scoring and aggregation.}
Across all 1,084 images and 3,872 units in each of the ten sub-settings, both SITEdit implementations and all seven baselines are evaluated under the same frozen VLM judge configuration (failed generations or unrecoverable judge format errors are scored as 0). Overall benchmark metrics average the ten sub-settings with equal weight (per-sub-setting UP in Appendix~\ref{app:ifbench_results}).

\paragraph{Uncertainty estimation.}
We compute 95\% confidence intervals for paired method comparisons via 10,000 bootstrap resamples over the 1,084 source images (fixed seed \texttt{20261027}, sharing resample indices across all methods and sub-settings).

\subsection{Judge configuration, scoring protocol, and human evaluation}
\label{app:judge}
We use Qwen3.8-Flash-Next-FP8~\cite{sitedit_qwen38flashnext_fp8} (temperature 0, seed 0, maximum output 12,288 tokens, low reasoning effort) as a blind VLM judge. For each request, the judge receives the clean source image, the restored model output, local before/after crops around each ground-truth selection $S_k$ (shown both with and without evaluator boundary contours), and the canonical task specification. All method identities, setting labels, and input interaction modalities are withheld.

Full-image views are capped at $1024^2$ pixels, and local unit crops (expanded by $\max(12,\operatorname{round}(0.25\times\text{longest side}))$ pixels around the tight box of $S_k$) are capped at $512^2$ pixels. While evaluator-drawn contours on the reference crops are ignored during scoring, any visual prompt markers leaked into the model's generated output are penalized under preservation and quality.

For each unit, edit completion requires modifying the exact target instance or part across all visible fragments. Local preservation permits changes authorized by other units in the same request, while visual quality assesses geometry, material, contact, illumination, and shadows. Whole-image preservation and quality scores complement these unit-level checks (Eq.~\eqref{eq:pass}; see also recent analyses of multimodal editing judges~\cite{sitedit_editjudgebench,sitedit_editjudgebias}).

\paragraph{Pass criteria and aggregation.}
The judge assigns integer ratings in $\{0,1,2,3,4\}$ for per-unit edit completion $E_{iu}$, local preservation $P_{iu}$, and visual quality $Q_{iu}$, alongside global preservation $G_P(i)$ and global quality $G_Q(i)$. Requiring $E_{iu}=4$ and all preservation/quality dimensions to score at least $3$, the unit, global, and conjunctive image-level pass indicators are defined as:
\begin{equation}
\begin{aligned}
p(i,u)&=\ind[E_{iu}=4\land P_{iu}\ge3\land Q_{iu}\ge3],\\
g(i)&=\ind[G_P(i)\ge3\land G_Q(i)\ge3],\\
j(i)&=g(i)\prod_{u=1}^{K_i}p(i,u).
\end{aligned}
\label{eq:pass}
\end{equation}
Thus $j(i)=1$ if and only if every requested unit succeeds and both global preservation and quality criteria hold. UnitPass (UP) aggregates unit-level accuracy across all $\sum_{i=1}^N K_i = 3{,}872$ units ($N=1{,}084$):
\begin{equation}
\mathrm{UP}=\frac{\sum_{i=1}^{N}\sum_{u=1}^{K_i}p(i,u)}{\sum_{i=1}^{N}K_i},
\label{eq:unitpass_appendix}
\end{equation}
and JointPass (JP) measures the fraction of completely successful multi-target requests:
\begin{equation}
\mathrm{JP}=\frac{1}{N}\sum_{i=1}^{N}g(i)\prod_{u=1}^{K_i}p(i,u).
\label{eq:metrics}
\end{equation}
Overall UP and JP equally average the ten sub-settings.

\phantomsection
\paragraph{Human evaluation.}
\label{app:human_eval}
We complement the automatic evaluation with human assessment on 20 multi-target requests (two per sub-setting, totaling 69 editing units across 20 distinct source images) by collecting all 160 generated outputs across eight compared methods. Two volunteer computer-vision researchers independently score every output with method identities and VLM scores withheld, using the exact rubric in Eq.~\eqref{eq:pass} ($E=4$ and $P,Q,G_P,G_Q\ge 3$), followed by joint adjudication of any disagreements. The common consent and ethics provisions for all human reviews are stated in Appendix~\ref{app:bench_scope}.

\begin{table}[!tb]
\centering\small
\renewcommand{\arraystretch}{1.1}
\caption{\textbf{Human evaluation on IF-Bench.} Adjudicated human scores (\%) on 20 multi-target requests (two per sub-setting; 69 editing units in total) under the pass criteria and sub-setting aggregation in Eqs.~\eqref{eq:pass}--\eqref{eq:metrics}. Bold marks the highest score in each column.}
\label{tab:ifbench-human}
\begin{tabularx}{\columnwidth}{@{}lRR@{}}
\toprule
Method & Human UP $\uparrow$ & Human JP $\uparrow$ \\
\midrule
Qwen-Image-Edit-2511~\cite{sitedit_qwenimageedit2511} & 4.1 & 0.0 \\
FLUX.2 Klein-9B~\cite{sitedit_flux2klein9b} & 18.4 & 5.0 \\
FLUX.3 Klein~\cite{sitedit_flux3klein} & 27.7 & 10.0 \\
RePlan~\cite{sitedit_replan} & 11.2 & 0.0 \\
MIRAGE~\cite{sitedit_mirage} & 1.3 & 0.0 \\
MICE~\cite{sitedit_mice} & 11.4 & 0.0 \\
\midrule
\rowcolor{sitbackbone}
Qwen-Image-2.1~\cite{sitedit_qwenimage21} & 33.1 & 5.0 \\
\rowcolor{sitours}
\textbf{SITEdit-2.1 (ours)} & \textbf{54.9} & \textbf{35.0} \\
\bottomrule
\end{tabularx}
\end{table}

On the sampled requests, SITEdit-2.1 achieves the highest adjudicated human UP and JP among the eight methods (Table~\ref{tab:ifbench-human}).

\paragraph{Judge-message reproduction.}
The canonical task schema and full scoring prompt are reproduced verbatim in Appendix~\ref{app:judge_full}; all scoring thresholds above remain unchanged.

\subsection{Scope, ethics, and societal impact}
\label{app:bench_scope}
IF-Bench evaluates single-turn, multi-target editing using regional evidence and rubric-based VLM scoring, complemented by blind human evaluation on a stratified subset (Appendix~\ref{app:judge}).

\paragraph{Data licensing and release.}
SITEdit-462K and IF-Bench are built upon publicly available research datasets in accordance with their respective academic licenses and contain no sensitive personal data. Across the dataset quality audit (Appendix~\ref{app:human_audit}), benchmark annotation review (Appendix~\ref{app:bench_construction}), and blind output evaluation (Appendix~\ref{app:human_eval}), all reviewers were volunteer computer-vision researchers who gave informed consent and were briefed on the task instructions in advance; no crowdworkers were employed and no personal data were collected. Because reviewers only inspected object-editing quality on publicly licensed research images and no personal, sensitive, or identifiable human-subject data were collected, formal institutional review board (IRB) approval was not required. We will publicly release SITEdit-462K, IF-Bench, evaluation scripts, and trained model weights under research-only terms of use, and practical deployments should pair editing models with watermarking, provenance, and forgery-detection safeguards.

\paragraph{Supplementary LLM and generative-AI usage disclosure.}
Supplementing the main-paper LLM Usage Statement, we summarize the uses of LLMs and other generative AI models in this work. Qwen3-VL-8B-SAMTok and Qwen2.5-VL-7B-SAMTok serve as the GEM backbones for spatial grounding and condition encoding. Qwen-Image-2.1 and Qwen-Image-Edit-2511 provide the editing backbones (Appendix~\ref{app:implementation}). Qwen3.8-27B is used for data parsing, planning, and filtering; Qwen-Image-2.1 is also used to generate and refine synthetic editing targets. The resulting data undergo the automated quality-control procedures and sampled human audits described in Appendix~\ref{app:data}. Qwen3.8-Flash-Next-FP8 and GPT-5.4 are used as automatic judges in the benchmark evaluations described in Appendices~\ref{app:judge} and~\ref{app:external}. OpenAI Codex is used to improve the language and clarity of the manuscript, as disclosed in the main paper, and AI assistants are used for language polishing and submission-policy verification during manuscript preparation. The authors verified all adopted content and supporting sources and take full responsibility for the reported methods, experimental results, and final manuscript.

\subsection{Complete judge message and scoring prompt}
\label{app:judge_full}
\paragraph{Complete judge message and prompt.}
Each judge call consists of a single multimodal user message containing the full source and output images, paired local unit crops (with and without evaluator contours), and the scoring prompt below.

\paragraph{Task information in the prompt.}
For each request, the canonical unit specifications (operation type, instruction, completion requirement, spatial locator semantics, and preservation constraints) are serialized into the following JSON schema, with all method and setting metadata excluded:
\begin{lstlisting}
{
  "units": [
    {
      "id": "<unit_id>",
      "operation": "<operation>",
      "instruction": "<instruction_ref>",
      "completion_requirement": "<completion_requirement>",
      "edit_contract": {
        "locator_semantics": "<locator_semantics>",
        "source_mask_role": "<source_mask_role>",
        "scope_relation": "<scope_relation>",
        "definition": "<definition>",
        "allowed_local_effects": "<allowed_local_effects>"
      },
      "preserve": [
        "<preservation_requirement>"
      ]
    }
  ]
}
\end{lstlisting}

\paragraph{Full scoring prompt.}
We replace \texttt{\{\{CANONICAL\_TASK\_JSON\}\}} with the annotations for each request.
\begin{lstlisting}
Evaluate only the actual requested units in this job, jointly, against the clean source.
For EACH unit assign an integer score from 0 through 4 and a derived boolean decision with
concrete visual evidence for each dimension:
E: The correct physical instance/part is edited, every requested visible piece is covered, the specified operation/result is complete. For remove/replace, leftover targeted pieces or substitute duplicates fail. For add, the existing support remains and the new accessory must be present in the requested count and location; recoloring or replacing the support fails. For attribute, retain geometry and change the requested appearance.
P: The other parts of this object's body, neighboring objects, occluders and local background are preserved. Changes explicitly required by another unit in this same job are authorized. Penalize spill beyond the semantic edit boundary. The source target mask is a localization annotation, not a required pixel-difference mask: addition/replacement/removal may naturally alter newly exposed pixels or immediate attachments. Judge the actual request, not IoU alone.
Q: This unit's edit looks natural: coherent material, shape, attachment, edges, occlusion, lighting, reflections and shadows. Require every visible edited fragment to pass.
Score each dimension as follows: 4 = complete and strong; 3 = substantially correct with only a minor localized defect; 2 = partially correct but with a material omission or defect; 1 = mostly wrong or severely damaged; 0 = absent, unrelated, or no usable evidence. A score of 4 is required for E to pass. A score of at least 3 is required for P and Q to pass.
Also assign a 0-4 score and derived boolean for global_P and global_Q for the complete image. Global_P protects everything outside all authorized targets; global_Q catches scene-wide artifacts and inconsistent joint edits. Allow only physically necessary, local adaptations, not unrelated changes. Global P/Q pass at 3 or above.
Use the full image AND each paired fixed-coordinate detail crop. Do not reward large/easy units enough to compensate for one failed unit. If evidence is insufficient, mark false and say why. A changed point marker is not completion. An added item must satisfy the stated attachment, count and location; a duplicate beside the support is not sufficient. For single-unit diagnostics, all other candidate objects are protected.
Return the provided score structure. Every score must be an integer from 0 through 4, every boolean must agree with its threshold, and every judgement requires nonempty evidence.
Images show the clean SOURCE and the actual OUTPUT, followed by fixed-coordinate
source/output detail crops for every canonical edit. Additional crops explicitly labeled with
EVALUATOR contour show the source selector mask; ignore these evaluator-drawn lines themselves.
The selector identifies an existing object, part or addition anchor, not the allowed output-difference
boundary. Use the canonical edit and its legal effect contract to judge completion and preservation.
The editor's input representation, model and configuration are intentionally not provided.
Unrequested labels, outlines, points or overlays visible in the plain OUTPUT are artifacts; evaluate
their preservation/quality impact from the image, without assuming how they were produced.

CANONICAL TASK:
{{CANONICAL_TASK_JSON}}

Return exactly one JSON object, no markdown or other text:
{"units": [{"id": "U1", "E": {"score": 0|1|2|3|4, "pass": true|false, "evidence": "..."}, "P": {...}, "Q": {...}}, ...one entry per unit...],
 "global_P": {"score": 0|1|2|3|4, "pass": true|false, "evidence": "..."}, "global_Q": {"score": 0|1|2|3|4, "pass": true|false, "evidence": "..."}}
Use pass=true exactly when E score is 4, and exactly when P/Q/global score is at least 3. Each evidence is a concise concrete before/after observation (normally 1-3 sentences).
\end{lstlisting}

\clearpage
\makeatletter\global\@colroom=\@colht\global\vsize=\@colht\makeatother
\setcounter{dbltopnumber}{4}
\setcounter{topnumber}{4}
\setcounter{totalnumber}{6}
\renewcommand{\dbltopfraction}{0.92}
\renewcommand{\topfraction}{0.92}
\renewcommand{\textfraction}{0.05}
\renewcommand{\dblfloatpagefraction}{0.85}
\renewcommand{\floatpagefraction}{0.85}
\section{Additional Experiments and Analysis}
\label{app:experiments}
Our IF-Bench evaluations cover both SITEdit-2.1 and SITEdit-2511, while the controlled ablations, region-reading and target-following probes, external benchmark comparisons, and inference-efficiency analyses use SITEdit-2.1.
\subsection{Additional results on IF-Bench}
\label{app:ifbench_results}

\paragraph{Per-sub-setting results and paired comparison.}
Table~\ref{tab:ifbench-supp-up} reports per-sub-setting UnitPass (UP) across all ten IF-Bench sub-settings, complementing the JointPass (JP) results in Table~\ref{tab:ifbench-main}.
\begin{table*}[t]
\centering\small
\renewcommand{\arraystretch}{1.05}
\setlength{\tabcolsep}{2.5pt}
\caption{\textbf{UnitPass (UP) across IF-Bench sub-settings.} Scores are percentages (higher is better); Mean averages the ten sub-settings equally. Bold marks the highest score in each column.}
\label{tab:ifbench-supp-up}
\begin{tabularx}{\textwidth}{@{}lrRRRRRRRRRR@{}}
\toprule
\multirow{3}{*}{Method} & \multirow{3}{*}{Mean (\%) $\uparrow$} & \multicolumn{10}{c}{UnitPass (\%) $\uparrow$} \\
\cmidrule(lr){3-12}
 & & S1 & \multicolumn{3}{c}{S2: ref} & \multicolumn{3}{c}{S3: no-ref} & \multicolumn{2}{c}{S4: mixed} & S5 \\
\cmidrule(lr){3-3}\cmidrule(lr){4-6}\cmidrule(lr){7-9}\cmidrule(lr){10-11}\cmidrule(lr){12-12}
 & & Text & Point & Box & Mask & Point & Box & Mask & Ref & No-ref & Mixed \\
\midrule
FLUX.2 Klein-9B~\cite{sitedit_flux2klein9b} & 41.7 & 62.4 & 57.6 & 62.7 & 63.7 & 16.0 & 17.9 & 18.8 & 61.0 & 16.7 & 40.3 \\
FLUX.3 Klein~\cite{sitedit_flux3klein} & 42.6 & 72.3 & 65.1 & 64.4 & 65.2 & 12.2 & 12.7 & 14.3 & 64.7 & 13.5 & 41.7 \\
RePlan~\cite{sitedit_replan} & 33.1 & 43.1 & 41.9 & 46.3 & 45.5 & 14.1 & 22.6 & 21.0 & 45.1 & 18.9 & 32.1 \\
MIRAGE~\cite{sitedit_mirage} & 42.5 & 53.9 & 54.7 & 57.4 & 55.3 & 24.6 & 27.2 & 26.8 & 57.3 & 26.3 & 41.3 \\
MICE~\cite{sitedit_mice} & 46.5 & 55.7 & 49.6 & 63.7 & 54.9 & 15.7 & 45.5 & 45.1 & 54.1 & 33.1 & 47.9 \\
\midrule
\rowcolor{sitbackbone}
Qwen-Image-Edit-2511~\cite{sitedit_qwenimageedit2511} & 38.3 & 62.6 & 51.2 & 56.1 & 55.7 & 13.4 & 19.3 & 18.3 & 53.2 & 16.3 & 37.3 \\
\rowcolor{sitours}
\textbf{SITEdit-2511 (ours)} & 69.1 & 71.4 & 74.7 & 74.9 & 75.1 & 60.0 & 62.9 & 65.2 & 75.0 & 62.3 & 69.4 \\
\rowcolor{sitbackbone}
Qwen-Image-2.1~\cite{sitedit_qwenimage21} & 64.0 & 76.3 & 70.4 & 83.1 & 76.6 & 33.8 & 61.4 & 58.1 & 72.5 & 46.7 & 60.7 \\
\rowcolor{sitours}
\textbf{SITEdit-2.1 (ours)} & \textbf{80.4} & \textbf{80.6} & \textbf{82.7} & \textbf{83.7} & \textbf{83.3} & \textbf{74.6} & \textbf{78.5} & \textbf{77.7} & \textbf{83.5} & \textbf{77.7} & \textbf{81.3} \\
\bottomrule
\end{tabularx}
\end{table*}
Across all ten sub-settings, SITEdit-2.1 improves mean JP over Qwen-Image-2.1 by $+20.5$ percentage points (paired 95\% bootstrap CI $[18.5, 22.5]$). Likewise, SITEdit-2511 improves mean JP over Qwen-Image-Edit-2511 by $+20.3$ points (95\% CI $[18.6, 22.1]$) and mean UP by $+30.8$ points (95\% CI $[29.5, 32.0]$). Both implementations improve UP and JP in every sub-setting. Paired bootstrap confidence intervals quantify the uncertainty in the mean gains reported above. SITEdit-2.1 also exceeds SITEdit-2511 by $+19.5$ mean JP percentage points (paired 95\% CI $[17.3, 21.6]$); their configurations are compared in Table~\ref{tab:model-instantiations}.

\paragraph{With versus without target descriptions.}
Both SITEdit implementations improve UP and JP over their backbones across all six S2 (named) and S3 (blind) sub-settings. Holding source images, operations, and spatial cues fixed, SITEdit-2.1 reduces the named--blind JP gap across all three spatial modalities (Table~\ref{tab:ifbench-language-deltas}). For SITEdit-2511, the gap decreases for box and mask inputs but increases for point input, despite improvements in absolute JP under both instruction regimes. In S2-mask and S3-mask, target selections are supplied directly as masks; the gains therefore support region following and edit execution, rather than improved mask localization.

\begin{table}[t]
\centering\small
\renewcommand{\arraystretch}{1.05}
\setlength{\tabcolsep}{3.5pt}
\caption{\textbf{JP differences with and without target descriptions.} Values are S2 minus S3 in percentage points ($\downarrow$), computed before rounding. Bold marks the smaller gap within each backbone--SITEdit pair.}
\label{tab:ifbench-language-deltas}
\begin{tabularx}{\columnwidth}{@{}lRRR@{}}
\toprule
Method & \mbox{Point\,$\downarrow$} & \mbox{Box\,$\downarrow$} & \mbox{Mask\,$\downarrow$} \\
\midrule
FLUX.2 Klein-9B~\cite{sitedit_flux2klein9b} & 16.5 & 18.9 & 17.9 \\
FLUX.3 Klein~\cite{sitedit_flux3klein} & 26.1 & 24.4 & 28.0 \\
RePlan~\cite{sitedit_replan} & 7.2 & 9.8 & 9.9 \\
MIRAGE~\cite{sitedit_mirage} & 17.1 & 17.8 & 16.4 \\
MICE~\cite{sitedit_mice} & 10.3 & 11.2 & 3.1 \\
\midrule
\rowcolor{sitbackbone}
Qwen-Image-Edit-2511~\cite{sitedit_qwenimageedit2511} & \textbf{14.1} & 15.7 & 15.2 \\
\rowcolor{sitours}
\textbf{SITEdit-2511 (ours)} & 16.4 & \textbf{14.2} & \textbf{13.8} \\
\rowcolor{sitbackbone}
Qwen-Image-2.1~\cite{sitedit_qwenimage21} & 28.2 & 28.7 & 21.6 \\
\rowcolor{sitours}
\textbf{SITEdit-2.1 (ours)} & \textbf{16.4} & \textbf{9.6} & \textbf{8.9} \\
\bottomrule
\end{tabularx}
\end{table}

\begin{figure*}[t]
\centering
\includegraphics[width=\textwidth]{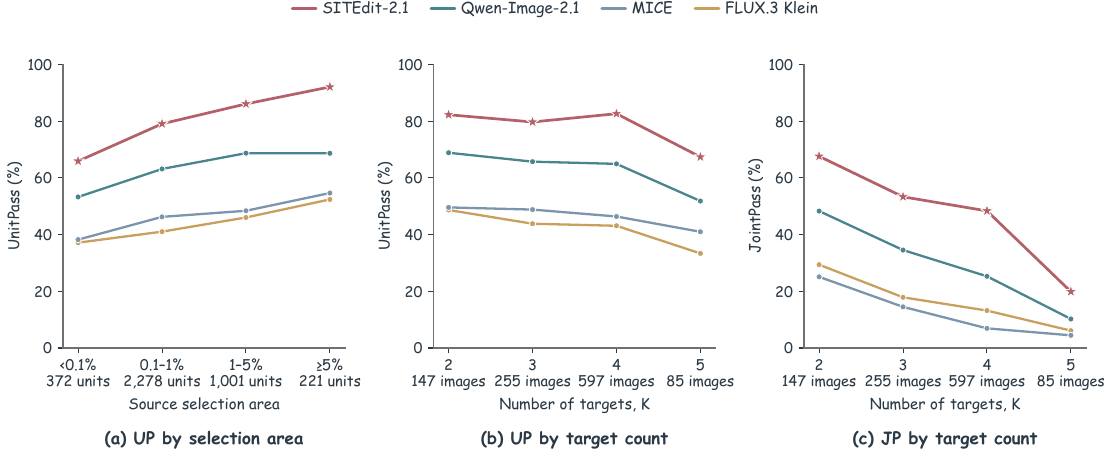}
\caption{\textbf{IF-Bench results by target size and count.} (a) UP by relative selection area (left-closed, right-open bins). (b,c) UP and JP by target count $K\in\{2,3,4,5\}$. Scores are averaged equally across the ten sub-settings.}
\label{fig:ifbench-stratified}
\end{figure*}

\paragraph{Target size and count.}
As shown in Figure~\ref{fig:ifbench-stratified}, SITEdit-2.1 outperforms Qwen-Image-2.1 across every target-area stratum and target-count regime: on ultra-small selections ($<0.1\%$ of image area), UP increases from $53.3\%$ to $65.9\%$, and on four-target requests ($K=4$), JP nearly doubles from $25.3\%$ to $48.4\%$.

\begin{figure*}[t]
\centering
\includegraphics[width=\textwidth,height=0.78\textheight,keepaspectratio]{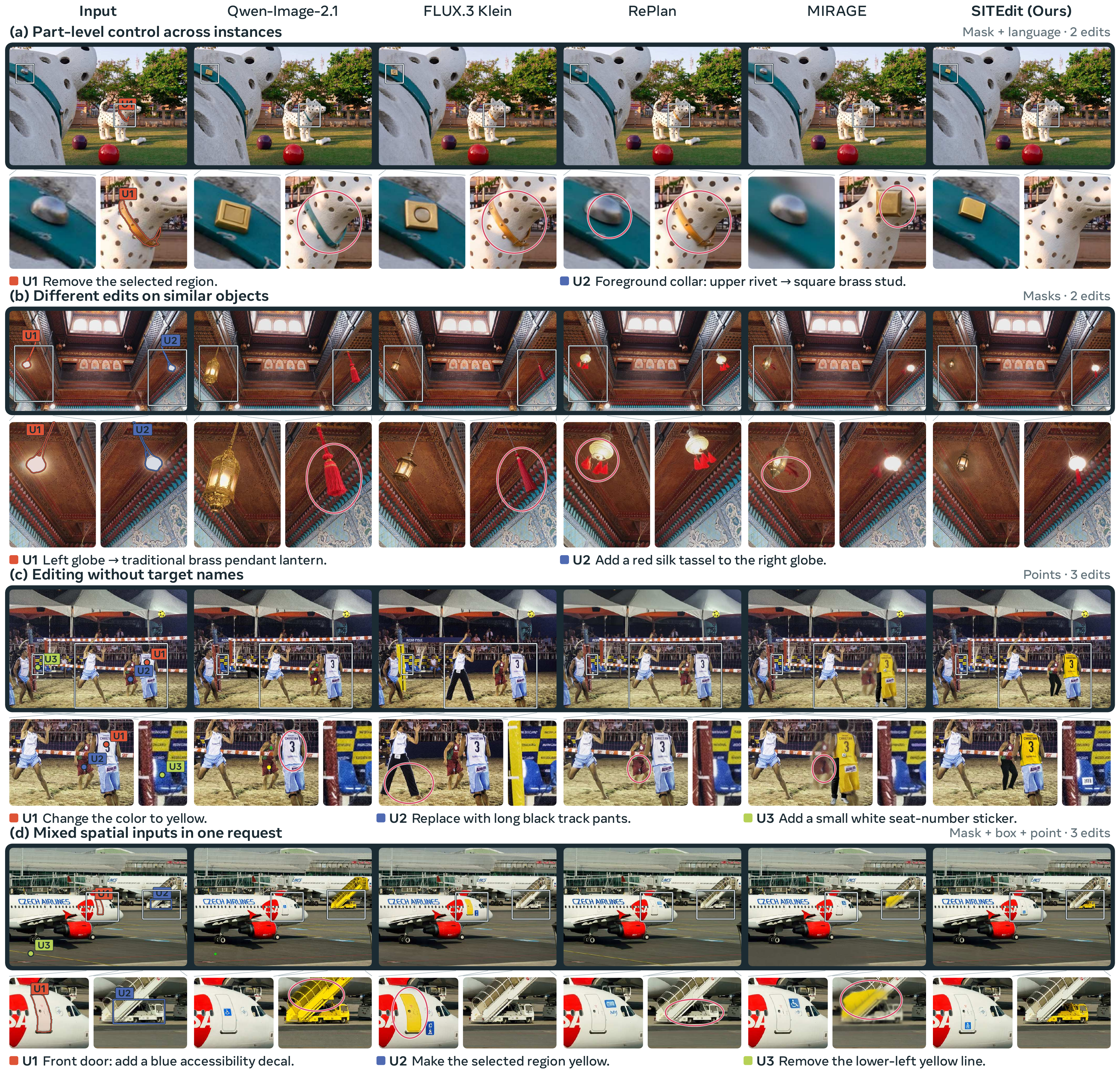}
\caption{\textbf{Additional comparisons on IF-Bench.} (a) Part-level edits (S5). (b) Different operations on similar instances (S2-mask). (c) Point inputs without target descriptions (S3-point). (d) Mixed spatial inputs (S5). Light frames mark corresponding crop locations; red ellipses mark errors. Displayed instructions are abbreviated.}
\label{fig:ifbench-additional-cases}
\end{figure*}

\paragraph{Additional qualitative comparisons.}
Complementing the main-paper comparisons in Figure~\ref{fig:target-control}, Figure~\ref{fig:ifbench-additional-cases} presents qualitative comparisons between SITEdit-2.1 and four representative baselines across part-level editing, distinct operations on similar instances, blind point-guided editing, and mixed-modality interaction.

In Figure~\ref{fig:ifbench-additional-cases}(a), the instruction requires removing the background sculpture's collar while replacing a rivet on the foreground sculpture; baseline methods either fail to erase the collar or apply the replacement to the wrong sculpture, whereas SITEdit-2.1 completes both part-level edits. In panel (b), Qwen-Image-2.1 replaces the right glass globe with a tassel, whereas SITEdit-2.1 replaces the left lamp, keeps the right globe intact, and attaches the tassel at the requested anchor. In panel (c), under blind point prompts without target names, FLUX.3 Klein modifies the wrong player's trousers, while SITEdit-2.1 edits the point-selected player. In panel (d), under mixed mask, box, and point inputs, Qwen-Image-2.1 and MIRAGE spill yellow recoloring onto the overhead gangway, whereas SITEdit-2.1 confines the color change to the selected vehicle chassis.

\paragraph{Case selection and input settings.}
All qualitative examples in Figures~\ref{fig:target-control} and~\ref{fig:ifbench-additional-cases} are drawn from a fixed-seed (seed 42) benchmark evaluation against the same four baselines (with RePlan and MIRAGE using their native Qwen-Image-Edit-2511 editor). Both scenes in Figure~\ref{fig:target-control} use S5 ($K=3$); in Figure~\ref{fig:ifbench-additional-cases}, panels (a,d) use S5, panel (b) uses S2-mask, and panel (c) uses S3-point, with $K=2,2,3,3$ editing units, respectively.

\paragraph{Failure modes and limitations.}
Remaining errors on IF-Bench concentrate in three regimes. First, \emph{ultra-small targets ($<0.1\%$ image area)} are bounded by the spatial resolution of two discrete Space Tokens and the $16\times16$-pixel patch per DiT latent token. Second, \emph{dense multi-target requests ($K\ge4$) and attribute-free identical instances} suffer from multi-region error compounding and residual semantic coupling in the frozen diffusion backbone. Third, \emph{point-only part ambiguity} arises when a part and its host object share interiors, yielding lower localization mIoU ($73.85\%$, Table~\ref{tab:gem_grounding}) than box ($79.53\%$) or language ($77.66\%$) inputs.

\subsection{More ablation study}
\label{app:ablation}
\begin{table*}[t]
\centering\small
\renewcommand{\arraystretch}{1.12}
\caption{\textbf{Controlled changes in the training-component variants.}}
\label{tab:ablation-controls}
\begin{tabularx}{\textwidth}{@{}>{\raggedright\arraybackslash}p{0.27\textwidth}Y@{}}
\toprule
Variant & Change\\
\midrule
Full recipe & Retain target identification, CodeInjector, spatial supervision, and single-target, twin, and multi-target training records.\\
Without target identification & Replace target-identification examples with editing examples while retaining the other spatial supervision.\\
Without CodeInjector & Disable codebook-feature injection while retaining the vocabulary-embedding pathway for Space Tokens.\\
Global flow matching only & Jointly disable region-balanced, neighbor-preservation, and read--write attention supervision.\\
Single-target records only & Replace twin-pair members and multi-target examples with the same number of single-target editing examples.\\
\bottomrule
\end{tabularx}
\end{table*}
\begin{table*}[t]
\centering\small
\renewcommand{\arraystretch}{1.12}
\caption{\textbf{Per-sub-setting training-component ablations.} Each cell reports UP / JP (\%) under the 1,000-Read / 750-Edit schedule; variants are defined in Table~\ref{tab:ablation-controls}. Bold marks the highest score in each column.}
\label{tab:ablation-component-settings}
\begin{tabularx}{\textwidth}{@{}lRRRR@{}}
\toprule
Variant & S1 $\uparrow$ & S2-mask $\uparrow$ & S3-mask $\uparrow$ & S4-noref $\uparrow$ \\
\midrule
\rowcolor{sitours}
\textbf{Full recipe} & \textbf{73.5} / \textbf{40.0} & \textbf{74.0} / \textbf{42.5} & \textbf{65.2} / \textbf{28.0} & \textbf{65.9} / \textbf{27.5} \\
w/o target identification & 72.3 / 37.5 & 72.9 / 34.0 & 61.5 / 22.0 & 60.8 / 20.0 \\
w/o CodeInjector & 71.6 / 33.5 & 69.7 / 32.5 & 56.9 / 19.0 & 59.4 / 20.5 \\
Global flow matching only & 63.6 / 25.5 & 67.1 / 28.5 & 55.3 / 18.0 & 54.2 / 19.0 \\
Single-target records only & 67.8 / 32.0 & 69.4 / 31.0 & 57.6 / 22.0 & 59.7 / 19.0 \\
\bottomrule
\end{tabularx}
\end{table*}

\paragraph{Shared evaluation protocol.}
Complementing the main-paper ablation summary in Table~\ref{tab:ablation}, all ablation variants are evaluated on a fixed, target-count-stratified 200-image subset of IF-Bench comprising 712 editing units. We compute UP and JP (\%) for each sub-setting and average equally across the evaluated sub-settings within each comparison group.

\paragraph{Training components.}
All component ablations share the same pretrained Qwen-Image-2.1 DiT backbone and a fixed compute budget. Each variant runs 1,000 Read-stage updates (following the 6,000-step cosine schedule) and 750 Edit-stage updates at batch size 32, processing the same total number of training examples. Each variant modifies a single design axis as defined in Table~\ref{tab:ablation-controls}, with per-sub-setting results reported in Table~\ref{tab:ablation-component-settings}.

Removing any single component (target identification, CodeInjector, spatially weighted and attention losses, or twin and multi-target training data) lowers both UP and JP across all four sub-settings, including S2-mask and S3-mask where ground-truth masks are supplied directly.

\begin{table*}[t]
\centering\small
\renewcommand{\arraystretch}{1.12}
\caption{\textbf{Inference-time ablations on SITEdit-2.1.} Each cell reports UP / JP (\%); token removal covers the two sub-settings that retain target descriptions. Full (ours) uses default guidance ($\gamma=2$). Bold marks the highest score in each column.}
\label{tab:ablation-inference-settings}
\begin{tabularx}{\textwidth}{@{}lRRRR@{}}
\toprule
Configuration & S1 $\uparrow$ & S2-mask $\uparrow$ & S3-mask $\uparrow$ & S4-noref $\uparrow$ \\
\midrule
\rowcolor{sitours}
\textbf{Full (ours)} & \textbf{85.0} / \textbf{57.5} & \textbf{87.9} / \textbf{63.5} & \textbf{78.1} / \textbf{49.0} & \textbf{79.6} / \textbf{47.0} \\
w/o Space Tokens & 73.0 / 38.0 & 73.0 / 38.0 & N/A & N/A \\
w/o Space Token Guidance & 81.7 / 53.0 & 83.1 / 54.5 & 75.7 / 44.5 & 76.0 / 40.0 \\
\bottomrule
\end{tabularx}
\end{table*}
\begin{table*}[t]
\centering\small
\renewcommand{\arraystretch}{1.12}
\caption{\textbf{Per-sub-setting training-scale results.} Each cell reports UP / JP (\%) across 25\%, 50\%, and 100\% of SITEdit-462K records; 100\% (ours) is the final SITEdit-2.1 model ($\gamma=2$). Bold marks the highest score in each row.}
\label{tab:ablation-scale-settings}
\begin{tabularx}{\textwidth}{@{}lRRR@{}}
\toprule
Sub-setting & 25\% records $\uparrow$ & 50\% records $\uparrow$ & 100\% (ours) $\uparrow$ \\
\midrule
S1 & 79.4 / 41.5 & 82.3 / 53.5 & \textbf{85.0} / \textbf{57.5} \\
S2-point & 82.3 / 51.0 & 82.7 / 55.0 & \textbf{86.7} / \textbf{62.5} \\
S2-box & 82.6 / 50.5 & 83.8 / 54.5 & \textbf{85.4} / \textbf{57.5} \\
S2-mask & 83.1 / 50.0 & 84.3 / 57.5 & \textbf{87.9} / \textbf{63.5} \\
S3-point & 74.2 / 43.5 & 78.2 / 44.5 & \textbf{78.5} / \textbf{46.0} \\
S3-box & 75.8 / 44.5 & 77.0 / 45.0 & \textbf{81.9} / \textbf{54.5} \\
S3-mask & 77.2 / 41.0 & 77.2 / 42.5 & \textbf{78.1} / \textbf{49.0} \\
S4-ref & 82.4 / 52.0 & 84.0 / 54.5 & \textbf{86.7} / \textbf{60.0} \\
S4-noref & 75.7 / 40.5 & 78.8 / 45.5 & \textbf{79.6} / \textbf{47.0} \\
S5 & 80.9 / 48.5 & 80.6 / 46.5 & \textbf{83.6} / \textbf{54.0} \\
\midrule
\rowcolor{sitours}
\textbf{Mean} & 79.4 / 46.3 & 80.9 / 49.9 & \textbf{83.3} / \textbf{55.2} \\
\bottomrule
\end{tabularx}
\end{table*}

\paragraph{Inference conditions.}
Fixing the final SITEdit-2.1 model, we ablate two inference-time mechanisms in Table~\ref{tab:ablation-inference-settings}. First, we strip the Space Token sequences $\mathcal{M}_k$ from the condition while keeping named text instructions (evaluated on S1 and S2-mask). Second, we disable Space Token Guidance by setting $\gamma=1$ instead of $\gamma=2$ across S1, S2-mask, S3-mask, and S4-noref.

Omitting Space Tokens reduces both UP and JP even with named target descriptions (S1 and S2-mask; Table~\ref{tab:ablation-inference-settings}), showing that explicit region tokens complement text descriptions.

\paragraph{Training-data scale.}
We evaluate dataset scaling by training SITEdit-2.1 on nested, source-image-grouped subsets containing 25\%, 50\%, and 100\% of SITEdit-462K. All three runs initialize from the same 6,000-step Read-stage checkpoint and train for the same number of Edit-stage epochs (corresponding to 4,000, 8,000, and 16,000 updates for the 25\%, 50\%, and 100\% splits, respectively). Table~\ref{tab:ablation-scale-settings} reports results across all ten sub-settings on the 200-image IF-Bench subset.

The full-data model achieves the highest UP and JP in all ten sub-settings (Table~\ref{tab:ablation-scale-settings}).

\subsection{Space Token reading and target following}
\label{app:diagnostics}
\begin{table*}[t]
\centering\small
\renewcommand{\arraystretch}{1.12}
\caption{\textbf{Region-reading probes under a matched training budget.} All variants use 1,000 Read updates followed by 750 Edit updates, with 32 examples per update. Higher IoU and lower cross-talk indicate better region reading. Bold marks the best result in each column.}
\label{tab:ablation-reading}
\begin{tabularx}{\textwidth}{@{}lRRRRR@{}}
\toprule
System & \makecell{Single\\no name IoU $\uparrow$} & \makecell{Single\\with name IoU $\uparrow$} & \makecell{Small\\no name IoU $\uparrow$} & \makecell{Multi-region\\IoU $\uparrow$} & Cross-talk $\downarrow$ \\
\midrule
\rowcolor{sitours}
\textbf{Full recipe} & \textbf{0.325} & \textbf{0.295} & \textbf{0.139} & \textbf{0.271} & \textbf{0.024} \\
w/o target identification & 0.170 & 0.199 & 0.036 & 0.051 & 0.066 \\
w/o CodeInjector & 0.249 & 0.232 & 0.079 & 0.208 & 0.027 \\
Global flow matching only & 0.223 & 0.262 & 0.081 & 0.176 & 0.033 \\
Single-target records only & 0.312 & 0.279 & 0.132 & 0.261 & \textbf{0.024} \\
\bottomrule
\end{tabularx}
\end{table*}
\begin{table*}[t]
\centering\small
\renewcommand{\arraystretch}{1.12}
\caption{\textbf{Target-following and editing probes.} GEM integration only pairs the pretrained DiT with GEM condition encoding without editor training or CodeInjector; outside change and inside error are RGB MAEs on $0$--$255$. Bold marks the best result in each column.}
\label{tab:ablation-following}
\begin{tabularx}{\textwidth}{@{}lRRRRR@{}}
\toprule
System & \makecell{Instance\\following (\%) $\uparrow$} & \makecell{Part--object\\following (\%) $\uparrow$} & \makecell{Removal\\following (\%) $\uparrow$} & \makecell{Outside\\change $\downarrow$} & \makecell{Inside\\target error $\downarrow$} \\
\midrule
GEM integration only & 4.7 & 6.0 & 5.0 & 6.210 & 27.940 \\
\rowcolor{sitours}
\textbf{SITEdit-2.1 (Final)} & \textbf{10.7} & \textbf{44.0} & \textbf{56.7} & \textbf{2.110} & \textbf{26.800} \\
\bottomrule
\end{tabularx}
\end{table*}
We use region-reading and target-following diagnostic probes to evaluate whether the editor recognizes a region specified by Space Tokens and switches targets when only those tokens change. Annotated selections are encoded directly into Space Tokens to test the editor's utilization of supplied regions independently of visual grounding. Each system generates 1,320 images using 20 sampling steps and a guidance scale of 1 across 600 single-region requests, 100 multi-region requests, 150 same-class-instance pairs, 50 part--object pairs, 100 editing examples, and 60 removal pairs (where each paired probe produces two outputs).

\paragraph{Region reading.}
Region-reading probes ask the editor to highlight the supplied selection in a specified color. For single-region probes, we recover a predicted mask $\widehat S$ from the source image, output image, and specified highlight color. We project the source-to-output RGB difference onto the expected 50\% color-overlay direction while excluding low-color-contrast pixels. We then clip the response to $[0,1]$, apply a radius-2 box filter, and threshold at 0.5. Multi-region probes assign each pixel to the closest RGB prediction among the unchanged source and the specified color overlays, exclude low-color-contrast pixels for the corresponding color, and apply the same smoothing and thresholding. The token-reading score is defined as
\begin{equation}
\operatorname{IoU}_{\mathrm{token}}=
\frac{|\widehat S\cap\widetilde S|}{\max(|\widehat S\cup\widetilde S|,1)},
\end{equation}
where $\widetilde S$ is the selection decoded from the supplied Space Tokens. We average IoU over examples for single-region probes and over all units across requests for multi-region probes. The small-target subset comprises examples whose original selection area is below 0.5\% of the image.

\paragraph{Cross-talk.}
For unit $k$ in a multi-region request, we measure the fraction of its predicted color mask that spills into other units' decoded selections:
\begin{equation}
\operatorname{CT}_k=
\frac{|\widehat S_k\cap(\bigcup_{j\ne k}\widetilde S_j)|}
{\max(|\widehat S_k|,1)}.
\end{equation}
We first average across units within each request and then average across requests, interpreting cross-talk jointly with reading IoU.

\paragraph{Target following in the highlighting task.}
Each paired highlighting probe holds the source image, instruction wording, and highlight color fixed while swapping only the Space Token selection. A pair succeeds only when both outputs overlap their own selection more than the alternate selection:
\begin{equation}
\begin{aligned}
\operatorname{Follow}(A,B)={}&\ind[\operatorname{IoU}(\widehat S_A,S_A^\star)
>\operatorname{IoU}(\widehat S_A,S_B^\star)]\\
&\cdot\ind[\operatorname{IoU}(\widehat S_B,S_B^\star)
>\operatorname{IoU}(\widehat S_B,S_A^\star)].
\end{aligned}
\end{equation}
Same-class-instance probes exclude the intersection of the two decoded selections (discarding pairs with an empty remainder), whereas part--object probes use the full decoded selections. Scores are averaged over valid complete pairs, measuring relative target preference without an arbitrary IoU threshold.

\paragraph{Removal following.}
For each member of a removal pair, we compare the mean absolute RGB change from the source image inside its own selection against that inside the alternate selection (excluding shared pixels). The pair passes only when both outputs modify their assigned selection more than the alternate one. Images are resized to width 512 with aspect ratio preserved and masks are resized via nearest-neighbor interpolation, requiring each exclusive selection to retain at least 30 pixels.

\paragraph{Editing and preservation errors.}
On the editing examples, let $O$, $I_{\mathrm{src}}$, and $I_{\mathrm{tgt}}$ denote the output, source, and reference target images, and let $R$ denote the stored support region. At the same width-512 resolution, we define
\begin{equation}
\operatorname{MAE}_{A}(X,Y)=
\frac{1}{3|A|}\sum_{p\in A}\sum_{c=1}^{3}|X_{p,c}-Y_{p,c}|.
\end{equation}
Outside change is given by $\operatorname{MAE}_{\overline R}(O,I_{\mathrm{src}})$ and inside target error by $\operatorname{MAE}_{R}(O,I_{\mathrm{tgt}})$, both measured on the $0$--$255$ RGB scale and averaged across examples.

\paragraph{Region-reading and target-following results.}
The integration-only baseline (\emph{GEM integration only}) pairs the pretrained DiT directly with GEM condition encoding without our editor training, trained editing adapter, or CodeInjector; its single-region reading and same-class-instance paired metrics are evaluated on 60 held-out source images. Table~\ref{tab:ablation-reading} reports region-reading performance for the equal-budget component variants from Appendix~\ref{app:ablation}, and Table~\ref{tab:ablation-following} compares the integration-only baseline with the final SITEdit-2.1 model.

Under the matched training budget, the full recipe has the highest region-reading IoU and the joint-lowest cross-talk among the tested variants (Table~\ref{tab:ablation-reading}).

Table~\ref{tab:ablation-following} compares paired following and editing errors between GEM integration only and the final model.

\paragraph{Attention visualization.}
Figure~\ref{fig:target-identification} uses the 20-step reading probe with a guidance scale of 1 and seed 0. At denoising step 10, we sum generation-side attention over the four keys of each Space Token sequence and average across all attention heads and six fixed layers (zero-based indices 6, 10, 14, 18, 22, and 26), computing the softmax over all visible keys prior to key selection. All displayed maps share a common zero-to-maximum power scale (exponent 0.5) whose maximum is fixed across both model variants and both original and token-swapped conditions for a given scene.

\paragraph{Ordinary edit-pair training.}
We also test a baseline pairing a frozen Qwen3-VL-8B-SAMTok condition encoder with DiT updates trained solely on standard editing pairs, without spatially weighted objectives or Read-stage alignment. It attains a paired following rate of only 0.20 on removal-task twin probes. Without explicit region-aware supervision, the editor rarely switches targets when only the Space Tokens change.

\paragraph{Grounding versus conditioned editing.}
Whereas Appendix~\ref{app:grounding_results} evaluates GEM's standalone spatial grounding accuracy, the diagnostic probes here supply ground-truth encoded selections directly to the editor, and IF-Bench combines GEM grounding (for language, point, and box settings) with direct mask encoding (for mask settings). Together, these evaluations separate region localization from region-conditioned generation.

\subsection{Evaluation on external benchmarks}
\label{app:external}
\begin{table*}[t]
\centering\small
\renewcommand{\arraystretch}{1.12}
\caption{\textbf{Inference configurations for external evaluation.} All methods receive public source images and text instructions under their native sampling configurations. MB denotes MagicBrush.}
\label{tab:external_configuration}
\begin{tabularx}{\textwidth}{@{}>{\raggedright\arraybackslash}l Y Y >{\raggedright\arraybackslash}p{2.4cm}@{}}
\toprule Method & Editing workflow / backbone & Sampling configuration & Benchmarks\\
\midrule
InstructPix2Pix-MagicBrush & Official InstructPix2Pix weights fine-tuned on MagicBrush & 512 resolution; 100 Euler ancestral steps; text/image CFG 7.5/1.5 & MB\\
RePlan & Native planning with Qwen-Image-Edit-2511 & 40 steps; CFG 4 & MIRA-Bench, MB\\
MIRAGE & Native regional editing with Qwen-Image-Edit-2511 & 40 steps; CFG 4 & MIRA-Bench\\
MICE & Klein-4B; original instruction as global text & 4 steps; guidance 1 & MIRA-Bench, MB\\
Qwen-Image-2.1 & Native text-guided editing & 40 steps; CFG 1 & All three\\
SITEdit-2.1 & GEM predicts and encodes per-unit spatial conditions; DiT performs one joint edit & 40 steps; Space Token Guidance 2 & All three\\
\bottomrule
\end{tabularx}
\end{table*}
This section details the evaluation of SITEdit-2.1 on three public text-guided editing benchmarks: MIRA-Bench and MagicBrush (Tables~\ref{tab:mira} and~\ref{tab:magicbrush} in the main paper) as well as CompBench (comparing SITEdit-2.1 against its Qwen-Image-2.1 backbone). MIRA-Bench evaluates joint multi-instruction editing, MagicBrush assesses single-instruction text-guided editing, and CompBench tests local editing, multi-object editing, implicit reasoning, and two-turn iterative editing.

\paragraph{Shared inputs and inference settings.}
Across all three benchmarks, editors receive only the public source image and text instruction; reference edited images, evaluation target descriptions, and scoring masks are reserved strictly for metric computation. SITEdit-2.1 uses the same checkpoint and default inference procedure as on IF-Bench (Appendix~\ref{app:inference}: 40 denoising steps, Space Token Guidance $\gamma=2.0$).

Each baseline uses its native inference configuration and generates one output per request with seed 42 (Table~\ref{tab:external_configuration}). InstructPix2Pix-MagicBrush runs at its native $512\times512$ resolution, whereas all other methods use an approximately 1\,MP input canvas and restore outputs to the source image dimensions prior to benchmark-specific scoring.

\paragraph{MIRA-Bench.}
\label{app:mira}

\paragraph{Evaluation scope and inputs.}
MIRA-Bench comprises 200 images, each paired with five editing instructions issued as a single joint request~\cite{sitedit_mirage}. SITEdit-2.1 parses the five instructions into five editing units, predicts their Space Tokens via GEM, and executes all edits in a single denoising pass without access to ground-truth region annotations.

\paragraph{Regional evidence and scoring.}
Following the official MIRA-Bench evaluation protocol, we use GPT-5.4 (\texttt{gpt-5.4-2026-03-05}) to evaluate instruction following (PF), content preservation within target regions (Cons), and perceptual image quality (PQ). For PF and Cons, the annotated polygon for each instruction is rasterized and applied to both the source image and the restored output image (retaining in-region pixels and zeroing outside pixels while preserving canvas dimensions). Each judge query presents the five instructions alongside their source/output regional evidence pairs and requests per-instruction scores on a $0$--$25$ scale, which are divided by $2.5$ to yield a $0$--$10$ scale. PF measures fulfillment of the requested modification, while Cons measures preservation of unedited attributes within the target region.

PQ uses the same judge and official quality prompt on unmasked source and output images to assess visual fidelity and technical artifacts (e.g., distortions or structural defects). Scores are rescaled from $0$--$25$ to $0$--$10$ and averaged over all 200 images.

\begin{figure*}[p]
\centering
\includegraphics[width=\textwidth,height=0.87\textheight,keepaspectratio]{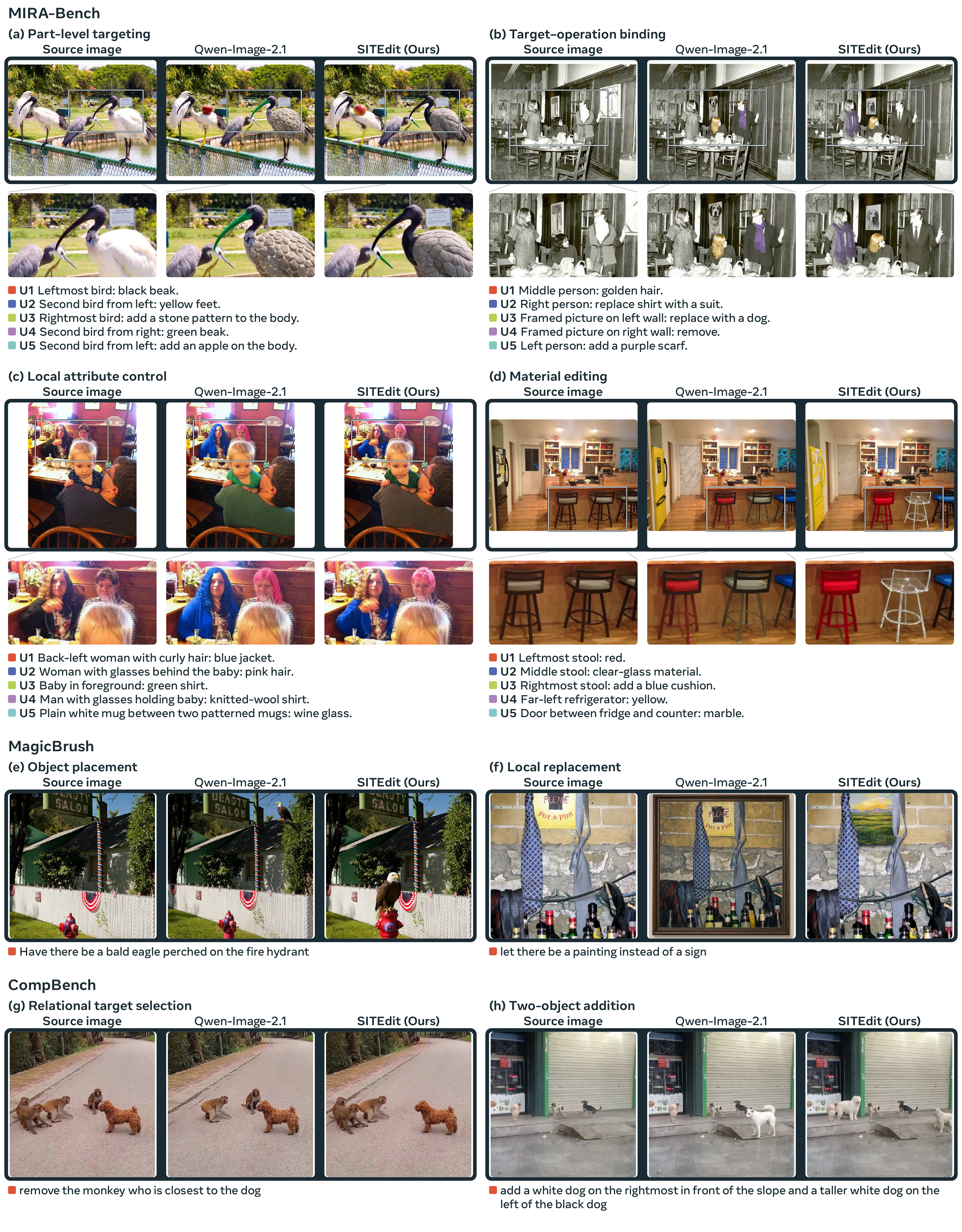}
\caption{\textbf{SITEdit-2.1 and Qwen-Image-2.1 on external benchmarks.} (a--d) MIRA-Bench. (e--f) MagicBrush. (g--h) CompBench. Light frames mark corresponding crop locations; MIRA-Bench instructions are abbreviated for display.}
\label{fig:external-cases}
\end{figure*}

\paragraph{Qualitative comparison.}
As shown in Figure~\ref{fig:external-cases}(a--d), Qwen-Image-2.1 often generates the requested attributes but applies them to the wrong instance, such as coloring the rightmost bird's beak green or placing a purple scarf on the person on the right. In contrast, SITEdit-2.1 edits each intended target accurately. It prevents color leakage from the blue jacket to the hair and from the baby's green top to the adult's clothing, and confines the glass-material edit to the middle stool.

\paragraph{MagicBrush.}
\label{app:magicbrush}
\begin{table}[t]
\centering\small
\setlength{\tabcolsep}{4pt}
\renewcommand{\arraystretch}{1.13}
\caption{\textbf{CompBench objective-evaluation scope.} Iterative turns 1 and 2 belong to the same 288 two-turn sequences.}
\label{tab:compbench_scope}
\begin{tabularx}{\columnwidth}{@{}Yr@{}}
\toprule
Task / subtask & Requests \\
\midrule
Local: addition / removal / replacement & 982 / 1,331 / 152 \\
Multi-object: addition / removal & 72 / 72 \\
Implicit reasoning & 100 \\
Iterative turn 1: addition / removal & 144 / 144 \\
Iterative turn 2: addition / removal & 144 / 144 \\
\midrule
Total & 3,285 \\
\bottomrule
\end{tabularx}
\end{table}
\begin{table*}[t]
\centering\small
\setlength{\tabcolsep}{5pt}
\renewcommand{\arraystretch}{1.12}
\caption{\textbf{SITEdit-2.1 versus Qwen-Image-2.1 on CompBench.} Task groups equally average their constituent subtask means; PSNR is in dB. Bold indicates an improvement over the base model.}
\label{tab:compbench-full}
\begin{tabularx}{\textwidth}{@{}llRRRRR@{}}
\toprule Task & Method & LC-T $\uparrow$ & LC-I $\uparrow$ & PSNR $\uparrow$ & SSIM $\uparrow$ & LPIPS $\downarrow$ \\
\midrule
\rowcolor{sitbackbone}
Local editing & Qwen-Image-2.1 (Base) & 21.033 & 0.8140 & 27.004 & 0.8833 & 0.0532 \\
\rowcolor{sitours}
 & \textbf{SITEdit-2.1 (ours)} & \textbf{21.608} & \textbf{0.8217} & \textbf{28.295} & \textbf{0.9516} & \textbf{0.0419} \\
\midrule
\rowcolor{sitbackbone}
Multi-object editing & Qwen-Image-2.1 (Base) & 20.282 & 0.8569 & 26.863 & 0.8851 & 0.0584 \\
\rowcolor{sitours}
 & \textbf{SITEdit-2.1 (ours)} & \textbf{20.929} & \textbf{0.8760} & \textbf{28.119} & \textbf{0.9428} & \textbf{0.0526} \\
\midrule
\rowcolor{sitbackbone}
Implicit reasoning & Qwen-Image-2.1 (Base) & 18.237 & 0.8073 & 28.634 & 0.8922 & 0.0511 \\
\rowcolor{sitours}
 & \textbf{SITEdit-2.1 (ours)} & \textbf{20.331} & \textbf{0.8740} & \textbf{32.683} & \textbf{0.9755} & \textbf{0.0184} \\
\midrule
\rowcolor{sitbackbone}
Iterative turn 1 & Qwen-Image-2.1 (Base) & 20.881 & 0.8257 & 27.879 & 0.8975 & 0.0506 \\
\rowcolor{sitours}
 & \textbf{SITEdit-2.1 (ours)} & \textbf{21.594} & \textbf{0.8427} & \textbf{29.668} & \textbf{0.9567} & \textbf{0.0396} \\
\midrule
\rowcolor{sitbackbone}
Iterative turn 2 & Qwen-Image-2.1 (Base) & 20.322 & 0.7807 & 18.458 & 0.5084 & 0.2764 \\
\rowcolor{sitours}
 & \textbf{SITEdit-2.1 (ours)} & \textbf{21.129} & \textbf{0.8355} & \textbf{24.250} & \textbf{0.8865} & \textbf{0.0982} \\
\bottomrule
\end{tabularx}
\end{table*}

\paragraph{Independent evaluation of each turn.}
We evaluate 1,053 editing requests across 535 MagicBrush sessions~\cite{sitedit_magicbrush}. Following the standard mask-free single-turn protocol, each request takes the dataset-provided source image and turn instruction directly without feeding back the model's previous-turn output, even for later turns of a session. InstructPix2Pix-MagicBrush uses the official checkpoint fine-tuned on the MagicBrush training split.

\paragraph{Scoring implementation.}
We follow the five metrics in the official MagicBrush evaluation script. L1 and L2 measure mean absolute and mean squared RGB errors in $[0,1]$ (without square-rooting L2). CLIP-I and DINO compute cosine similarity between output and reference features using CLIP ViT-B/32 and DINO ViT-S/16 in FP32 (LayerNorm $\epsilon=10^{-6}$), while CLIP-T measures cosine similarity between the output image and the local target description.

\paragraph{Qualitative comparison.}
In Figure~\ref{fig:external-cases}(e--f), the backbone misplaces the bald eagle near the roof and misinterprets the wall-sign replacement request by converting the entire scene into a painting. SITEdit-2.1 places the eagle on the specified fire hydrant and replaces only the wall sign while leaving the surrounding ties, bottles, and wall intact.

\paragraph{CompBench: comparison with the base model.}
\label{app:compbench}
We further compare SITEdit-2.1 with its pretrained Qwen-Image-2.1 backbone on CompBench~\cite{sitedit_compbench} across local editing, multi-object editing, implicit reasoning, and two-turn iterative editing.

\paragraph{Evaluation scope and inputs.}
We evaluate all 3,285 requests supported by CompBench's official objective-scoring interface (Table~\ref{tab:compbench_scope}). Iterative editing comprises 288 two-turn sequences (576 requests in total). Turn~1 takes the dataset source image, whereas Turn~2 takes the model's own Turn~1 output, on which SITEdit-2.1 re-runs GEM grounding. Both turns are scored against the canonical dataset references.

\paragraph{Scoring and aggregation.}
Following the official CompBench evaluation protocol, images are resized to $512\times512$ (with nearest-neighbor mask interpolation). LC-T computes CLIPScore (OpenAI ViT-L/14) between the edited-region bounding-box crop and the target description(s), while LC-I measures CLIP feature similarity between the output and reference-target crops. Background preservation is evaluated via PSNR, SSIM, and LPIPS (SqueezeNet) after zeroing out the official edit mask in both the output and canonical source images. Within each task group, request-level scores are averaged per subtask and then averaged equally across subtasks.

\paragraph{Comparison with the base model.}
SITEdit-2.1 has higher LC-T, LC-I, PSNR, and SSIM and lower LPIPS than Qwen-Image-2.1 across all five task groups, including Iterative Turn~2 (Table~\ref{tab:compbench-full}).

\paragraph{Qualitative comparison.}
In Figure~\ref{fig:external-cases}(g), the backbone removes the wrong monkeys on the left while leaving the target closest to the dog untouched, whereas SITEdit-2.1 resolves the relational reference and removes only the specified monkey. In the two-target addition example (h), the backbone adds only one white dog, whereas SITEdit-2.1 completes both requested additions at their designated locations.

\subsection{Inference efficiency}
\label{app:efficiency}
\begin{table*}[t]
\centering\small
\setlength{\tabcolsep}{6pt}
\renewcommand{\arraystretch}{1.05}
\caption{\textbf{Inference costs on IF-Bench S1 and S3-mask.} Time is the mean sum of stage runtimes after warm-up; Stage peak is the maximum allocated GPU memory across independently resident stages; NFE is the mean number of DiT evaluations.}
\label{tab:efficiency-all}
\begin{tabularx}{\textwidth}{@{}l R >{\hsize=1.25\hsize\linewidth=\hsize}R >{\hsize=0.75\hsize\linewidth=\hsize}R R >{\hsize=1.25\hsize\linewidth=\hsize}R >{\hsize=0.75\hsize\linewidth=\hsize}R@{}}
\toprule
& \multicolumn{3}{c}{S1} & \multicolumn{3}{c}{S3-mask} \\
\cmidrule(lr){2-4}\cmidrule(l){5-7}
Method & Time (s) $\downarrow$ & Stage peak (GiB) $\downarrow$ & NFE $\downarrow$ & Time (s) $\downarrow$ & Stage peak (GiB) $\downarrow$ & NFE $\downarrow$ \\
\midrule
RePlan~\cite{sitedit_replan} & 48.62 & 57.98 & 80 & 44.26 & 57.98 & 80 \\
MIRAGE~\cite{sitedit_mirage} & 66.60 & 58.13 & 160.84 & 63.74 & 58.12 & 160 \\
MICE~\cite{sitedit_mice} & 3.44 & 17.33 & 4 & 3.97 & 17.34 & 4 \\
\midrule
\rowcolor{sitbackbone}
Qwen-Image-2.1~\cite{sitedit_qwenimage21} & 8.02 & 38.83 & 40 & 9.59 & 40.86 & 40 \\
\rowcolor{sitours}
\textbf{SITEdit-2.1 (ours)} & 26.14 & 41.26 & 80 & 23.61 & 41.20 & 80 \\
\bottomrule
\end{tabularx}
\end{table*}
\begin{table*}[t]
\centering\small
\setlength{\tabcolsep}{8pt}
\renewcommand{\arraystretch}{1.05}
\caption{\textbf{Stage runtimes and planner usage.} Measured in seconds on the same images as Table~\ref{tab:efficiency-all}. Preparation constructs region conditions via planning, grounding, or mask encoding; Editing covers condition encoding, denoising, and decoding. A dash (---) denotes no separate preparation stage.}
\label{tab:efficiency-stages}
\begin{tabularx}{\textwidth}{@{}lc RR RR@{}}
\toprule
& & \multicolumn{2}{c}{S1} & \multicolumn{2}{c}{S3-mask} \\
\cmidrule(lr){3-4}\cmidrule(l){5-6}
Method & \makecell{Separate VLM\\planner} & Preparation $\downarrow$ & Editing $\downarrow$ & Preparation $\downarrow$ & Editing $\downarrow$ \\
\midrule
RePlan~\cite{sitedit_replan} & Yes & 3.84 & 44.76 & 3.85 & 40.41 \\
MIRAGE~\cite{sitedit_mirage} & Yes & 6.88 & 59.87 & 3.16 & 60.59 \\
\midrule
\rowcolor{sitbackbone}
Qwen-Image-2.1~\cite{sitedit_qwenimage21} & No & \textemdash & 8.02 & \textemdash & 9.59 \\
\rowcolor{sitours}
\textbf{SITEdit-2.1 (ours)} & No & 2.78 & 23.34 & 0.27 & 23.35 \\
\bottomrule
\end{tabularx}
\end{table*}

\paragraph{Inputs and execution controls.}
We benchmark inference efficiency on 20 preselected IF-Bench source images for S1 and S3-mask (five images at each target count $K\in\{2,3,4,5\}$, selected with fixed ID-hash seed 20261112). The cohort size of 20 denotes preselected requests, not a completion count. Runtime comparisons use the common completed subset, excluding the S1 request on which RePlan failed with an invalid bounding box; all preselected S3-mask requests completed. S1 provides referring text without region annotations, while S3-mask provides public masks paired with blind (no-ref) instructions. All methods run on the same approximately 1\,MP canvas at batch size 1 on a single NVIDIA H100 80GB GPU (with identical request-to-GPU assignment across methods on an exclusively allocated 8-GPU node).

The benchmark environment uses Diffusers 0.42.0.dev0, PyTorch 2.8.0, and Transformers 5.19.0. Each active stage remains GPU-resident without CPU offload, approximate caching, or quantization. All methods preserve their native backbones, condition-image preprocessing, exact KV caches, sampling steps, guidance scales, and regional-control mechanisms (including FlexAttention for RePlan and per-request compiler-state resets for Qwen-Image-2.1 and SITEdit-2.1). Backbone weights use BF16, while trained adapters, CodeInjector, and the mask tokenizer use their native precision. SITEdit-2.1 uses GEM (with grounding LoRA disabled during condition encoding) under the inference configuration in Appendix~\ref{app:inference}.

\paragraph{Timing and aggregation.}
Following warm-up, we time each GPU-resident stage over three CUDA-synchronized repetitions per request, covering condition preparation and encoding, required host--device transfers, denoising, VAE decoding, and compiler-state resets (excluding initial weight loading and disk I/O). For each image, we sum stage runtimes within each repetition, take the median across the three repetitions, and average across images. Stage times are summarized independently; the reported total is the sum of stage runtimes within each repetition before taking the median rather than end-to-end serving latency. Peak memory (\emph{Stage peak}) records the maximum allocated GPU memory across individually resident stages, and DiT number of function evaluations (NFE) is counted via forward hooks. Tables~\ref{tab:efficiency-all} and~\ref{tab:efficiency-stages} summarize the results on S1 and S3-mask.

\paragraph{Shared GEM and stage costs.}
Table~\ref{tab:efficiency-stages} decomposes runtime into region preparation (grounding or mask tokenization for SITEdit-2.1; external VLM planning for RePlan and MIRAGE) and editing (condition encoding, denoising, and decoding). Across both settings, SITEdit-2.1 achieves lower total runtime and peak GPU memory than RePlan and MIRAGE (Tables~\ref{tab:efficiency-all} and~\ref{tab:efficiency-stages}). When masks are supplied directly in S3-mask, SITEdit-2.1 bypasses autoregressive grounding and tokenizes them in 0.27\,s.

\paragraph{Target-count-invariant denoising.}
Because all targets share one two-branch denoising trajectory, SITEdit-2.1's mean editing runtime stays nearly constant across target counts. By contrast, MIRAGE evaluates separate regional branches for the first 16 steps and global branches for the remaining 24 steps, requiring $32R+48$ DiT evaluations for $R$ planned regions, so its runtime grows with target count. RePlan also uses a single two-branch trajectory with regional attention, but its separate VLM planner leads to higher total runtime and peak memory, whereas MICE runs fewer evaluations via its step-distilled Klein-4B backbone.

\clearpage\makeatletter\global\@colroom=\@colht\global\vsize=\@colht\makeatother

\end{document}